\documentclass[11pt]{amsart}
\usepackage[utf8]{inputenc}
\usepackage[T1]{fontenc}
\usepackage{latexsym}
\usepackage{amssymb}
\usepackage{amsthm,amsmath,enumerate,bbm,tikz,tabularx,multicol,breqn}
\usepackage{algorithm}
\usepackage{natbib}
\usepackage{mathtools}
\usepackage[noend]{algpseudocode}
\newtheorem{theorem}{Theorem}[section]
\newtheorem{proposition}[theorem]{Proposition}
\newtheorem{corollary}[theorem]{Corollary}
\newtheorem{lemma}[theorem]{Lemma}
\theoremstyle{definition}
\newtheorem{definition}[theorem]{Definition}

\newtheorem{example}[theorem]{Example}
\theoremstyle{remark}
\newtheorem{remark}[theorem]{Remark}
\usepackage{fullpage}
\DeclareMathOperator*{\Argmax}{Arg\,max}
\DeclareMathOperator*{\argmax}{arg\,max}

\DeclareMathOperator*{\argmin}{arg\,min}

\usepackage{xcolor}
\definecolor{OliveGreen}{rgb}{0,.35,0}
\definecolor{Maroon}{cmyk}{0, 0.87, 0.68, 0.32}
\definecolor{RoyalBlue}{cmyk}{1, 0.50, 0, 0.25}

\usepackage[unicode]{hyperref}
\hypersetup{
colorlinks=true,
linktocpage=true,
pdfstartview=FitH,
breaklinks=true,
pdfpagemode=UseNone,
pageanchor=true,
pdfpagemode=UseOutlines,
plainpages=false,
bookmarksnumbered,
bookmarksopen=false,
bookmarksopenlevel=1,
hypertexnames=true,
pdfhighlight=/O,
urlcolor=Maroon, linkcolor=RoyalBlue, citecolor=OliveGreen, 
pdftitle={},
pdfauthor={},
pdfsubject={},
pdfkeywords={},
pdfcreator={pdfLaTeX},}

\author{Joon Kwon}
\date{\today}
\title[Approachability, regret and optimization]{A general class of adaptive algorithms for
  approachability, regret and optimization}
\begin{document}
\begin{abstract}
  Blackwell's approachability is a general online learning framework
  that contains regret minimization and many variants as special
  cases. The basic algorithm in this context is Blackwell's algorithm.
  Despite its simplicity, it demonstrates remarkable adaptivity to
  unknown problem characteristics in a parameter-free fashion, and
  excellent empirical performance. We develop a wide and unifying
  class of approachability algorithms that share a similar
  parameter-free and \emph{Blackwell-like adaptive character},
  offering a novel theoretical insight into the favorable characteristics
  of Blackwell's algorithm and its known variants. We then introduce
  several key innovations to apply Blackwell's algorithm to
  unconstrained regret minimization. The resulting regret minimizers
  compete with state-of-the-art bounds and also inherit the stronger
  \emph{Blackwell-like adaptive character}. In turn, these algorithms
  are applied to convex optimization, achieving optimal dependence on
  the distance to the solution, on Lipschitz regularity and on
  Hölder-smoothness, without prior knowledge. Similarly, application
  to fixed point problems yields iterations that optimally adapt to the
  distance to the set of fixed points and to regularity
  properties analogous to Hölder-smoothness. Beyond those properties,
  the resulting algorithms bring to convex optimization and fixed
  point problems the \emph{Blackwell-like adaptive character}, which
  we argue is stronger, illustrating the potential of using
  Blackwell's approachability for defining general iterative methods.
\end{abstract}

\maketitle
\setcounter{tocdepth}{1}
\tableofcontents

\section{Introduction}
\label{sec:introduction}
 
\subsection{Blackwell's approachability}
\label{sec:blackw-appr}
Blackwell's approachability \citep{blackwell1956analog} is an online learning framework
that encompasses external and internal/swap regret minimization
\citep{hart2000simple,blum2005external}, regret minimization
with global costs \citep{even2009online,kwon2021refined}, 
 with variable stage duration
\citep{mannor2008regret}, with
fairness constraints \citep{chzhen2021unified}, asymptotic calibration \citep{foster1999proof},
online resource allocation, including load balancing and capacity
pooling \citep{even2009online,zhong2018resource}. 
Extensions of the framework also address adaptive regret and sleeping
experts \citep{lee2021online}.
See~\citet{perchet2014approachability} for a survey.

The framework is a repeated play between a Decision Maker and
Nature. Let $d\geqslant 1$. At each stage $t\geqslant 1$, the Decision
Maker (resp.\ Nature) chooses an action $a_{t}\in\mathcal{A}$ (resp.\
$b_{t}\in\mathcal{B}$), producing the \emph{outcome vector}
$r_{t}\coloneqq\rho(a_{t},b_{t})\in\mathbb{R}^{d}$, where
$\rho\colon\mathcal{A}\times\mathcal{B}\to\mathbb{R}^{d}$ is the
\emph{outcome function}.
Traditionally, the Decision Maker seeks to make 
the average outcome converge to a given set $\mathcal{C}\subset \mathbb{R}^d$ called the \emph{target}.
 Whether this can be guaranteed by the Decision Maker
 depends on the outcome function and the target.
For bounded outcome functions, \citet{blackwell1956analog} gave a
sufficient condition, now called \emph{Blackwell's condition}, and a
simple algorithm, now called \emph{Blackwell's algorithm}, for
guaranteeing such convergence. When the condition is satisfied, the
convergence can be guaranteed at speed $1/\sqrt{T}$.

Blackwell's algorithm is strikingly
simple, and its convergence guarantee holds with absolutely no parameter
to be tuned, and in particular, no prior knowledge of the magnitude of
the outcome vectors or of the time horizon. As will be
discussed, this \emph{parameter-free and adaptive character} is highly
unusual and nontrivial to achieve in online learning and related
problems such as first-order optimization.

These very favorable characteristics have also been observed
in practice, in particular
when Blackwell's algorithm is applied to the important problem of
minimizing regret on the simplex through a reduction proposed by 
 \citet{hart2000simple}.
In this context, Blackwell's algorithm is called Regret
Matching (RM). Although standard analysis of RM has a
suboptimal dependence on the dimension\footnote{$\sqrt{d}$ instead of the
optimal $\sqrt{\log d}$ attained by the Exponential Weights Algorithm
\citep{vovk1990aggregating,kivinen1997exponentiated,cesa1997use}}, RM
and especially its variant RM$^{+}$ demonstrate excellent empirical
performance\footnote{In experiments
on random matrix games for example, RM$^{+}$ outperforms
AdaHedge~\citep{erven2011adaptive,de2014follow}, an Exponential
Weights variant with optimal $\sqrt{\log d}$ dependence, that is adaptive to the realized $\ell^{\infty}$-norm of the
payoff vectors \citep{grand2022solving}.}. This suggests
that there may be more to uncover regarding the adaptive properties
of Blackwell's algorithm. Through the counterfactual regret
minimization approach, RM and RM$^{+}$ underlie the CFR and CFR$^{+}$ methods
\citep{zinkevich2007regret,tammelin2015solving}, which played a central
role in the development of superhuman poker AIs\footnote{Such as DeepStack and Libratus
that defeated professional players at heads-up no-limit Texas
hold'em.} \citep{moravcik2017deepstack,brown2018superhuman}, further
demonstrating the excellent practical performance of
approachability-based methods.
Our initial goal is to deepen the theoretical understanding of
the adaptive properties of Blackwell's algorithm.

Besides RM and RM$^{+}$, a few other approachability-based algorithms possess
this parameter-free and adaptive character: the Polynomially Weighted
Average Forecaster~\citep{cesa2003potential}, its RM$^{+}$-type variant
\citep[Section~3.3]{dorazio2020regret}, 
CBA and CBA$^{+}$~\citep{grand2022solving}.
Note that RM and CBA are special cases of Blackwell's algorithm.

One of our contributions is a general scheme for constructing
approachability algorithms for conic targets that enjoy similar
parameter-free and adaptive guarantees.

\subsection{Online linear optimization}
\label{sec:online-line-optim}

An online learning framework that has fundamental ties with
Blackwell's approachability is Online Linear Optimization (OLO). In
the present work, both problems will feed one another: (i) OLO will be
used to construct approachability algorithms and then (ii)
approachability will be used in turn to define new parameter-free and adaptive
algorithms for unconstrained OLO.

OLO is described as follows. Let $\mathcal{X},\mathcal{U}\subset\mathbb{R}^{d}$ be nonempty,
with $\mathcal{X}$ being convex. At each stage $t\geqslant 1$,
\begin{itemize}
\item the Decision Maker chooses\footnote{Formally, an algorithm for
    the Decision Maker is a sequence of maps $\sigma=(\sigma_t)_{t\geqslant 1}$ where
    for each step $t\geqslant 1$, the map $\sigma_t\colon \mathcal{U}^{t-1}\to \mathcal{X}$ prescribes the
    action to choose as a function of previously observed payoff
    vectors, meaning $x_t=\sigma_t(u_1,\dots,u_{t-1})$.} $x_{t}\in\mathcal{X}$,
\item Nature chooses a \emph{payoff vector} $u_{t}\in\mathcal{U}$ and reveals it to the Decision Maker,
\item the Decision Maker receives payoff $\left< u_{t},x_{t}\right>$.
\end{itemize}
For a time-horizon $T\geqslant 1$ and a \emph{comparator}
$x\in\mathcal{X}$, the cumulative \emph{regret} is
\[
\sum_{t=1}^{T}\left< u_{t},x-x_{t}\right>.
\]
This quantity is the difference between the payoff of the fixed action $x$
and the Decision Maker's payoff against the same payoff sequence.
Traditionally in the online learning literature, $\mathcal{X}$ is assumed compact, so the worst-case
regret
\begin{equation}
\label{eq:regret-max}
\max_{x\in\mathcal{X}}\sum_{t=1}^{T}\left< u_{t},x-x_{t}\right>
\end{equation}
is finite, and is the quantity of interest. If $\mathcal{U}$ is also bounded,
there exist algorithms that guarantee an average regret bound of
order $O(1/\sqrt{T})$
\citep{cesa2006prediction,shalev2011online,hazan2016introduction,orabona2019modern}.
Such \emph{no-regret} guarantees are provided, for instance, by
suitable Follow the Regularized Leader (FTRL) and Online Mirror
Descent (OMD) algorithms---see also the unified UMD
family~\citep{juditsky2022unifying}. Standard fixed-parameter versions
use the time horizon and a bound on the payoff magnitudes to tune their learning rates. On
the unit simplex, an important special case of both families is the Exponential Weights
Algorithm
\citep{vovk1990aggregating,kivinen1997exponentiated,cesa1997use}.

Unbounded domains are also relevant, particularly the
\emph{unconstrained case} $\mathcal{X}=\mathbb{R}^{d}$, because OLO
algorithms can be applied to unconstrained optimization.
In the unbounded setting, the supremum over comparators corresponding to
\eqref{eq:regret-max} need not be finite. Nevertheless, FTRL
and OMD algorithms give \emph{comparator-dependent} bounds of the
following form:
\begin{equation}
\label{eq:comparator-dependent-regret-bound}
\sum_{t=1}^{T}\left< u_{t},x-x_{t}\right>\leqslant B_{T}(x),\quad x\in \mathcal{X}.
\end{equation}
The simplest example is unconstrained Online Gradient Descent (OGD):
given $x_{1}\in\mathbb{R}^{d}$ and a parameter\footnote{also called
  \emph{step-size}, or \emph{learning rate}, depending on the context} $\gamma>0$, its update
at each stage $t\geqslant 1$ is
\[
x_{t+1}=x_{t}+\gamma u_{t}.
\]
For any comparator $x\in\mathbb{R}^{d}$, the identity
\[
\left\|x_{t+1}-x\right\|_{2}^{2}
=\left\|x_{t}-x\right\|_{2}^{2}
+2\gamma\left< u_{t},x_{t}-x\right>
+\gamma^{2}\left\|u_{t}\right\|_{2}^{2}
\]
yields, by summation, the following regret bound:
\begin{equation}
\label{eq:basic-regret-bound}
\sum_{t=1}^{T}\left< u_{t},x-x_{t}\right>\leqslant
\frac{\left\|x_{1}-x\right\|_{2}^{2}}{2\gamma}
+\frac{\gamma}{2}\sum_{t=1}^{T}\left\|u_{t}\right\|_{2}^{2},\quad T\geqslant 1.
\end{equation}
The above is an example of the \emph{two typical regret bound terms}
that need to be balanced by choosing the best possible parameter $\gamma$
given the available information.
When this regret bound is applied to an optimization problem with an unknown
solution $x_*$, only the comparator $x=x_*$ is considered, and the
dependence on the distance to the solution (here
$\left\| x_1-x_* \right\|_2^2$) is a key concern. Besides,
our construction of parameter-free and adaptive approachability
algorithms will rely on OLO on nontrivial convex cones, which are
unbounded, strengthening our interest in unbounded domains.

Note that an algorithm may guarantee the regret bound
\eqref{eq:comparator-dependent-regret-bound} for every
$x\in\mathcal{X}$ while its actions remain in a strict subset of
$\mathcal{X}$. For example, with strictly positive initial weights,
the Exponential Weights Algorithm always plays in the relative
interior of the simplex, yet competes with every point of the
simplex. This distinction will matter for our applications to
unconstrained OLO and optimization. We call
$\mathcal{X}$ the \emph{comparator domain}, or simply the \emph{domain}.

\subsection{Parameter-free regret minimization}
\label{sec:param-free-regr}

A central issue with (fixed-parameter) FTRL and OMD algorithms is that
they are suboptimal both theoretically and empirically when used untuned.
The same issue arises when they are applied to (stochastic) first-order
optimization, and is well-known to e.g.\ deep learning practitioners.
 
The OGD bound \eqref{eq:basic-regret-bound} suggests the following
classical thought experiment. Fix a comparator $x\ne x_{1}$ and suppose that
$\sum_{t=1}^{T}\left\|u_{t}\right\|_{2}^{2}>0$. If $T$, the initial distance
$\left\| x-x_1 \right\|_2$ and the latter sum were \emph{known in advance}, choosing
\[
\gamma=\frac{\left\|x_{1}-x\right\|_{2}}
{\sqrt{\sum_{t=1}^{T}\left\|u_{t}\right\|_{2}^{2}}}
\]
would guarantee
\begin{equation}
\label{eq:oracle-regret-bound}
\sum_{t=1}^{T}\left< u_{t},x-x_{t}\right>\leqslant
\left\|x_{1}-x\right\|_{2}
\sqrt{\sum_{t=1}^{T}\left\|u_{t}\right\|_{2}^{2}}.
\end{equation}
This \emph{tuning in hindsight}
 improves the quadratic dependence on the
initial distance to a linear one, and replaces the sum of squared payoff
norms by its square root. Without this information, one may tune
$\gamma$ using some available estimates of these quantities (if any).
A central goal of parameter-free regret minimization is to achieve
regret bounds that are close to
\eqref{eq:oracle-regret-bound}
simultaneously for all comparators $x\in\mathbb{R}^{d}$
\citep{mcmahan2012no,mcmahan2014unconstrained,orabona2016coin,cutkosky2018black,foster2018online,cutkosky2019artificial,mhammedi2020lipschitz,zhang2022parameter,cutkosky2024fully,zhang2024improving}.
Note that the AdaGrad
algorithms~\citep{mcmahan2010adaptive,duchi2011adaptive} achieve optimal
adaptivity to $\sqrt{\sum_{t=1}^{T}\left\| u_t \right\|_2^2}$ but not to
the initial distance to the comparator.

In the present work, the algorithms first defined for approachability
will be applied to unconstrained OLO and yield algorithms that inherit
Blackwell-like adaptive and parameter-free guarantees that will turn
out to be novel and stronger than those of existing algorithms.

\subsection{Approachability via OLO}
\label{sec:appr-via-regr}

The first important relation between OLO and approachability is that
OLO algorithms can be converted into approachability algorithms for
conic targets. This was first proposed
by~\citet{abernethy2011blackwell} and then extended by
\citet{kwon2016mirror,kwon2021refined} and \citet{farina2020faster}. See also~\citet{perchet2015exponential} for a conversion of the Exponential Weights
algorithm to approachability.

The works of \citet{abernethy2011blackwell} and \citet{kwon2016mirror,kwon2021refined} first
choose convex compact sets $\mathcal{X}$ that contain all directions of the
polar cone of the target, define OLO algorithms (e.g.\ some FTRL or OMD
algorithm) with comparator-domain $\mathcal{X}$, and take advantage of regret
bounds of the form \eqref{eq:regret-max}. The resulting approachability algorithms have convergence bounds
that can better accommodate various assumptions on the outcome
vectors, but require parameters tuned using a known upper bound on
these vectors\footnote{except in special cases such as \citet[Theorem
  26]{kwon2021refined}, \citet[Theorem 3]{farina2020faster} and
  \citet[Lemma 7 and Corollary 9]{flaspohler2021online}}, as do FTRL and OMD algorithms in their native OLO context.
Importantly, \citet[Proposition~2]{farina2020faster} extends
\citet{abernethy2011blackwell} to allow the auxiliary OLO algorithm to
be defined on the whole polar cone. The algorithms defined in the
present work will rely on an extension of all three mentioned works,
that allows the use of dense subcones of the polar cone.

\subsection{OLO via approachability}
\label{sec:regr-via-appr}

Very successful applications of approachability are the already
mentioned RM and RM$^{+}$ algorithms, which rely on the reduction of
regret minimization on the simplex to an approachability problem with the negative orthant as the
target set \citep{hart2000simple} (see
Section~\ref{sec:regr-minim-simpl} for details). We may call it the
\emph{orthant reduction} for short. Unfortunately, although very simple
and efficient, this reduction does not extend to OLO on arbitrary
domains except in very special cases---see e.g.\ \citet{chakrabarti2024extensive}.

The orthant reduction also admits potential-based generalizations of
Blackwell's algorithm \citep{hart2001general,cesa2003potential}.
These constructions include polynomial and exponential potentials and
yield a broader family of regret minimizers.
Lagrangian Hedging extends this potential-based approach to online
convex programs \citep{gordon2007no}, and \citet{d2021optimistic}
develop optimistic and adaptive variants.

However, an alternative reduction of OLO on the simplex to
approachability dates back to the origins of Blackwell's approachability
and uses a lifted outcome space obtained by adding a scalar coordinate.
Section~\ref{sec:blackw-reduct-regr} below describes a modern variant of
this reduction which differs from the original only in a minor
way~\citep{blackwell1954controlled}.
An important advantage of this approach, which we may call
\emph{Blackwell's reduction} for short, is that it easily extends to
OLO on any convex compact domain as discussed
in~\citet{perchet2014approachability}, and this is how~\citet{grand2022solving} 
obtain the CBA and CBA$^{+}$ OLO algorithms.

Both the orthant and Blackwell's reductions allow us to
define OLO algorithms that inherit the favorable parameter-free
and adaptive character of Blackwell's algorithm, which the usual FTRL
and OMD algorithms for OLO do not possess.

We now turn to unbounded domains (and in particular the unconstrained
case $\mathcal{X}=\mathbb{R}^d$). A natural question is whether Blackwell's reduction can
be extended to yield similar approachability-based OLO algorithms for
unbounded domains. The main difficulty is that the corresponding
target set no longer satisfies Blackwell's condition. We overcome this
obstacle by introducing a \emph{relaxed} Blackwell's
condition and defining an auxiliary OLO algorithm on a dense subcone of
the polar cone of the target. The resulting algorithms will constitute strong
contributions to the topic of parameter-free regret minimization.

A peculiar aspect of reducing OLO to approachability is that, for
defining algorithms for the auxiliary approachability problem, we may
use, as explained above, OLO algorithms!
Although this may sound like the snake is biting its own tail,
going through the approachability formulation will prove beneficial,
as it provides a general approach for defining parameter-free and
adaptive algorithms.\footnote{It is nevertheless possible to present such
a construction without the approachability interpretation, as in
the follow-up paper~\citep{grand2026onic}.} 

\subsection{First-order gradient methods}
\label{sec:first-order-gradient}

The fundamental relation between OLO and first-order gradient methods has been
known for a long time. The Mirror Descent algorithms from
\citet{nemirovsky1983problem} and \citet{beck2003mirror} were adapted to OLO by 
\citet{warmuth1997continuous} and \citet{zinkevich2003online}.

The Dual Averaging algorithms\footnote{Dual Averaging first appeared in Nesterov's CORE
Discussion Paper 2005/67 and was later
published in journal form as~\citet{nesterov2009primal}.}
\citep{nesterov2009primal} were originally introduced for convex optimization.
They were then studied as OLO algorithms under the name
Follow the Regularized Leader (FTRL) by \citet{shalev2007online}, \citet{shalev2007primal}, \citet{abernethy2008competing}, and \citet{hazan2010extracting}.

Conversely, the classical conversion scheme from
\citet{cesa2004generalization} turns any OLO regret bound into a
convex optimization guarantee. Several variants and extensions were
proposed~\citep{levy2017online,cutkosky2019anytime,defazio2024road},
including online-to-nonconvex conversion
schemes~\citep{cutkosky2023optimal}.

An important example of algorithms that were first
introduced as regret minimizers and then applied to first-order
optimization is the AdaGrad family~\citep{mcmahan2010adaptive,duchi2011adaptive}. Its strong theoretical and
empirical properties encouraged the introduction of many variants such
as RMSprop~\citep{tieleman2012lecture}, Adam~\citep{kingma2015adam},
AdamW~\citep{loshchilov2018decoupled} that are state-of-the-art deep learning optimizers.

Parameter-free regret minimization has also led to first-order methods
that adapt to the distance to the solution and, depending on the
method and the setting, adapt to gradient magnitudes
and/or noise
\citep{orabona2016coin,orabona2017training,jun2019parameter,chen2022better}.
Online-to-batch conversions combined with optimism and acceleration
can also adapt to (Hölder-)smoothness while retaining guarantees for
nonsmooth objectives \citep{cutkosky2019anytime}. Other approaches
that do not rely on regret also give various adaptive first-order
methods for convex optimization
\citep{carmon2022making,ivgi2023dogi,defazio2023learning,khaled2023dowg,mishchenko2023prodigy,rodomanov2024universal,kreisler2024accelerated,ren2025accelerated,li2023simple,moshtaghifar2025dada}.

The parameter-free unconstrained OLO algorithms defined in the present
work will also be converted into simple first-order optimization
algorithms that inherit a Blackwell-like adaptive character, which we
argue is stronger than the various types of adaptivity mentioned
above.
\subsection{Fixed point iterations with nonexpansive maps}
\label{sec:fixed-point-iter-1}

Fixed points are a general formulation for constructing
iterative methods for solving e.g.\ linear systems, ODEs and PDEs, and
various optimization problems. Beyond the very favorable contractive
case, an important class of problems is described with nonexpansive
maps\footnote{meaning $1$-Lipschitz continuous}.
See~\citet{bauschke2011convex} and \citet{ryu2022large} for monographs presenting
the theory of monotone operators and splitting methods, which is built
upon this simple setting.

It was recently noticed by~\citet{kwon2025regret} that OLO algorithms
can be used to solve fixed point problems defined by nonexpansive
maps. In particular, converting the unconstrained Online Gradient
Descent recovers the classical Krasnoselskii--Mann (KM) iteration
\citep{mann1953mean,krasnosel1955two}.

A highlight from~\citet{kwon2025regret} is the conversion of AdaGrad
regret minimizers into fixed point iterations with the following
adaptive character. Suppose that there exists $L>0$ such that
$F_L\coloneqq I+\frac{1}{L}(F-I)$ is nonexpansive, where $I$ denotes
the identity map. This map has the same fixed points as $F$, which
need not be nonexpansive. The AdaGrad-based iteration with $F$
offers convergence guarantees similar to KM with $F_L$, without
prior knowledge of $L$. This result suffers from one important
limitation: the bounds do not offer the optimal dependence on the
initial distance to the set of fixed points.

We will convert our approachability-based parameter-free unconstrained
OLO algorithms to obtain fixed-point iterations that simultaneously
adapt, without prior information, to (i) the initial distance to the
set of fixed points and to (ii) regularity properties that are more
general than nonexpansiveness of the above map $F_L$ and are
analogous to Hölder smoothness.

\subsection{Contributions}
\label{sec:contributions}

We consider in Section~\ref{sec:blackw-appr-with} an approachability
framework which allows for outcome functions with no regularity
assumption. In this context, we introduce a relaxed variant of
Blackwell's condition for convex conic targets. When the outcome
function is bounded, we prove that it is a sufficient condition for
the Decision Maker to possess an algorithm guaranteeing convergence to
the target set.

The second contribution, in Section~\ref{sec:from-regr-appr} is a
conversion scheme from OLO algorithms to approachability algorithms for
convex conic targets, that extends 
\citet{kwon2016mirror}, \citet{abernethy2011blackwell}, \citet{kwon2021refined}, and \citet{farina2020faster} to the relaxed
variant of Blackwell's condition. It allows for the auxiliary
OLO algorithm to be defined on whole subcones of the polar cone of the
target, which will be key in deriving the parameter-free and adaptive
properties that we seek.

The third contribution is the study in
Sections~\ref{sec:ftrl-type-algorithms} and
\ref{sec:omd-type-algorithms} of general approachability algorithms
obtained by applying our new conversion scheme with FTRL and OMD
algorithms, respectively.
An important highlight is the case where the auxiliary FTRL (resp.\
OMD) algorithm is defined on a whole cone with a (partly)
2-positively-homogeneous regularizer (resp.\ mirror map). A new
analysis technique then demonstrates that the \emph{two typical
regret bound terms} (mentioned above) automatically balance,
without the need to tune a parameter. This yields a wide
class of approachability algorithms that share a
\emph{parameter-free and adaptive character} similar to Blackwell's original
algorithm, while providing a novel theoretical insight. Notable
special cases include (i) a general OGD counterpart to Blackwell's
algorithm that contains RM$^{+}$ and CBA$^{+}$ and (ii)
the Polynomially Weighted Average Forecaster \citep{cesa2003potential} and (iii) its
RM$^+$-like counterpart \citep{dorazio2020regret}, demonstrating the unifying
character of our construction.

Our fourth contribution applies the above algorithms to unconstrained
OLO by extending Blackwell's reduction to this setting using the 
relaxed Blackwell's condition
(Section~\ref{sec:unconstr-regr-minim}).
Introducing carefully constructed regularizers on a dense subcone of
the polar cone of the target, this approach yields
two new unconstrained OLO algorithms: (I) one in
Section~\ref{sec:bound-payoff-vect} for payoff vectors with a
known bound on their norms, and (II) the other in
Section~\ref{sec:unbo-payoff-vect} for arbitrary and possibly
unbounded payoff vectors with no prior knowledge on their magnitude.
Both algorithms compete with state-of-the-art guarantees in terms of regret
bounds that explicitly depend on the norms of the comparator and payoff
vectors. They are, however, much simpler in their definition, analysis, and bound expressions, and they are easily implementable. We
also argue that the Blackwell-like adaptive character that these
algorithms inherit provides stronger guarantees than existing algorithms.

Finally, the above algorithm (I) is applied to various optimization
problems. In Section~\ref{sec:convex-optim}, it is converted into a
first-order convex optimization algorithm using the normalized
gradients approach \citep{levy2017online,orabona2023normalized}. The
analysis offers nonaccelerated guarantees that adapt simultaneously to
Lipschitz continuity, (Hölder) smoothness, and initial distance to the
solution, up to logarithmic factors and additive terms in the distance
dependence, with no prior knowledge of these quantities. These guarantees
also retain the Blackwell-like adaptive character.
Inspired by~\citet{kwon2025regret}, algorithm (I) is also converted in
Section~\ref{sec:fixed-point-iter} into fixed point iterations for a
given operator $F\colon \mathbb{R}^d\to \mathbb{R}^d$, with guarantees that are optimally
adaptive, up to logarithmic factors and additive terms in the distance
dependence, to (i) the distance to the set of
fixed points, (ii) scaling factors $L>0$ such that
$I+\frac{1}{L}(F-I)$ is nonexpansive, and also to (iii) regularity
properties that are analogous to Hölder smoothness. The combination of
properties (i) and (ii) is novel, and adaptivity to (iii) is also novel.

Together, these results provide a new approach for designing practical
iterative methods with strong adaptive guarantees, motivated by the
empirical success of existing Blackwell-based regret minimizers.

\subsection{Related work}
\label{sec:related-work}
The follow-up paper~\citep{grand2026onic} further extends Blackwell's
reduction of OLO to approachability to work with arbitrary closed
convex domains, and chooses regularizers that are different from ours
to adapt to non-Euclidean norms, and to recover coin-betting
algorithms~\citep{orabona2016coin} such as Krichevsky--Trofimov, further
demonstrating the unifying character of this approach.

\subsection{Definitions and notation}
\label{sec:notation}

Let $d\geqslant 1$ be an integer. We equip $\mathbb{R}^{d}$ with its
usual inner product $\left<x,y\right>=\sum_{i=1}^{d}x_{i}y_{i}$.
For $1\leqslant p<+\infty$, write
$\left\|x\right\|_{p}=(\sum_{i=1}^{d}|x_{i}|^{p})^{1/p}$ and
$\left\|x\right\|_{\infty}=\max_{1\leqslant i\leqslant d}|x_{i}|$.
For a norm $\left\|\,\cdot\,\right\|$, its dual norm is
$\left\|y\right\|_{*}=\sup_{\left\|x\right\|\leqslant 1}\left<y,x\right>$,
and $B$ denotes its closed unit ball.
For a nonempty set $\mathcal{X}\subset\mathbb{R}^{d}$, set
\[
\operatorname{dist}_{\left\|\,\cdot\,\right\|}(y,\mathcal{X})
=\inf_{x\in\mathcal{X}}\left\|y-x\right\|.
\]
We write $\operatorname{dist}_{p}$ for the distance induced by
$\left\|\,\cdot\,\right\|_{p}$. When $\mathcal{X}$ is closed and convex,
$\Pi_{\mathcal{X}}(y)$ denotes the Euclidean projection of $y$ onto
$\mathcal{X}$.

We denote by $\operatorname{cl}\mathcal{X}$,
$\operatorname{int}\mathcal{X}$ and $\operatorname{rel\,int}\mathcal{X}$
the closure, interior and relative interior of $\mathcal{X}$.
For $y\in\mathbb{R}^{d}$, its positive part is
$y_{+}=(\max\{y_{i},0\})_{1\leqslant i\leqslant d}$. The same notation
applies to scalars. Set $\mathbbm{1}=(1,\dots,1)\in\mathbb{R}^{d}$ and
\[
\Delta_{d}=\left\{a\in\mathbb{R}_{+}^{d},\,\sum_{i=1}^{d}a_{i}=1\right\}.
\]

For a function $f\colon\mathbb{R}^{d}\to\mathbb{R}\cup\{+\infty\}$,
its domain is $\operatorname{dom}f=\{x\in\mathbb{R}^{d},\,f(x)<+\infty\}$.
It is said to be proper if $\operatorname{dom}f\neq \varnothing$.
For a proper convex function $f$ and $x\in\operatorname{dom}f$, its
subdifferential is
\[
\partial f(x)=\left\{y\in\mathbb{R}^{d},\ \forall x'\in \mathbb{R}^d,\ f(x')\geqslant
f(x)+\left<y,x'-x\right>\right\},
\]
and $\operatorname{dom}\partial f=\{x\in\operatorname{dom}f,\,
\partial f(x)\neq\varnothing\}$.
Its Legendre--Fenchel transform, or convex conjugate, is
\[
f^{*}(y)=\sup_{x\in\mathbb{R}^{d}}\left\{\left<y,x\right>-f(x)\right\}.
\]
For a convex set $\mathcal{X}$, the convex indicator $I_{\mathcal{X}}$
is zero on $\mathcal{X}$ and $+\infty$ outside $\mathcal{X}$.
If $f$ is differentiable at $x\in\operatorname{int}\operatorname{dom}f$,
its Bregman divergence is defined, for $x'\in\operatorname{dom}f$, by
\[
D_{f}(x',x)=f(x')-f(x)-\left<\nabla f(x),x'-x\right>.
\]

A convex cone is a nonempty set closed under addition and multiplication
by nonnegative scalars. In particular, it contains zero. The polar cone
of a set $\mathcal{X}\subset\mathbb{R}^{d}$ is
\[
\mathcal{X}^{\circ}=\left\{y\in\mathbb{R}^{d},\ \forall x\in \mathcal{X},\ \left<y,x\right>\leqslant 0\right\}.
\]
A function $f$ is positively homogeneous of degree $2$ if
$f(\lambda x)=\lambda^{2}f(x)$ for all $x\in\mathbb{R}^{d}$ and
$\lambda>0$.

\section{Blackwell's approachability with convex cone targets}
\label{sec:blackw-appr-with}

We present an approachability framework for target sets that are
closed convex cones\footnote{This restriction is motivated as follows. First, all applications of
approachability we are aware of naturally define targets as cones.
Secondly, our analysis technique will strongly rely on the cone
structure to achieve the kind of parameter-free and adaptive
guarantees that we seek. Finally, for a given outcome function $\rho\colon \mathcal{A}\times \mathcal{B}\to \mathbb{R}^d$ and an
arbitrary nonempty closed convex target $\mathcal{T}\subset \mathbb{R}^d$, one can define
the following conic lift in $\mathbb{R}^{d}\times \mathbb{R}$:
$\tilde{\rho}(a,b)=(\rho(a,b),1)$ and $\mathcal{C}=\operatorname{cl}\left(\mathbb{R}_{+}(\mathcal{T}\times \{1\})\right)$.
}. Unlike what is often considered in the literature, we assume neither compactness of the
Decision Maker's action set nor any regularity of the outcome function.
We introduce a relaxed variant of Blackwell's condition and prove
that, for bounded outcome functions, it is a sufficient condition
for the existence of an algorithm for the Decision Maker that
guarantees convergence of the average outcome to the target set. When the Decision Maker's action set is compact and
the outcome function is continuous in that action, the relaxed
condition is proved to be equivalent to the traditional one.

Let $\mathcal{A},\mathcal{B}$ be two nonempty sets with no particular structure, and
$\rho\colon \mathcal{A}\times \mathcal{B}\to \mathbb{R}^d$. The elements of $\mathcal{A}$ (resp.\ $\mathcal{B}$) are called
the \emph{actions} of the Decision Maker (resp.\ of Nature). $\rho$ is
called the \emph{outcome function}. At step $t\geqslant 1$,
\begin{itemize}
\item the Decision Maker chooses action\footnote{Formally, an
    algorithm of the Decision Maker is a sequence $(\sigma_t)_{t\geqslant 1}$ where
    for each step $t\geqslant 1$, the map $\sigma_t\colon (\mathbb{R}^d)^{t-1}\to \mathcal{A}$ prescribes
  the action to choose as a function of past outcome vectors, meaning $a_t=\sigma_t(r_1,\dots,r_{t-1})$.} $a_t\in \mathcal{A}$,
\item Nature chooses action $b_t\in \mathcal{B}$,
\item outcome vector $r_t\coloneqq \rho(a_t,b_t)\in \mathbb{R}^d$ is revealed to the
  Decision Maker.
\end{itemize}
For all $T\geqslant 1$, denote $R_T=\sum_{t=1}^{T} r_t$.
Traditionally, the goal is 
to define algorithms for the Decision Maker which guarantee some bound on the
distance of the average (or cumulative) outcome vector to
a given closed convex cone $\mathcal{C}\subset \mathbb{R}^d$ called the \emph{target}.

Without further assumptions, convergence to the target may be
impossible, since the outcome function can keep all outcomes away
from it. A standard sufficient condition is the existence of an
\emph{oracle}. We also introduce a \emph{relaxed} variant. Both
involve the polar cone $\mathcal{C}^\circ$. See
Appendix~\ref{sec:closed-convex-cones} for definition and properties.
\begin{definition}
\begin{enumerate}[(i)]
\item A function $\mathfrak{a}\colon \mathcal{C}^\circ \to \mathcal{A}$ is an \emph{oracle} if
\[ \forall x\in \mathcal{C}^{\circ },\ \forall b\in \mathcal{B},\quad \left< \rho(\mathfrak{a}(x),b ), x \right> \leqslant 0.  \]
\item Let $\mathcal{K}\subset \mathbb{R}^d$ be a dense subcone of $\mathcal{C}^\circ$. A function $\mathfrak{a}\colon \mathcal{K}\to \mathcal{A}$ is a
\emph{relaxed oracle} if
\[ \forall x\in \mathcal{K},\ \forall b\in \mathcal{B},\quad \left< \rho(\mathfrak{a}(x),b ), x \right> \leqslant 0.  \]
\end{enumerate}
\end{definition}

The existence of an \emph{oracle} is traditionally called
\emph{Blackwell's condition} \citep{blackwell1956analog}.
Our application to unconstrained OLO in
Section~\ref{sec:unconstr-regr-minim}, where no oracle exists,
motivates relaxed oracles defined only on a dense subcone of
$\mathcal{C}^\circ$. For bounded $\rho$, the following proposition
shows that a relaxed oracle suffices for convergence of the average
outcome to the target. If, in addition,
$\mathcal{A}$ is compact and $\rho$ is continuous in its first
variable, both oracle conditions characterize this convergence.
\begin{proposition}
  \label{prop:oracle-convergence}
Suppose that $\rho$ is bounded and consider the following propositions.
\begin{enumerate}[(i)]
\item\label{item:oracle-exists} An oracle exists.
\item\label{item:relaxed-oracle-exists} A relaxed oracle exists.
\item\label{item:algo-exists-sqrt} There
exists an algorithm for the Decision Maker that guarantees
\[ \operatorname{dist}_{2}\!\left( \frac{1}{T}\sum_{t=1}^{T}r_t,\ \mathcal{C} \right)\leqslant\frac{\left\| \rho \right\|_2}{\sqrt{T}}+O\left( \frac{1}{T} \right) ,  \]
as $T\to + \infty$, uniformly over all sequences of Nature's actions.
\item\label{item:algo-exists} There
exists an algorithm for the Decision Maker that guarantees
\[ \operatorname{dist}_{2}\!\left( \frac{1}{T}\sum_{t=1}^{T}r_t,\ \mathcal{C} \right)\xrightarrow[T\rightarrow +\infty]{}0,  \]
against any sequence of Nature's actions.
\end{enumerate}
Then, \eqref{item:oracle-exists} implies \eqref{item:relaxed-oracle-exists}, which in turn implies \eqref{item:algo-exists-sqrt}, which implies \eqref{item:algo-exists}.
If moreover, $\mathcal{A}$ is a compact topological space and $a\mapsto \rho(a,b)$ is
continuous for every $b\in \mathcal{B}$, the four propositions are equivalent.
\end{proposition}
\begin{proof}
\eqref{item:oracle-exists} obviously always implies
\eqref{item:relaxed-oracle-exists}, as an oracle is also a relaxed
oracle. Assertion \eqref{item:algo-exists-sqrt} implies \eqref{item:algo-exists} because $\rho$ is bounded. Let us prove that \eqref{item:relaxed-oracle-exists} implies \eqref{item:algo-exists-sqrt}.
Let $\mathcal{K}$ be a dense subcone of $\mathcal{C}^\circ$
and $\mathfrak{a}\colon \mathcal{K}\to \mathcal{A}$ be a relaxed oracle. Set $R_{0}=0$. At each step $t\geqslant 1$, since $\mathcal{K}$ is
dense in $\mathcal{C}^\circ$, there exists $x_t\in \mathcal{K}$ such that
\begin{equation}
\label{eq:1}
\left\| x_t - \Pi_{\mathcal{C}^\circ }(R_{t-1})\right\|_2\leqslant 1/t^2, 
\end{equation}
where $\Pi_{\mathcal{C}^\circ }$
denotes the Euclidean projection onto $\mathcal{C}^\circ$ (which is well-defined,
because $\mathcal{C}^\circ$ is a closed convex set according to Proposition~\ref{prop:polar-closed-convex}). An algorithm can
then choose $a_t=\mathfrak{a}(x_t)$. Denote $\Pi_t=\Pi_{\mathcal{C}}(R_t)$. Then,
\begin{align*}
  \min_{r\in \mathcal{C}}\left\| R_t-r \right\|^2_2& \leqslant \left\| R_t-\Pi_{t-1} \right\|^2_2=\left\| R_{t-1}+r_{t}-\Pi_{t-1} \right\|^2_2\\
  &=\left\| R_{t-1}-\Pi_{t-1} \right\|^2_2+2\left< R_{t-1}-\Pi_{t-1}, r_{t} \right> + \left\| r_{t} \right\|^2_2.
\end{align*}
The first term of the above last expression is simply
$\min_{r\in \mathcal{C}}\left\| R_{t-1}-r \right\|_2^2$, and the last term is
bounded by
$\left\| \rho \right\|_2^2$, where
\[ \left\| \rho \right\|_2=\sup_{\substack{a\in \mathcal{A}\\b\in \mathcal{B}}}\left\| \rho(a,b) \right\|_2. \]
The dot product can be
bounded from above using Moreau's decomposition theorem (from Theorem~\ref{thm:moreau}, which gives $R_t=\Pi_t+\Pi_{\mathcal{C}^\circ }(R_t)$) and
inequality \eqref{eq:1} as
\begin{align*}
\left< R_{t-1}-\Pi_{t-1}, r_{t} \right>&=\left< \Pi_{\mathcal{C}^\circ }(R_{t-1}), r_t \right>=\left< \Pi_{\mathcal{C}^\circ }(R_{t-1})-x_t, r_t \right>+\left< x_t, r_t \right> \\
  &\leqslant \left\| \Pi_{\mathcal{C}^\circ }(R_{t-1})-x_t \right\|_2\left\| r_t \right\|_2\leqslant \frac{\left\| \rho \right\|_2}{t^2},
\end{align*}
where $\left< x_t, r_t \right> \leqslant 0$ because 
$a_t=\mathfrak{a}(x_t)$ by definition of the algorithm and $\mathfrak{a}$ is a
relaxed oracle. Summing over $t=1,\dots,T$ gives
\[ \min_{r\in \mathcal{C}}\left\| R_T-r \right\|^2_2\leqslant T\left\| \rho \right\|^2_2+2\left\| \rho \right\|_2\sum_{t=1}^T\frac{1}{t^2}. \]
Taking the square root and dividing by $T$ gives the convergence of
$R_T/T$ to $\mathcal{C}$.
  
Suppose now that $\mathcal{A}$ is compact and $\rho$ is continuous
in its first variable. If no oracle exists, there exists
$x\in\mathcal{C}^{\circ}\setminus\{0\}$ such that
$g(a)=\sup_{b\in\mathcal{B}}\left<\rho(a,b),x\right>$ is positive
for every $a\in\mathcal{A}$.
Since $g$ is lower semicontinuous on the compact set $\mathcal{A}$,
$\delta=\min_{a\in\mathcal{A}}g(a)>0$.
After each action $a_{t}$, Nature can choose $b_{t}$ such that
$\left<\rho(a_{t},b_{t}),x\right>\geqslant\delta/2$.
Consequently,
\[
\operatorname{dist}_{2}(R_{T}/T,\mathcal{C})
\geqslant\frac{\left<R_{T}/T,x\right>}{\left\|x\right\|_{2}}
\geqslant\frac{\delta}{2\left\|x\right\|_{2}},
\]
which contradicts \eqref{item:algo-exists}.
Thus \eqref{item:algo-exists} implies \eqref{item:oracle-exists},
and the four assertions are equivalent. 
\end{proof}

In the remainder of the paper, $\mathcal{C}$ will be a given closed convex cone, $\mathcal{K}$ a
dense subcone of $\mathcal{C}^\circ$ and, unless mentioned otherwise, $\mathfrak{a}\colon \mathcal{K}\to \mathcal{A}$ an associated relaxed oracle.
\section{From regret to approachability}
\label{sec:from-regr-appr}

Inspired by \citet{abernethy2011blackwell}, \citet{kwon2016mirror,kwon2021refined}, and \citet{farina2020faster}, we present a more general scheme for converting an OLO
algorithm into an approachability algorithm, which allows for the use
of auxiliary OLO algorithms defined on dense subcones of the polar cone. This will be key
in obtaining approachability algorithms possessing the \emph{parameter-free
and adaptive} character that we seek.
First note that the distance (with
respect to an arbitrary norm) to the target cone $\mathcal{C}$ can be written as follows.
\begin{lemma}[\citealp{shimkin2016online}, \citealp{kwon2016mirror,kwon2021refined}]
  \label{lm:distance-as-max-dot-prod}
Let $\left\|\,\cdot\,\right\|$ be a norm in $\mathbb{R}^d$. Then,
\[ \operatorname{dist}_{\left\|\,\cdot\,\right\|_*}(y,\mathcal{C})=\max_{\substack{x\in \mathcal{C}^\circ\\\left\| x \right\| \leqslant 1}}\left< y,x \right>. \]
\end{lemma}
Using the above, we can see that as soon as a nonnegative upper bound of the form
\begin{equation}
\label{eq:4}
\left< \sum_{t=1}^Tr_t, x \right> \leqslant B_T(x), 
\end{equation}
is established for all $T\geqslant 1$ and all $x\in \mathcal{X}_0$, where $\mathcal{X}_0\subset \mathcal{C}^\circ$ is a set
containing all directions of a dense subset of $\mathcal{C}^\circ$, the distance
of the average outcome vector to the target is controlled as follows
\[ \operatorname{dist}_{\left\|\,\cdot\,\right\|_*}\!\left( \frac{1}{T}\sum_{t=1}^Tr_t,\ \mathcal{C} \right)=\max_{}\left\{ 0,\ \sup_{x\in \mathcal{X}_0\setminus \{0\}}\left< \frac{1}{T}\sum_{t=1}^Tr_t, \frac{x}{\left\| x \right\| } \right>  \right\} \leqslant \max\left\{0,\ \sup_{x\in\mathcal{X}_{0}\setminus\{0\}}\frac{B_{T}(x)}{T\left\|x\right\|}\right\}.  \]
If the above last upper bound vanishes as $T\to + \infty$, the average outcome vector converges to the target.
We now turn to the lemma that makes the connection between
$\left< \sum_{t=1}^Tr_t, x \right>$ and some OLO regret.
\begin{lemma}
  \label{lm:approachability-via-regret}
  Let $\mathcal{K}\subset \mathbb{R}^d$ be a dense subcone of $\mathcal{C}^\circ$, $\mathfrak{a}\colon \mathcal{K}\to \mathcal{A}$ a
  relaxed oracle, $(x_t)_{t\geqslant 1}$ a sequence in $\mathcal{K}$,
  $(b_t)_{t\geqslant 1}$ a sequence in $\mathcal{B}$, and for all $t\geqslant 1$, $r_t=\rho(\mathfrak{a}(x_t),b_t)$.
  Let $T\geqslant 1$.
\begin{enumerate}[(i)]
\item For all $x\in \mathbb{R}^d$,
\[ \left< \sum_{t=1}^T r_t,x  \right> \leqslant \sum_{t=1}^T\left< r_t, x-x_t \right>. \]
\item\label{item:scaling-trick} Consequently, if there exists $\mathcal{X}\subset \mathcal{C}^\circ$
  and $B_T\colon \mathcal{X}\to \mathbb{R}_+$ such that
  \[ \sum_{t=1}^T\left< r_t, x-x_t\right> \leqslant B_T(x),\quad x\in \mathcal{X}, \]
  then
  \[ \left< \sum_{t=1}^T r_t,x  \right>\leqslant \inf_{\substack{\lambda>0\\\lambda x\in \mathcal{X}}}\frac{B_T(\lambda x)}{\lambda}.  \]
\end{enumerate}
\end{lemma}
\begin{proof}
  For all $t\geqslant 1$, the first inequality follows from the relaxed-oracle
  property of $\mathfrak{a}$:
  \[ \left< r_t, x_t \right> =\left< \rho(\mathfrak{a}(x_t), b_t),x_t \right> \leqslant 0. \]
Then, the second inequality follows by replacing $x$ by $\lambda x$ (for
all $\lambda>0$ such that $\lambda x\in \mathcal{X}$), dividing by $\lambda$, and then taking the infimum over $\lambda>0$.
\end{proof}
Lemma~\ref{lm:approachability-via-regret} converts auxiliary OLO
regret bounds into bounds of the form \eqref{eq:4}.
The inequality \eqref{item:scaling-trick} is especially useful
when a meaningful regret bound on
$\sum_{t=1}^T\left< r_t,\lambda x-x_t\right>$ holds for every
$\lambda>0$, with every $\lambda x$ a valid comparator, as when the
comparator domain is a convex cone. This is the key to obtaining
parameter-free and adaptive guarantees for a large class of algorithms.

Our conversion scheme can be summarized as follows.
For a given relaxed oracle $\mathfrak{a}\colon \mathcal{K}\to \mathcal{A}$,
\begin{itemize}
\item choose a convex comparator domain $\mathcal{X}\subset \mathcal{C}^\circ$,
\item choose an auxiliary OLO algorithm on $\mathcal{X}$ that outputs actions in $\mathcal{K}$,
  \item use it with $(r_t)_{t\geqslant 1}$ as payoff vectors,
  \item get auxiliary actions $(x_t)_{t\geqslant 1}$, 
  \item choose actions $a_t=\mathfrak{a}(x_t)$ ($t\geqslant 1$) in the initial approachability problem.
\end{itemize}
Then, Lemma~\ref{lm:approachability-via-regret} applies and
every regret guarantee for the auxiliary OLO algorithm yields an
upper bound on $\left< \sum_{t=1}^Tr_t, x \right>$ for all $x\in \mathcal{X}$.

\section{FTRL-type algorithms}
\label{sec:ftrl-type-algorithms}

We now apply the previous conversion scheme to FTRL
algorithms~\citep{nesterov2009primal,shalev2007primal,shalev2007online}
(see also \citealp{gordon1999regret,gordon1999approximate} for an early version).
Importantly, regularizers with positive homogeneity of degree 2 will
yield a wide class of parameter-free and adaptive guarantees similar
to Blackwell's original algorithm while providing a new theoretical
insight. In particular, when such a regularizer also enjoys suitable
strong convexity, the corresponding bound will adapt to the realized
outcome norms without tuning a learning rate. Special cases will
include Blackwell's algorithm~\citep{blackwell1956analog} (and thus
the RM~\citep{hart2000simple} and CBA~\citep{grand2022solving}
algorithms) and the Polynomially Weighted
Average Forecaster~\citep{cesa2003potential}, illustrating the unifying
character of this construction. The algorithms we obtain below are also
related to potential-based approachability algorithms
proposed in \citet{hart2001general}, \citet{cesa2003potential}, and \citet{gordon2007no}, as
the Legendre--Fenchel transform of the regularizer plays the role of a
(possibly time-dependent) potential.

\begin{definition}
A function $h\colon \mathbb{R}^d\to \mathbb{R}\cup\{+\infty\}$ is a \emph{pre-regularizer} if it is proper,
strictly convex, and lower semicontinuous. Moreover, if
$\operatorname{dom}h^*=\mathbb{R}^d$, then $h$ is said to be a \emph{regularizer}.
\end{definition}
The above notation $h^*$ denotes the Legendre--Fenchel transform:
\[ h^*(y)=\sup_{x\in \mathbb{R}^d}\left\{ \left< y, x \right> - h(x) \right\},\quad y\in \mathbb{R}^d, \]
whose properties are recalled in Appendix~\ref{sec:convexity-tools}
for completeness. The following proposition gives several common
sufficient conditions for a pre-regularizer to be a regularizer.
\begin{proposition}[{\citealp[Proposition~2]{juditsky2022unifying}}]
  \label{prop:reg-suff-cond}
  Let $h$ be a pre-regularizer.
\begin{enumerate}[(i)]
\item If $\operatorname{dom}h$ is bounded, then $h$ is a regularizer.
\item If $h$ is differentiable on
  $\mathcal{D}_h\coloneqq \operatorname{int}\operatorname{dom}h$ and $\nabla h(\mathcal{D}_h)=\mathbb{R}^d$,
  then $h$ is a regularizer.
\item If $h$ is strongly convex, then $h$ is a regularizer.
\end{enumerate}
\end{proposition}
The definition of FTRL algorithms involves the gradient of $h^*$, whose
existence is given by the following proposition.
\begin{proposition}[Differentiability of $h^*$]
  \label{prop:h-star-diff}
Let $h$ be a regularizer. Then, $h^*$ is differentiable on $\mathbb{R}^d$,
$\nabla h^*$ takes values in $\operatorname{dom}\partial h\subset \operatorname{dom}h$, and
\[ \nabla h^*(y)=\argmax_{x\in \mathbb{R}^d}\left\{ \left< y, x \right> - h(x) \right\}.  \]
\end{proposition}

We can now give the definition of a general FTRL-based approachability algorithm. Let $\mathcal{X},\mathcal{K}\subset \mathcal{C}^\circ$ be nonempty convex sets with $\mathcal{K}$ being a cone, $\mathfrak{a}\colon \mathcal{K}\to \mathcal{A}$
a relaxed oracle, 
and $(h_t)_{t\geqslant 1}$ be a sequence of regularizers such that for all
$t\geqslant 1$,
\[ \operatorname{dom}h_t=\mathcal{X}\quad \text{and}\quad \operatorname{dom}\partial h_t\subset \mathcal{X}\cap \mathcal{K}. \]
Then, the associated algorithm is given by
\begin{equation*}
\label{eq:ftrl}
\tag{FTRL}
a_t=\mathfrak{a}\left( \nabla h_t^*\left( \sum_{s=1}^{t-1}r_s \right) \right),\quad t\geqslant 1, 
\end{equation*}
where for all $t\geqslant 1$, $r_t=\rho(a_t,b_t)$ with $(b_t)_{t\geqslant 1}$ being the
actions in $\mathcal{B}$ chosen by Nature. The above is well-defined because 
$\mathfrak{a}$ is defined on $\mathcal{K}$, and thanks to
Proposition~\ref{prop:h-star-diff}, $\nabla h_t^*$ takes values in $\operatorname{dom}\partial h_t$
which is a subset of $\mathcal{K}$ by assumption.
Such an algorithm will be said to be defined by a \emph{constant
  regularizer} in cases where $(h_t)_{t\geqslant 1}$ is a \emph{constant sequence}.

\begin{example}[Blackwell's algorithm]
\label{ex:blackwell}
Let $\mathfrak{a}$ be an oracle. Blackwell's algorithm,
in the context of a closed convex cone target, is defined as
\begin{equation}
\label{eq:blackwell}
a_t=\mathfrak{a}\left( \sum_{s=1}^{t-1}r_s-\Pi_{\mathcal{C}}\left( \sum_{s=1}^{t-1}r_s \right)  \right),\quad t\geqslant 1,  
\end{equation}
which, using Moreau's decomposition (Theorem~\ref{thm:moreau}), rewrites as
\begin{align*}
a_t&=\mathfrak{a}\left( \Pi_{\mathcal{C}^\circ }\left( \sum_{s=1}^{t-1}r_s \right)  \right)=\mathfrak{a}\left( \argmin_{x\in \mathcal{C}^\circ }\left\| x-\sum_{s=1}^{t-1}r_s \right\|_2^2 \right) \\
  &=\mathfrak{a}\left( \argmax_{x\in \mathbb{R}^d}\left\{ \left< \sum_{s=1}^{t-1}r_s, x \right> - \frac{1}{2}\left\| x \right\|_2^2-I_{\mathcal{C}^\circ }(x) \right\}  \right)\\
  &=\mathfrak{a} \left( \nabla h^*\left( \sum_{s=1}^{t-1}r_s \right)  \right), 
\end{align*}
where the regularizer is \(h\coloneqq \frac{1}{2}\left\|\,\cdot\,\right\|_2^2+I_{\mathcal{C}^\circ }\),
function $I_{\mathcal{C}^\circ }$ being the convex indicator function of set $\mathcal{C}^\circ$.
Therefore, Blackwell's algorithm is indeed a special case of
\eqref{eq:ftrl}\footnote{See \citet{kwon2016mirror,kwon2021refined}
  for a slightly different connection between Blackwell's algorithm
  and FTRL. Independently, in the special case of regret minimization on the
  simplex, the connection between RM and FTRL was noted in an
  unpublished document by Niccol\`{o} Cesa-Bianchi dated October 14, 2015.}.
\end{example}

\begin{example}[\(\ell^p\) regularization]
Let \(p>1\). An important special case is the algorithm corresponding to constant regularizer
\(h=\frac{1}{2}\left\|\,\cdot\,\right\|_p^2+I_{\mathcal{C}^\circ }\).
In the context of regret minimization on the simplex (see Section~\ref{sec:regr-minim-simpl}), this will recover the \emph{Polynomially Weighted Average Forecaster} \citep{cesa2003potential}.
\end{example}

\begin{theorem}
\label{thm:ftrl}
Let $T\geqslant 1$ and $x\in \mathcal{X}$.
\begin{enumerate}[(i)]
\item\label{item:ftrl-inf} Then,
\[ \left< \sum_{t=1}^Tr_t,x \right> \leqslant \inf_{\lambda>0}\frac{h_{T+1}(\lambda x)+h^*_{T+1}\left( \sum_{t=1}^Tr_t \right) }{\lambda}. \]
\item\label{item:ftrl-2-hom} If $h_{T+1}$ is positively homogeneous of degree 2, 
\[ \left< \sum_{t=1}^Tr_t,x \right> \leqslant 2\sqrt{h_{T+1}(x)\cdot  h_{T+1}^*\left( \sum_{t=1}^Tr_t \right) }. \]
Moreover, 
let $\left\|\,\cdot\,\right\|$ be a norm and
$B$ the associated closed unit ball. If $\mathcal{X}=\mathcal{C}^\circ$,
\[ \operatorname{dist}_{\left\|\,\cdot\,\right\|_*}\! \left( \frac{1}{T}\sum_{t=1}^Tr_t,\ \mathcal{C} \right)\leqslant \frac{2}{T}\sqrt{\left( \sup_{x\in \mathcal{C}^\circ \cap B}h_{T+1}(x)  \right)\cdot h_{T+1}^*\left( \sum_{t=1}^Tr_t \right)}.   \] In this distance bound, we use the convention $0\cdot(+\infty)=0$.
\item\label{item:ftrl-strong-convexity} If for all $t\geqslant 1$, $h_{t+1}\geqslant h_t$ and $h_t$ is
  $K_t$-strongly convex for a norm $\left\|\,\cdot\,\right\|_{(t)}$, then
  \[ h^*_{T+1}\left(\sum_{t=1}^Tr_t\right)\leqslant h_1^*(0)+\sum_{t=1}^T\frac{\left\| r_t \right\|_{(t*)}^2}{2K_t}, \]
  where $\left\|\,\cdot\,\right\|_{(t*)}$ denotes the dual norm of $\left\|\,\cdot\,\right\|_{(t)}$.
\end{enumerate}
\end{theorem}
\begin{proof}
  Our general approach combines classical FTRL regret bounds
  (see, e.g., \citealp[Lemma~1 and its proof]{orabona2013dimension},
  and Proposition~\ref{prop:ftrl-regret} for increasing regularizers)
  with Lemma~\ref{lm:approachability-via-regret} above.
  We here present an alternative proof. Using the Fenchel--Young
  inequality (Proposition~\ref{prop:fenchel-ineq}), for all $\lambda>0$,
  \[ \left< \sum_{t=1}^Tr_t,\lambda x \right> \leqslant h_{T+1}(\lambda x)+h_{T+1}^*\left( \sum_{t=1}^Tr_t \right),  \]
  where $h_{T+1}(\lambda x)$ may be infinite. Dividing by $\lambda$ and taking the
  infimum gives \eqref{item:ftrl-inf}.

  We now turn to \eqref{item:ftrl-2-hom}.
  If $h_{T+1}$ is positively homogeneous of degree $2$, for all
  $x\in \mathcal{X}$, $h_{T+1}(\lambda x)=\lambda^2h_{T+1}(x)$. Moreover, both $h_{T+1}$ and
  $h_{T+1}^*$ are nonnegative by Proposition~\ref{prop:pos-hom-2}.
  Therefore, if either $h_{T+1}(x)$ or $h_{T+1}^*\left(\sum_{t=1}^Tr_t\right)$ is
  zero, 
\[ \inf_{\lambda>0}\left\{ \lambda \cdot h_{T+1}(x)+\frac{h_{T+1}^*\left(\sum_{t=1}^Tr_t\right)}{\lambda}  \right\}=0, \]
  and otherwise it is attained for
  $\lambda=\sqrt{h_{T+1}^*\left(\sum_{t=1}^Tr_t\right)/h_{T+1}(x)}$ and equals
  \[ 2\sqrt{h_{T+1}(x)\cdot h_{T+1}^*\left(\sum_{t=1}^Tr_t\right)}. \]
  In the case where the common domain $\mathcal{X}$ of the regularizers is
  $\mathcal{C}^\circ$, the upper bound on the distance to the target is obtained by
  taking the maximum over $x\in \mathcal{C}^\circ\cap B$ and applying 
  Lemma~\ref{lm:distance-as-max-dot-prod}.

  Regarding \eqref{item:ftrl-strong-convexity},
  first note that assumption $h_{t+1}\geqslant h_t$ implies $h_{t+1}^*\leqslant h_t^*$. Besides,
  remember that the algorithm writes
  \[ R_t=\sum_{s=1}^tr_s,\quad  a_{t+1}=\mathfrak{a}(\nabla h_{t+1}^*(R_t)),\quad t\geqslant 0. \]
  By definition of relaxed oracle,
  $\left<r_{t},\nabla h_{t}^{*}(R_{t-1})\right>\leqslant0$ for all $t\geqslant1$.
  Using also $h_{t+1}^{*}\leqslant h_{t}^{*}$ gives
  \begin{align*}
  h_{T+1}^{*}(R_{T})
  &=h_{1}^{*}(0)+\sum_{t=1}^{T}
    \left(h_{t+1}^{*}(R_{t})-h_{t}^{*}(R_{t-1})\right)\\
  &\leqslant h_{1}^{*}(0)+\sum_{t=1}^{T}
    \left(h_{t}^{*}(R_{t})-h_{t}^{*}(R_{t-1})
    -\left<r_{t},\nabla h_{t}^{*}(R_{t-1})\right>\right)\\
  &=h_{1}^{*}(0)+\sum_{t=1}^{T}D_{h_{t}^{*}}(R_{t},R_{t-1})\\
  &\leqslant h_{1}^{*}(0)+\sum_{t=1}^{T}
    \frac{\left\|r_{t}\right\|_{(t*)}^{2}}{2K_{t}},
  \end{align*}
  where $D_{h_t^*}$ denotes the Bregman divergence associated with
  $h_t^*$, and where the last inequality simply applies the consequence of strong
  convexity from Proposition~\ref{prop:strong-convexity-smoothness}.
\end{proof}

Combining assumptions \eqref{item:ftrl-2-hom} and
\eqref{item:ftrl-strong-convexity} of the above theorem in the case of
a constant 2-positively homogeneous regularizer $h$ that is $K$-strongly convex with respect to
a given norm $\left\|\,\cdot\,\right\|$, the guarantee writes
\[ \left< \sum_{t=1}^{T}r_t, x \right> \leqslant \sqrt{\frac{2h(x)}{K}\sum_{t=1}^{T}\left\| r_t \right\|_{*}^2}. \]
This guarantee requires no prior knowledge on the norm of the outcome vectors, nor
on the time-horizon $T$, and adapts to the realized sum of the squared
outcome vector norms.
In the context of approachability, this solves the classical \emph{two
  regret bound terms that need to be balanced through tuning} issue,
and provides a generic construction of parameter-free and adaptive algorithms.
Bounds that scale with the square root of the sum of squared norms of
the realized outcome vectors have appeared in
\citet[Corollary~1]{cesa2003potential} for the Polynomially Weighted
Average Forecaster in the context of regret
minimization on the simplex
and in \citet{grand2022solving} and \citet[Theorem~3.1]{kwon2023blackwell} 
for Blackwell's algorithm with conic targets.
The more general bound \eqref{item:ftrl-2-hom} retains
$h^{*}(R_{T})$, which can be much smaller than its upper bound
$\frac{1}{2K}\sum_{t=1}^{T}\left\|r_{t}\right\|_{*}^{2}$ and thus 
provides a somewhat \emph{stronger adaptivity}.
 This aspect will be discussed in particular in Sections~\ref{sec:bound-payoff-vect} and
\ref{sec:unbo-payoff-vect} in the context of unconstrained OLO where
$h_{T+1}^*(R_T)$ will be, in some cases, smaller by a factor of nearly $1/T$ than its
explicit upper bound.

This section emphasizes 2-positively homogeneous regularizers,
which yield parameter-free and adaptive guarantees.
In Sections~\ref{sec:bound-payoff-vect} and \ref{sec:unbo-payoff-vect},
we will also consider regularizers in which only some terms are
2-positively homogeneous, while still achieving strong adaptivity
for unconstrained OLO.

In the case of Blackwell's algorithm (presented in
Example~\ref{ex:blackwell} above), the corresponding regularizer
$\frac{1}{2}\left\|\,\cdot\,\right\|_2^2+I_{\mathcal{C}^\circ}$ has $\mathcal{C}^\circ$ as domain, is
indeed positively homogeneous of degree 2, and is 1-strongly convex
for $\left\|\,\cdot\,\right\|_2$ (see Proposition~\ref{prop:classic-str-cvx}).
The following corollary follows.
\begin{corollary}[Blackwell's algorithm]
  \label{cor:blackwell}
Assume that $\mathfrak{a}$ is an oracle and let $T\geqslant1$.
\begin{enumerate}[(i)]
\item For all $x\in\mathcal{C}^{\circ}$, Blackwell's algorithm
  \eqref{eq:blackwell} guarantees,
  \[
  \left<\frac{1}{T}\sum_{t=1}^{T}r_{t},x\right>
  \leqslant\frac{\left\|x\right\|_{2}}{T}
  \left\|\Pi_{\mathcal{C}^{\circ}}\!\left(\sum_{t=1}^{T}r_{t}\right)\right\|_{2}
  \leqslant\frac{\left\|x\right\|_{2}}{T}
  \sqrt{\sum_{t=1}^{T}\left\|r_{t}\right\|_{2}^{2}}.
  \]
\item In particular,
\[
\operatorname{dist}_{2}\!\left(\frac{1}{T}\sum_{t=1}^{T}r_{t},\ \mathcal{C}\right)
=\frac{1}{T}\left\|\Pi_{\mathcal{C}^{\circ}}\!\left(\sum_{t=1}^{T}r_{t}\right)\right\|_{2}
\leqslant\frac{1}{T}\sqrt{\sum_{t=1}^{T}\left\|r_{t}\right\|_{2}^{2}}.
\]
\item If there exists $M>0$ such that $\left\|r_{t}\right\|_{2}\leqslant M$ for
  all $t\geqslant1$, then
\[
\operatorname{dist}_{2}\!\left(\frac{1}{T}\sum_{t=1}^{T}r_{t},\ \mathcal{C}\right)
\leqslant\frac{M}{\sqrt{T}}.
\]
\end{enumerate}
\end{corollary}
\begin{proof}
For $h=\frac{1}{2}\left\|\,\cdot\,\right\|_{2}^{2}+I_{\mathcal{C}^{\circ}}$,
Proposition~\ref{prop:lp-regularizer} and Moreau's decomposition give
\[
h^{*}(y)=\frac{1}{2}\operatorname{dist}_{2}(y,\mathcal{C})^{2}
=\frac{1}{2}\left\|\Pi_{\mathcal{C}^{\circ}}(y)\right\|_{2}^{2}.
\]
The first assertion follows from Theorem~\ref{thm:ftrl}, since $h$ is
positively homogeneous of degree $2$, is $1$-strongly convex with respect
to $\left\|\,\cdot\,\right\|_{2}$, and satisfies $h^{*}(0)=0$.
The equality in the second assertion also uses that $\mathcal{C}$ is a cone.
The last assertion follows from $\sum_{t=1}^{T}\left\|r_{t}\right\|_{2}^{2}\leqslant TM^{2}$.
\end{proof}

\begin{corollary}[FTRL with $\ell^{p}$ regularization]
  \label{cor:ftrl-lp}
Let $1<p\leqslant2$, $q=p/(p-1)$, and
consider regularizer $h=\frac{1}{2}\left\|\,\cdot\,\right\|_{p}^{2}+I_{\mathcal{C}^{\circ}}$.
Write $\operatorname{dist}_{q}$ for distance in the norm $\left\|\,\cdot\,\right\|_{q}$.
Assume that $\mathfrak{a}$ is an oracle and let $x\in\mathcal{C}^{\circ}$ and $T\geqslant1$.
\begin{enumerate}[(i)]
\item The \eqref{eq:ftrl} algorithm with constant regularizer $h$ guarantees
\[
\left<\frac{1}{T}\sum_{t=1}^{T}r_{t},x\right>
\leqslant\frac{\left\|x\right\|_{p}}{T}
\operatorname{dist}_{q}\!\left(\sum_{t=1}^{T}r_{t},\mathcal{C}\right)
\leqslant\frac{\left\|x\right\|_{p}}{T}
\sqrt{\frac{1}{p-1}\sum_{t=1}^{T}\left\|r_{t}\right\|_{q}^{2}}.
\]
\item In particular, if $d\geqslant2$, $q=\max\{2,2\log d\}$ and $p=q/(q-1)$,
\[
\left<\frac{1}{T}\sum_{t=1}^{T}r_{t},x\right>
\leqslant\frac{\left\|x\right\|_{p}}{T}
\sqrt{2e\log d\sum_{t=1}^{T}\left\|r_{t}\right\|_{\infty}^{2}}.
\]
Moreover, if there exists $M>0$ such that $\left\|r_{t}\right\|_{\infty}\leqslant M$ for all $t\geqslant1$,
\[
\left<\frac{1}{T}\sum_{t=1}^{T}r_{t},x\right>
\leqslant M\left\|x\right\|_{p}\sqrt{\frac{2e\log d}{T}}.
\]
\end{enumerate}
\end{corollary}
\begin{proof}
By Proposition~\ref{prop:lp-regularizer},
$h^{*}(y)=\frac{1}{2}\operatorname{dist}_{q}(y,\mathcal{C})^{2}$,
$h^{*}(0)=0$, and $h$ is $(p-1)$-strongly convex with respect to
$\left\|\,\cdot\,\right\|_{p}$.
Combining these identities with Theorem~\ref{thm:ftrl} gives the first assertion.
Besides, the norms are compared as follows. For $t\geqslant1$,
\[
\frac{\left\|r_{t}\right\|_{q}^{2}}{p-1}
\leqslant(q-1)d^{2/q}\left\|r_{t}\right\|_{\infty}^{2}
=e(2\log d-1)\left\|r_{t}\right\|_{\infty}^{2}
\leqslant2e\log d\,\left\|r_{t}\right\|_{\infty}^{2}
\]
in the case $d\geqslant3$ and
$\left\|r_{t}\right\|_{2}^{2}\leqslant2\left\|r_{t}\right\|_{\infty}^{2}$ when $d=2$.
The result follows.
\end{proof}

\section{OMD-type algorithms}
\label{sec:omd-type-algorithms}

We now apply the conversion scheme from Section~\ref{sec:from-regr-appr} to
Online Mirror Descent (OMD). 
The most basic example of OMD is Online (Projected) Gradient Descent:
we call the corresponding approachability algorithm the Greedy
Blackwell algorithm, which in turn contains RM$^{+}$ and CBA$^{+}$ as
special cases\footnote{The link between RM$^{+}$ and OGD was established
in \citet{farina2020faster} and independently in
\citet{flaspohler2021online}. On the other hand, CBA$^{+}$ was
explicitly defined with the help of OGD \citep{grand2022solving}.}.
In addition to OMD being a central family of regret minimizers,
one important motivation for converting them for approachability
is the practical success of such algorithms in
the context of solving games\footnote{For extensive-form games in particular, 
RM$^{+}$ is a building block of CFR$^+$, which has shown substantial
empirical improvements over vanilla CFR (which is based on RM)
\citep{tammelin2014solving}}. Similarly, \citet{grand2022solving} demonstrate
strong empirical performance for CBA$^{+}$ (over CBA) in their saddle-point
settings \citep{grand2022solving}.

OMD algorithms are defined with the help of \emph{mirror maps}. We here use
the assumptions and properties from \citet{juditsky2022unifying}.
Analogously to FTRL-based algorithms, 2-positively homogeneous mirror
maps will yield parameter-free and adaptive guarantees.

Throughout the section, $\mathcal{X}\subset \mathbb{R}^d$ will be a nonempty closed convex set.
\begin{definition}
  \label{def:mirror-maps}
Let $H\colon \mathbb{R}^d\to \mathbb{R}\cup\{+\infty\}$. Denote
$\mathcal{D}_H\coloneqq \operatorname{int}\operatorname{dom}H$. $H$ is a \emph{mirror
  map} compatible with $\mathcal{X}$ if
\begin{enumerate}[(i)]
\item\label{item:H-lsc-strict-convex} $H$ is lower semicontinuous, strictly convex, and differentiable on $\mathcal{D}_H$,
\item\label{item:gradient-all-values} the gradient of $H$ takes all possible values, i.e.\
  $\nabla H(\mathcal{D}_H)=\mathbb{R}^d$,
\item $\mathcal{X}\subset \operatorname{cl}\mathcal{D}_H$,
\item $\mathcal{X}\cap \mathcal{D}_H\neq \varnothing$.
\end{enumerate}
Denote by $D_H$ its Bregman divergence:
\[ D_H(x',x)=H(x')-H(x)-\left< \nabla H(x), x'-x \right> ,\quad x'\in \operatorname{dom}H,\ x\in \mathcal{D}_H. \]
\end{definition}

\begin{proposition}[{\citealp[Proposition~1]{juditsky2022unifying}}]
  \label{prop:mirror-maps}
Let $H$ be a mirror map compatible with $\mathcal{X}$, $H^*$ its
Legendre--Fenchel transform. Then,
\begin{enumerate}[(i)]
\item\label{item:H-star-dom} $\operatorname{dom}H^*=\mathbb{R}^d$,
\item\label{item:H-star-diff} $H^*$ is differentiable on $\mathbb{R}^d$,
\item\label{item:H-star-image} $\nabla H^*(\mathbb{R}^d)=\mathcal{D}_H$,
\item\label{item:gradient-H-star-inverse} For $x\in \mathcal{D}_H$ and $y\in \mathbb{R}^d$, $\nabla H^*(\nabla H(x))=x$ and $\nabla H(\nabla H^*(y))=y$.
\end{enumerate}
\end{proposition}
\begin{proposition}[OMD iteration is well-defined, {\citealp[Theorem~1]{juditsky2022unifying}}]
  \label{prop:omd-iteration}
Let $H$ be a mirror map compatible with $\mathcal{X}$, $x\in \mathcal{D}_H$, $u\in \mathbb{R}^d$ and
consider
\[ x'=\argmax_{x''\in \mathcal{X}}\left\{ \left< u, x'' \right> - D_H(x'',x) \right\}.  \]
Then, $x'\in \mathcal{X}\cap \mathcal{D}_H$ and can also be written
\begin{align*}
x'&=\argmax_{x''\in \mathcal{X}}\left\{ \left< \nabla H(x)+u, x'' \right> - H(x'') \right\} \\
  &=\argmin_{x''\in \mathcal{X}}D_H(x'',\nabla H^*(\nabla H(x)+u)).
\end{align*}
\end{proposition}

Let $\mathcal{K}$ be dense convex subcone of $\mathcal{C}^\circ$ and 
$\mathfrak{a}\colon \mathcal{K}\to \mathcal{A}$ be a relaxed oracle.
Let $H$ be a mirror map compatible with $\mathcal{X}$ and such that 
$\mathcal{X}\cap \mathcal{D}_{H}\subset \mathcal{K}$. The associated approachability algorithm is defined as follows.
Let $x_1\in \mathcal{X}\cap \mathcal{D}_{H}$, $a_1=\mathfrak{a}(x_1)$ and for all $t\geqslant 1$,
\begin{equation*}
\label{eq:OMD}
\tag{OMD}
x_{t+1}=\argmax_{x\in \mathcal{X}}\left\{ \left< \nabla H(x_t)+r_t, x \right> - H(x) \right\}\quad \text{and}\quad a_{t+1}=\mathfrak{a}(x_{t+1}).  
\end{equation*}

In the case of the Online Gradient Descent (OGD)
regret minimizer, 
we call the corresponding
approachability algorithm the \emph{Greedy Blackwell} algorithm.
It is an extension of both RM$^{+}$ and CBA$^{+}$. 
\begin{example}[Greedy Blackwell algorithm]
    \label{ex:greedy-blackwell}
    Assume $\mathcal{X}=\mathcal{C}^\circ$ and that $\mathfrak{a}\colon \mathcal{C}^\circ \to \mathcal{A}$ is an oracle. Then the Greedy Blackwell
    algorithm writes $x_1=0$ and for $t\geqslant 1$,
\begin{equation}
\label{eq:greedy-blackwell}
x_{t+1}=\Pi_{\mathcal{C}^\circ }(x_t+r_t)\qquad \text{and}\qquad a_{t+1}=\mathfrak{a}(x_{t+1}), 
\end{equation}
which can be rewritten, using \(H=\frac{1}{2}\left\|\,\cdot\,\right\|_2^2\) as
\begin{align*}
x_{t+1}&=\argmin_{x\in \mathcal{C}^\circ }\frac{1}{2}\left\| x_t+r_t-x \right\|_2^2=\argmin_{x\in \mathcal{C}^\circ }\left\{ - \left< x_t+r_t, x \right> + \frac{1}{2}\left\| x \right\|_2^2 \right\}\\
  &=\argmax_{x\in \mathcal{C}^\circ }\left\{ \left< \nabla H(x_t)+r_t, x \right> - H(x) \right\}, 
\end{align*}
which corresponds to \eqref{eq:OMD}.
\end{example}

Although it is possible to consider OMD with time-dependent mirror
maps (analogously to FTRL with time-dependent regularizers), the
corresponding regret bounds involve Bregman divergences between points
$x_t$ and comparators $x\in \mathcal{X}\cap \operatorname{dom}H$, for which estimates
are rarely available when the comparator-domain
$\mathcal{X}\cap \operatorname{dom}H$ is unbounded. In particular, we will use 2-positively homogeneous mirror maps on cone comparator
domains, which need not be bounded. We thus
restrict, for simplicity, to mirror maps that are constant over time.
\begin{theorem}
    \label{thm:omd}
  Let $x\in \mathcal{C}^\circ$ and $T\geqslant 1$.
\begin{enumerate}[(i)]
\item\label{item:omd-bound} Then,
  \[ \left< \sum_{t=1}^{T}r_t, x \right> \leqslant \inf_{\substack{\lambda>0\\\lambda x\in \mathcal{X}\cap \operatorname{dom}H}}\frac{D_H(\lambda x,x_1)+\sum_{t=1}^{T}D_{H^*}(\nabla H(x_t)+r_t,\nabla H(x_t))}{\lambda}, \]
  where $D_H$ and $D_{H^*}$ denote Bregman divergences, and $\inf_{}\varnothing=+\infty$ by convention.
\item\label{item:omd-hom-2} Suppose that $\mathcal{X}\cap \operatorname{dom}H$ is a
  convex cone, that $H$ is positively homogeneous of degree 2,
  and that $x_1=0$. Then, for $x\in\mathcal{X}\cap\operatorname{dom}H$,
  \[ \left< \sum_{t=1}^{T}r_t, x \right> \leqslant 2\sqrt{H(x)\left( \sum_{t=1}^{T}D_{H^*}(\nabla H(x_t)+r_t,\nabla H(x_t)) \right) }. \]
Moreover, let $\left\|\,\cdot\,\right\|$ be a norm and $B$ the
associated closed unit ball.
If $\mathcal{X}=\mathcal{C}^\circ$, 
\[ \operatorname{dist}_{\left\|\,\cdot\,\right\|_*}\! \left( \frac{1}{T}\sum_{t=1}^T r_t,\ \mathcal{C} \right)  \leqslant \frac{2}{T}\sqrt{\left(  \max_{x\in \mathcal{C}^\circ \cap B}H(x) \right)\sum_{t=1}^TD_{H^*}(\nabla H(x_t)+r_t,\nabla H(x_t))}. \]
\item\label{item:omd-strongly-convex} Let $K>0$. If $H$ is $K$-strongly convex for a norm
  $\left\|\,\cdot\,\right\|$, then for all $t\geqslant 1$,
  \[ D_{H^*}(\nabla H(x_t)+r_t,\nabla H(x_t))\leqslant \frac{1}{2K}\left\| r_t \right\|_*^2. \]
\end{enumerate}
\end{theorem}
\begin{proof}
Let \(x\in \mathcal{C}^\circ\) and \(\lambda>0\).
Applying Lemma~\ref{lm:approachability-via-regret} together with the
regret bound for OMD from Proposition~\ref{prop:omd-regret} and the properties of \(H\) gives
the general guarantee \eqref{item:omd-bound}.
We now turn to \eqref{item:omd-hom-2}.
Under these assumptions, according to Proposition~\ref{prop:pos-hom-2}, $H(0)=0$ and $\nabla H(0)=0$, so for all $x\in \mathcal{X}$,
\[ D_H(\lambda x,0)=\lambda^2H(x). \] Taking the infimum over
$\lambda>0$ then gives the bound. The upper bound
\eqref{item:omd-strongly-convex} on the Bregman divergences follows
from Proposition~\ref{prop:strong-convexity-smoothness}.
\end{proof}

\begin{corollary}[Greedy Blackwell algorithm]
  \label{cor:greedy-blackwell}
Assume $\mathcal{X}=\mathcal{C}^{\circ}$ and that
$\mathfrak{a}\colon\mathcal{C}^{\circ}\to\mathcal{A}$ is an oracle.
Let $H=\frac{1}{2}\left\|\,\cdot\,\right\|_{2}^{2}$ on
$\mathbb{R}^{d}$ and $T\geqslant1$.
The Greedy Blackwell algorithm from Example~\ref{ex:greedy-blackwell}
guarantees the following bounds.
\begin{enumerate}[(i)]
\item For all $x\in\mathcal{C}^{\circ}$,
\[\left<\frac{1}{T}\sum_{t=1}^{T}r_{t},x\right>\leqslant\frac{\left\|x\right\|_{2}}{T}\sqrt{2\sum_{t=1}^{T}D_{H^{*}}(x_{t}+r_{t},x_{t})}=\frac{\left\|x\right\|_{2}}{T}\sqrt{\sum_{t=1}^{T}\left\|r_{t}\right\|_{2}^{2}}.\]
\item In particular,
\[\operatorname{dist}_{2}\!\left(\frac{1}{T}\sum_{t=1}^{T}r_{t},\ \mathcal{C}\right)\leqslant\frac{1}{T}\sqrt{2\sum_{t=1}^{T}D_{H^{*}}(x_{t}+r_{t},x_{t})}=\frac{1}{T}\sqrt{\sum_{t=1}^{T}\left\|r_{t}\right\|_{2}^{2}}.\]
\item If there exists $M>0$ such that $\left\|r_{t}\right\|_{2}\leqslant M$
for all $t\geqslant1$, then
\[
\operatorname{dist}_{2}\!\left(\frac{1}{T}\sum_{t=1}^{T}r_{t},\ \mathcal{C}\right)
\leqslant\frac{M}{\sqrt{T}}.
\]
\end{enumerate}
\end{corollary}
\begin{proof}
Apply Theorem~\ref{thm:omd} with $\mathcal{X}=\mathcal{C}^{\circ}$,
$x_{1}=0$ and the positively homogeneous mirror map
$H=\frac{1}{2}\left\|\,\cdot\,\right\|_{2}^{2}$, which corresponds to
the Greedy Blackwell algorithm as explained in
Example~\ref{ex:greedy-blackwell}. Since $H^{*}=H$ and
$\nabla H(x_{t})=x_{t}$,
\[
D_{H^{*}}(x_{t}+r_{t},x_{t})=\frac{1}{2}\left\|r_{t}\right\|_{2}^{2}.
\]
The distance bound follows by taking the supremum over
$x\in\mathcal{C}^{\circ}$ with $\left\|x\right\|_{2}\leqslant1$ and
applying Lemma~\ref{lm:distance-as-max-dot-prod}.
\end{proof}

\begin{corollary}[OMD with \(\ell^{p}\) mirror map]
  \label{cor:omd-lp}
Let $1<p\leqslant2$, $q=p/(p-1)$ and
$H=\frac{1}{2}\left\|\,\cdot\,\right\|_{p}^{2}$ on $\mathbb{R}^{d}$.
Assume $\mathcal{X}=\mathcal{C}^{\circ}$ and that
$\mathfrak{a}\colon\mathcal{C}^{\circ}\to\mathcal{A}$ is an oracle.
Let $T\geqslant1$. The \eqref{eq:OMD} algorithm with mirror map $H$
and $x_{1}=0$ guarantees the following bounds.
\begin{enumerate}[(i)]
\item For all $x\in\mathcal{C}^{\circ}$,
\begin{align*}
\left<\frac{1}{T}\sum_{t=1}^{T}r_{t},x\right>
&\leqslant\frac{\left\|x\right\|_{p}}{T}
\sqrt{2\sum_{t=1}^{T}D_{H^{*}}\left(\nabla H(x_{t})+r_{t},\nabla H(x_{t})\right)}\\
&\leqslant\frac{\left\|x\right\|_{p}}{T}
\sqrt{\frac{1}{p-1}\sum_{t=1}^{T}\left\|r_{t}\right\|_{q}^{2}}.
\end{align*}
\item In particular,
\begin{align*}
\operatorname{dist}_{q}\!\left(\frac{1}{T}\sum_{t=1}^{T}r_{t},\ \mathcal{C}\right)
&\leqslant\frac{1}{T}
\sqrt{2\sum_{t=1}^{T}D_{H^{*}}\left(\nabla H(x_{t})+r_{t},\nabla H(x_{t})\right)}\\
&\leqslant\frac{1}{T}\sqrt{\frac{1}{p-1}\sum_{t=1}^{T}\left\|r_{t}\right\|_{q}^{2}}.
\end{align*}
\item If $d\geqslant2$, $q=\max\left\{2,2\log d\right\}$ and
$p=q/(q-1)$, then, for all $x\in\mathcal{C}^{\circ}$,
\[
\left<\frac{1}{T}\sum_{t=1}^{T}r_{t},x\right>
\leqslant\frac{\left\|x\right\|_{p}}{T}
\sqrt{2e\log d\sum_{t=1}^{T}\left\|r_{t}\right\|_{\infty}^{2}},
\]
and
\[
\operatorname{dist}_{q}\!\left(\frac{1}{T}\sum_{t=1}^{T}r_{t},\ \mathcal{C}\right)
\leqslant\frac{1}{T}\sqrt{2e\log d\sum_{t=1}^{T}\left\|r_{t}\right\|_{\infty}^{2}}.
\]
Moreover, if there exists $M>0$ such that
$\left\|r_{t}\right\|_{\infty}\leqslant M$ for all $t\geqslant1$, then
\[
\left<\frac{1}{T}\sum_{t=1}^{T}r_{t},x\right>
\leqslant M\left\|x\right\|_{p}\sqrt{\frac{2e\log d}{T}}
\]
for all $x\in\mathcal{C}^{\circ}$, and
\[
\operatorname{dist}_{q}\!\left(\frac{1}{T}\sum_{t=1}^{T}r_{t},\ \mathcal{C}\right)
\leqslant M\sqrt{\frac{2e\log d}{T}}.
\]
\end{enumerate}
\end{corollary}
\begin{proof}
The mirror map $H$ is positively homogeneous of degree $2$ and
$(p-1)$-strongly convex with respect to $\left\|\,\cdot\,\right\|_{p}$
by Proposition~\ref{prop:lp-mirror-maps}, and
$H^{*}=\frac{1}{2}\left\|\,\cdot\,\right\|_{q}^{2}$.
Theorem~\ref{thm:omd} gives the first bound and the upper bound on its
sum of Bregman divergences. Taking the supremum over
$x\in\mathcal{C}^{\circ}$ with $\left\|x\right\|_{p}\leqslant1$ gives
the distance bound by Lemma~\ref{lm:distance-as-max-dot-prod}.
For the logarithmic bounds, the norm comparison in the proof of
Corollary~\ref{cor:ftrl-lp} gives
\[
\frac{\left\|r_{t}\right\|_{q}^{2}}{p-1}
\leqslant2e\log d\,\left\|r_{t}\right\|_{\infty}^{2}.
\]
\end{proof}

\section{Regret minimization on the simplex}
\label{sec:regr-minim-simpl}

In this section, we illustrate the unifying character of our approach in the context of
regret minimization on the simplex.
We first recall the reduction, due to \citet{hart2000simple}, of OLO on
the simplex to an approachability problem. The Blackwell and Greedy
Blackwell algorithms then yield the celebrated Regret Matching
(RM)~\citep{hart2001general} and Regret Matching$^{+}$ (RM$^{+}$)~\citep{tammelin2014solving} algorithms respectively.
The $\ell^{p}$-FTRL and $\ell^{p}$-OMD algorithms from
Corollaries~\ref{cor:ftrl-lp} and \ref{cor:omd-lp} yield the
Polynomially Weighted Average Forecaster~\citep{cesa2003potential} and Polynomial RM$^{+}$~\citep{dorazio2020regret,flaspohler2021online}. 
We call these algorithms $\ell^{p}$-RM and $\ell^{p}\text{-RM}^{+}$,
respectively, to emphasize their relation to RM and $\text{RM}^{+}$.
Parameter-free
and adaptive regret guarantees are recovered as immediate corollaries.
For $1<p\leqslant2$, we recover the regret bound of
\citet[Corollary~1]{cesa2003potential} in
Proposition~\ref{prop:lp-rm}.
For $\ell^{p}\text{-RM}^{+}$, we sharpen in
Proposition~\ref{prop:lp-rm-plus} the regret bounds that follow from
\citet[Theorem~4 and equation~(24)]{d2021optimistic} and
\citet[Lemmas~7--8 and Theorem~6]{flaspohler2021online}\footnote{without delay or optimistic predictions}.

Denote $\mathbbm{1}=(1,\dots,1)\in \mathbb{R}^{d}$.
In this section, $(a_{t})_{t\geqslant1}$ and $a$ denote actions and
comparators in the OLO problem on the simplex. As always, the payoff
vectors are denoted by $(u_{t})_{t\geqslant1}$.
\begin{proposition}[Orthant reduction, \citealp{hart2000simple}]
\label{prop:hmc}
Consider action
sets $\mathcal{A}=\Delta_d$, $\mathcal{B}=\mathbb{R}^d$, and outcome function
$\rho\colon (a,u)\mapsto u-\left< u, a \right>\mathbbm{1}$, and target set $\mathcal{C}=\mathbb{R}_-^d$. 
Let \(a_1\in \Delta_d\).
\begin{enumerate}[(i)]
\item\label{item:hmc-condition} The following map is an oracle.
\[ \mathfrak{a}(x)=
\begin{cases}
x/\left\| x \right\|_1&\text{if $x\neq 0$}\\
a_1&\text{if $x=0$},
\end{cases}
\quad x\in \mathbb{R}_+^d. \]
\item\label{item:hmc-regret} Let $(x_t)_{t\geqslant 1}$ and $(u_t)_{t\geqslant 1}$
  sequences in $\mathbb{R}_+^d$ and $\mathbb{R}^d$ respectively, 
  let $a_t=\mathfrak{a}(x_t)$ and $r_t=\rho(a_t,u_t)$ for all $t\geqslant 1$. Then, for all
  $T\geqslant 1$, and $a\in \Delta_d$
\[ \sum_{t=1}^T\left< u_t,a-a_t \right>=\left< \sum_{t=1}^Tr_t, a \right>.   \]
\end{enumerate}
\end{proposition}
The proof is in Appendix~\ref{sec:hmc}.

For $y\in \mathbb{R}^d$, denote $y_+$ the corresponding vector obtained by taking
the positive part in each component, in other words,
\[ y_+=\left( \max_{}(y_i,0) \right)_{1\leqslant i\leqslant d}.  \]
\begin{proposition}[\(\ell^{p}\)-RM]
  \label{prop:lp-rm}
Let $1<p\leqslant2$, $q=p/(p-1)$, $(u_{t})_{t\geqslant1}$ be a sequence in $\mathbb{R}^{d}$, and $a_{1}\in\Delta_{d}$. Set $R_{0}=0$ and define recursively, for all $t\geqslant1$,
\begin{align*}
a_{t}&=\begin{cases}
\displaystyle\frac{(R_{t-1})_{+}^{q-1}}{\left\|(R_{t-1})_{+}^{q-1}\right\|_{1}}&\text{if $(R_{t-1})_{+}\neq0$},\\
a_{1}&\text{otherwise},
\end{cases}\\
r_{t}&=u_{t}-\left<u_{t},a_{t}\right>\mathbbm{1},\\
R_{t}&=R_{t-1}+r_{t},
\end{align*}
where powers of vectors are taken component-wise. Then for all $T\geqslant1$,
\[
\max_{a\in\Delta_{d}}\sum_{t=1}^{T}\left<u_{t},a-a_{t}\right>
\leqslant\left\|(R_{T})_{+}\right\|_{q}
\leqslant\sqrt{(q-1)\sum_{t=1}^{T}\left\|u_{t}-\left<u_{t},a_{t}\right>\mathbbm{1}\right\|_{q}^{2}}.
\]
\end{proposition}
\begin{proof}
Let $H=\frac{1}{2}\left\|\,\cdot\,\right\|_{p}^{2}$ and $h=H+I_{\mathbb{R}_{+}^{d}}$. Proposition~\ref{prop:lp-regularizer} shows that applying the oracle from Proposition~\ref{prop:hmc} to $\nabla h^{*}(R_{t-1})$ gives the stated action, since the scalar factor cancels. The same proposition gives $h^{*}(R_{T})=\frac{1}{2}\left\|(R_{T})_{+}\right\|_{q}^{2}$ and $h^{*}(0)=0$. By Proposition~\ref{prop:classic-str-cvx}, $h$ is $(p-1)$-strongly convex for $1<p\leqslant2$. Theorem~\ref{thm:ftrl}, inequality~\eqref{item:ftrl-strong-convexity}, then yields
\[
\frac{1}{2}\left\|(R_{T})_{+}\right\|_{q}^{2}\leqslant\frac{q-1}{2}\sum_{t=1}^{T}\left\|r_{t}\right\|_{q}^{2}.
\]
By Proposition~\ref{prop:hmc},
\[
\max_{a\in\Delta_{d}}\sum_{t=1}^{T}\left<u_{t},a-a_{t}\right>
=\max_{1\leqslant i\leqslant d}(R_{T})_{i}
\leqslant\left\|(R_{T})_{+}\right\|_{q}.
\]
Combining the two inequalities proves the regret bound.
\end{proof}

\begin{proposition}[\(\ell^{p}\)-RM$^{+}$]
  \label{prop:lp-rm-plus}
Let $1<p\leqslant2$, $q=p/(p-1)$, $(u_{t})_{t\geqslant1}$ be a sequence in $\mathbb{R}^{d}$, and $a_{1}\in\Delta_{d}$. Set $x_{1}=0$ and define recursively, for all $t\geqslant1$,
\begin{align*}
a_{t}&=\begin{cases}
\displaystyle\frac{x_{t}^{q-1}}{\left\|x_{t}^{q-1}\right\|_{1}}&\text{if $x_{t}\neq0$},\\
a_{1}&\text{otherwise},
\end{cases}\\
r_{t}&=u_{t}-\left<u_{t},a_{t}\right>\mathbbm{1},\\
x_{t+1}&=(x_{t}+r_{t})_{+}.
\end{align*}
Then, 
\[
\delta_{t}\coloneqq\left\|x_{t}+r_{t}\right\|_{q}^{2}-\left\|(x_{t}+r_{t})_{+}\right\|_{q}^{2}\geqslant0,
\]
and for all $T\geqslant1$,
\[
\max_{a\in\Delta_{d}}\sum_{t=1}^{T}\left<u_{t},a-a_{t}\right>
\leqslant\left\|x_{T+1}\right\|_{q}
\leqslant\sqrt{\sum_{t=1}^{T}\left((q-1)\left\|u_{t}-\left<u_{t},a_{t}\right>\mathbbm{1}\right\|_{q}^{2}-\delta_{t}\right)}.
\]
\end{proposition}
\begin{proof}
We can prove by induction that $x_{T+1}\geqslant\sum_{t=1}^{T}r_{t}$ coordinate-wise. Proposition~\ref{prop:hmc} therefore gives, for each $a\in\Delta_{d}$,
\[
\sum_{t=1}^{T}\left<u_{t},a-a_{t}\right>=\left<\sum_{t=1}^{T}r_{t},a\right>\leqslant\left<x_{T+1},a\right>\leqslant\left\|x_{T+1}\right\|_{q}.
\]
Let $H=\frac{1}{2}\left\|\,\cdot\,\right\|_{p}^{2}$ on $\mathbb{R}^{d}$ and $h=H+I_{\mathbb{R}_{+}^{d}}$. Introduce the auxiliary primal iterates $\xi_{t}=\nabla H^{*}(x_{t})$. By Propositions~\ref{prop:lp-regularizer} and~\ref{prop:lp-mirror-maps}, $\nabla h^{*}(x_{t}+r_{t})=\nabla H^{*}((x_{t}+r_{t})_{+})=\xi_{t+1}$, and Proposition~\ref{prop:mirror-maps} gives $\nabla H(\xi_{t})=x_{t}$. Applying the oracle from Proposition~\ref{prop:hmc} to $\xi_{t}$ gives $a_{t}$, including when $\xi_{t}=0$, so $\xi_{t}$ are the OMD iterates in \eqref{eq:OMD}. Also $\left<\nabla H^{*}(x_{t}),r_{t}\right>=0$, since $\xi_{t}$ is a nonnegative multiple of $a_{t}$ (or is zero). Proposition~\ref{prop:classic-str-cvx} and Theorem~\ref{thm:omd}, inequality~\eqref{item:omd-strongly-convex}, give
\[
D_{H^{*}}(x_{t}+r_{t},x_{t})\leqslant\frac{q-1}{2}\left\|r_{t}\right\|_{q}^{2}.
\]
By the definition of $\delta_{t}$ and the Bregman divergence,
\[
\left\|x_{t+1}\right\|_{q}^{2}-\left\|x_{t}\right\|_{q}^{2}
=2D_{H^{*}}(x_{t}+r_{t},x_{t})-\delta_{t}.
\]
Summing proves the state bound.
\end{proof}

\begin{corollary}[Dimension-dependent bounds for \(\ell^{p}\)-RM and \(\ell^{p}\)-RM$^{+}$]
  \label{cor:lp-rm-dimension}
Let $1<p\leqslant2$, $q=p/(p-1)$, and consider either algorithm. For all $T\geqslant1$, the following bounds hold.
\begin{enumerate}[(i)]
\item If $\left\|u_{t}\right\|_{\infty}\leqslant L$ for all $t\geqslant1$, then
\[
\max_{a\in\Delta_{d}}\sum_{t=1}^{T}\left<u_{t},a-a_{t}\right>\leqslant2L d^{1/q}\sqrt{(q-1)T}.
\]
\item For $d\geqslant2$, choosing $q=\max\left\{2,2\log d\right\}$ and $p=q/(q-1)$ gives
\[
\max_{a\in\Delta_{d}}\sum_{t=1}^{T}\left<u_{t},a-a_{t}\right>\leqslant\sqrt{2e\log d\sum_{t=1}^{T}\left\|u_{t}-\left<u_{t},a_{t}\right>\mathbbm{1}\right\|_{\infty}^{2}}.
\]
Under the assumption of assertion (i), this bound is at most $2L\sqrt{2eT\log d}$.
\end{enumerate}
\end{corollary}
\begin{proof}
The first bound follows from $\left\|u_{t}-\left<u_{t},a_{t}\right>\mathbbm{1}\right\|_{q}\leqslant d^{1/q}\left\|u_{t}-\left<u_{t},a_{t}\right>\mathbbm{1}\right\|_{\infty}\leqslant2Ld^{1/q}$, dropping the nonnegative deficit for RM$^{+}$. Then apply the norm comparison in Corollary~\ref{cor:ftrl-lp} to the regret bounds above. The last bound is the specialization of assertion (i) to this choice of $q$.
\end{proof}

\section{From approachability to unconstrained regret minimization}
\label{sec:unconstr-regr-minim}

We now turn to unconstrained OLO. We first describe the regret
bounds sought in this context and compare the algorithms constructed in
Sections~\ref{sec:bound-payoff-vect} and \ref{sec:unbo-payoff-vect}
with the state of the art. We then recall \emph{Blackwell's reduction}
of OLO on \emph{convex compact domains} to approachability and extend
it to \emph{unconstrained} OLO using the relaxed oracles introduced
in Section~\ref{sec:blackw-appr-with}. The next two sections apply
this reduction with carefully chosen regularizers.

Until Blackwell's reduction is introduced in
Section~\ref{sec:blackw-reduct-regr}, we use $(x_{t})_{t\geqslant 1}$ and $x$
for actions and comparators. From that point onward, as in the previous
section, $(a_{t})_{t\geqslant 1}$ and $a$ denote actions and comparators in
the OLO problem of interest, while $(x_{t})_{t\geqslant 1}$ and $x$ denote
those in the auxiliary OLO problem used to define the approachability
algorithm. As always, the payoff vectors are denoted by $(u_{t})_{t\geqslant 1}$.

\subsection{Unconstrained OLO}

As mentioned in Section~\ref{sec:introduction}, for a given
time-horizon $T\geqslant 1$, and a given comparator $x\in \mathbb{R}^d$, unconstrained
OGD with initial point $x_1=0$ and \emph{tuned with
hindsight} achieves the following regret bound
\[ \sum_{t=1}^{T}\left< u_t, x-x_t \right> \leqslant \left\| x \right\|_2\sqrt{\sum_{t=1}^{T}\left\| u_t \right\|_2^2}. \]
The Holy Grail of parameter-free regret minimization is to achieve a
similar regret bound for all time horizons and all comparators
simultaneously, with no hindsight and no parameter to tune. This ideal
goal is not achievable exactly: for comparator $x=0$ for instance, the
above exact guarantee can only hold for $x_t=0$ (for all
$t\geqslant 1$). But this easily implies that there exist unit vectors such
that the regret grows linearly in $T$, whereas the regret bound is
expected to grow as $\sqrt{T}$. This indicates that any meaningful
algorithm must in particular have some tradeoff regarding the
regret with respect to the origin.
We restrict this discussion to regret bounds that depend only on $T$,
$\left\| x \right\|_2$, $V_T\coloneqq \sum_{t=1}^{T}\left\| u_t \right\|_2^2$,
$G_T\coloneqq \max_{1\leqslant t\leqslant T}\left\| u_t \right\|_2$, and possibly some
user-chosen parameters.

An important line of work
\citep{mcmahan2012no,orabona2013dimension,orabona2014simultaneous,mcmahan2014unconstrained,orabona2016coin,foster2017parameter,foster2018online}
focuses on the simpler (yet already very difficult) case where payoff vectors have Euclidean norm at most 1.
Most bounds in this context depend on
$\left\| x \right\|_2$, $T$, and possibly a user-chosen parameter $\varepsilon>0$,
which corresponds to the maximum regret that the algorithm allows at
the origin.
In the present work, we focus on bounds that explicitly depend on
$V_T\coloneqq \sum_{t=1}^{T}\left\| u_t \right\|_2^2$ instead of simply $T$. The
state-of-the-art such guarantee is
\[ O\left( \varepsilon+\left\| x \right\|_2\left( \sqrt{(1+V_T)\log \left( 1+ \left\| x \right\|_2\sqrt{1+V_T}/\varepsilon\right) } + \log \left( 1+ \left\| x \right\|_2\sqrt{1+V_T}/\varepsilon\right) \right) \right), \]
where $O$ ignores universal multiplicative constants and $\log\log$ factors,
and is achieved by \citet{jacobsen22parameter}. Alternatively, Section~7 of the 2024 arXiv version of the same
paper\footnote{See the first display in the proof of Proposition~2 and the
regularizer estimate in Appendix~G.1 of arXiv:2203.00444v4, with $G=\varepsilon=\alpha_{t}=1$.} yields a regret bound which, at the
origin, may grow with $V_T$:
\[ O\left( \left\| x \right\|_2\log \left(1+\left\| x \right\|_2\right)+\sqrt{V_T}+\left\| x \right\|_2\sqrt{(1+V_T)\log \left(1+\left\| x \right\|_2\right)} \right). \]
Our approachability-based algorithm in
Section~\ref{sec:bound-payoff-vect} below provides the following slightly improved bound:
\[ O\left( \left\| x \right\|_2\log \left(1+\left\| x \right\|_2\right)+\sqrt{V_T}+\left\| x \right\|_2\sqrt{V_T\log \left(1+\left\| x \right\|_2\right)} \right). \]

The more challenging setting is where arbitrary payoff vectors
are allowed, with no prior knowledge on their magnitude. Two types of
guarantees have been proposed in the literature. The first
\citep{cutkosky2017online,mhammedi2020lipschitz} is of
the form
\[ \tilde{O}\left( G_T\left( \sqrt{T}+\left\| x \right\|_2^3 \right)+\left\| x \right\|_2\sqrt{V_T}  \right), \]
where notation $\tilde{O}$ considers the regime where $T$,
$\left\| x \right\|_2$, $V_T$ and $G_T$ are large and ignores universal multiplicative constants and
quantities that are logarithmic in the former quantities.
In this work, we focus on the other
type, that was proposed by \citet{cutkosky2024fully} and that is of the
form
\[ \tilde{O}\left( G_T^2+\left\| x \right\|_2^2+\left\| x \right\|_2\sqrt{V_T} \right). \]
More precisely, with logarithms, \citet{cutkosky2024fully} provide a bound that
can be summarized as\footnote{See Theorem~16 of that paper in the case $\psi(w)=w^2$, $\gamma=1$, $p=0$, $\varepsilon=1$ and $h_1=1$.}
\[ O\left( \left\| x \right\|_2^2\log (1+\left\| x \right\|_2)+G_T^2\log (1+G_T)+\sqrt{1+V_T}+\left\|x\right\|_2\sqrt{V_T\log (1+\left\| x \right\|_2)} \right). \]
Our approachability-based algorithm in
Section~\ref{sec:unbo-payoff-vect} below does not uniformly improve
the above guarantee but achieves the similar
\[ O\left( \left\| x \right\|_2^2+G_T^2(1+\log (1+V_T/G_T))+\left(1+\left\| x \right\|_2 \sqrt{\log (1+\left\| x \right\|_2)}\right)\sqrt{V_T} \right),  \]
where $G_T^2\log(1+V_T/G_T)$ is defined to be zero when $G_T=0$.
One of the benefits over the very ingenious but highly complicated
construction from \citet{cutkosky2024fully} is the
simplicity of our algorithm and its streamlined analysis.

Beyond bounds that explicitly depend on $T$, $\left\| x \right\|_2$,
$\sum_{t=1}^{T}\left\| u_t \right\|_2^2$ and $G_T$, we will also argue that
our algorithms enjoy a somewhat stronger guarantee that inherits the
\emph{Blackwell-like adaptive character}, which in some situations is
tighter by almost a factor $\sqrt{T}$. We believe this is the core novelty
and advantage of our approachability-based OLO algorithms.

\subsection{Blackwell's reduction for convex compact domains}
\label{sec:blackw-reduct-regr}
Long before \citet{hart2000simple},
\citet{blackwell1954controlled} already proposed a reduction
of regret minimization on the simplex to an
approachability problem with outcome vectors in the lifted space $\mathbb{R}^d\times \mathbb{R}$.
Consider the outcome function
\[ \rho(a,u)=(u,-\left< u, a \right> ),\quad a\in \Delta_d,\ u\in \mathbb{R}^d, \]
and the target set
\[ \mathcal{C}=\left\{(z,\zeta)\in\mathbb{R}^{d}\times\mathbb{R},\ \sup_{a\in\Delta_{d}}\left<z,a\right>+\zeta\leqslant0\right\}. \]
The latter is indeed a closed convex cone and its polar cone is $\mathcal{C}^\circ =\mathbb{R}_+(\Delta_d\times \{1\})$.
Fix an arbitrary $a_{1}\in\Delta_{d}$. This approachability problem admits
the following oracle
\[ \mathfrak{a}(z,\zeta)=
  \begin{cases}
    z/\zeta&\text{if $(z,\zeta)=(\zeta a,\zeta)$ for some $a\in\Delta_{d}$ and $\zeta>0$,}\\
    a_{1}&\text{if $(z,\zeta)=(0,0)$.}
  \end{cases}
\]
Then the regret with respect to a comparator
$a\in \Delta_d$ can be expressed as
\begin{equation}
\label{eq:regret-directional-outcome}
\sum_{t=1}^{T}\left< u_t, a-a_t \right> =\left< \sum_{t=1}^{T}r_t, (a,1) \right>, 
\end{equation}
where, according to the definition of the outcome function,
$r_t=(u_t,-\left< u_t, a_t \right> )$. Therefore, any FTRL-based approachability algorithm
from Section~\ref{sec:ftrl-type-algorithms} defined by regularizers whose common domain generates
$\mathcal{C}^\circ$, offers via Theorem~\ref{thm:ftrl} an upper bound on the above regret.
Similarly, any OMD algorithm from Section~\ref{sec:omd-type-algorithms} defined by a mirror map
whose domain intersected with $\mathcal{C}^\circ$ generates
$\mathcal{C}^\circ$ also offers some upper bound.

Although this reduction needs an additional dimension, it has the
advantage (unlike the orthant reduction recalled in
Section~\ref{sec:regr-minim-simpl}) of extending naturally to OLO with
\emph{arbitrary convex compact domains}. All the above indeed remains
true if $\Delta_d$ is replaced by a convex compact set
$\mathcal{A}\subset \mathbb{R}^d$. A variant of this extension\footnote{Their conic embedding
  uses a bound on the action norms to scale the additional coordinate.}
is used by \citet{grand2022solving} to define the CBA and CBA$^{+}$ OLO
algorithms, which are special cases of Blackwell's algorithm and the
Greedy Blackwell algorithm, respectively.\footnote{Truncated conic lifting appears in \citet{farina2022near}, who
use optimistic FTRL with a logarithmic regularizer. Their lifted
regret equals the positive part of the original regret, preventing
cancellation between players' positive and negative regrets. Here we
exploit arbitrary positive comparator rescaling on the whole cone
(Lemma~\ref{lm:approachability-via-regret}). Related truncated conic
constructions yield logarithmic per-player regret in
\citet{soleymani2025cautious} and constant per-player regret in
\citet{liu2026constant} and \citet{abbadi2026constant}. Constant per-player regret
using multiplicative optimism and potential-based Regret Matching is
obtained by \citet{soleymani2026multiplicative}. These logarithmic and
constant rates concern prescribed simultaneous play in games, whereas
our OLO guarantees hold against arbitrary payoff sequences.}

\subsection{Extension of Blackwell's reduction}
\label{sec:extens-blackw-reduct}

We now turn to unconstrained OLO for the remainder of this section. If
the convex compact set $\mathcal{A}$ is replaced by $\mathbb{R}^d$, then the target set
becomes $\mathcal{C}=\{0\}\times \mathbb{R}_-$ and thus
$\mathcal{C}^\circ =\mathbb{R}^d\times \mathbb{R}_+$. The difficulty is that no oracle exists: for
$w\in\mathbb{R}^{d}\setminus\{0\}$, $(w,0)$ belongs to $\mathcal{C}^\circ$,
and yet, for every $a\in\mathbb{R}^{d}$, taking $u=w$ gives
\[
\left<\rho(a,w),(w,0)\right>
=\left<\left(w,-\left<w,a\right>\right),(w,0)\right>
=\left\|w\right\|_{2}^{2}>0.
\]
Nevertheless, restricting to the cone $\mathcal{K}=\mathbb{R}^d\times \mathbb{R}_+^*\cup \{(0,0)\}$,
which is dense in $\mathcal{C}^\circ$, it can
immediately be seen that $\mathfrak{a}\colon \mathcal{K}\to \mathcal{A}$ defined as
\begin{equation}
\label{eq:relaxed-oracle}
\mathfrak{a}(w,\xi)=
  \begin{cases}
    w/\xi&\text{if $\xi>0$,}\\
    0&\text{if $(w,\xi)=(0,0)$,}
  \end{cases}
\end{equation}
is a \emph{relaxed oracle}.
Besides, the identity
\eqref{eq:regret-directional-outcome} between regret and
cumulative outcomes remains valid. The FTRL bounds from
Section~\ref{sec:ftrl-type-algorithms} can therefore be applied to
each comparator direction $(a,1)$.
Building on this key remark, the next two sections construct
unconstrained OLO algorithms by carefully choosing regularizers
whose subdifferential has domain in the cone
$\mathcal{K}=\mathbb{R}^d\times \mathbb{R}_+^*\cup \{(0,0)\}$.
The follow-up paper~\citep{grand2026onic} extends this approach
to work with non-Euclidean norms, arbitrary closed convex domains, and
shows that it recovers coin-betting algorithms~\citep{orabona2016coin}
such as Krichevsky--Trofimov~\citep{krichevsky1981performance}, further demonstrating the relevance and
unifying character of this approach.

\section{Bounded payoff vectors}
\label{sec:bound-payoff-vect}

We here deal with unconstrained OLO with payoff vectors
$(u_t)_{t\geqslant 1}$ such that $\left\| u_t \right\|_2\leqslant 1$ for all $t\geqslant 1$.
We introduce a regularizer on the cone
$\mathcal{K}=\mathbb{R}^d\times \mathbb{R}_+^*\cup \{(0,0)\}$ which,
combined with the relaxed oracle \eqref{eq:relaxed-oracle}, yields
a novel algorithm with several advantages over existing ones.
First, it is simply an FTRL-based algorithm with a constant
regularizer. Regarding regret bounds that explicitly depend on $\left\| a \right\|_2$ and
$V_T\coloneqq \sum_{t=1}^{T}\left\| u_t \right\|_2^2$, it achieves 
\begin{equation}
\label{eq:bounded-payoff-O}
O\left( \left\| a \right\|_2\log \left(1+\left\| a \right\|_2\right)+\left(1+\left\| a \right\|_2\sqrt{\log (1+\left\| a \right\|_2)}\right)\sqrt{V_T} \right),
\end{equation}
which is a slight improvement over the existing bound discussed above. More importantly,
the algorithm enjoys a novel
\emph{Blackwell-like adaptive guarantee}, which corresponds in some
cases to a strong improvement, as will be demonstrated by
Proposition~\ref{prop:bounded-vectors-stronger-guarantee} below.
Furthermore, implementation is simple and cheap, as each iteration involves few elementary
operations and an explicit 1-dimensional root-finding problem which
can be quickly solved up to numerical precision by second-order
methods. Implementation details are discussed in Section~\ref{sec:impl-algor-from}.

Let $h\colon \mathbb{R}^d\times \mathbb{R}\to \mathbb{R}\cup\{+\infty\}$ be defined as
\[ h(w,\xi)=
  \begin{cases}
   \frac{3}{2}\left( \xi^2\phi(\left\| w/\xi \right\|_2^2)+\xi\psi(\left\| w/\xi \right\|_2)  \right)&\text{if
                                                                                     $\xi>0$}\\
   0&\text{if $(w,\xi)=(0,0)$}\\
    + \infty&\text{otherwise,}
  \end{cases} \]
where $\phi(v)=1+v(1+\log (1+v))$ and $\psi(v)=(1+v)\log
(1+v)-v$.
Only the above first term is 2-positively homogeneous but this will
nevertheless give some interesting Blackwell-like adaptive character.
The first proposition below establishes that it is indeed a regularizer.
The quantity $h^*\left( R_T \right)$ appearing in Theorem~\ref{thm:ftrl}
will be bounded from above by
$\frac{1}{5}\sum_{t=1}^{T}\left\| u_t \right\|_2^2$ with the help of the
key inequality in the second proposition, which bounds each increment.
The proofs are deferred to Appendix~\ref{sec:postponed-proofs}.
\begin{proposition}
  \label{prop:bounded-payoffs-regularizer}
$h$ is a regularizer with domain $\mathbb{R}^d\times \mathbb{R}_+^*\cup \{(0,0)\}$ and $h^*(0,0)=0$.
\end{proposition}
\begin{proposition}
  \label{prop:bounded-vectors-h-star-increment}
Let $u\in \mathbb{R}^d$ such that $\left\| u \right\|_2\leqslant 1$. For
$(z,\zeta)\in \mathbb{R}^d\times \mathbb{R}$, set $(w,\xi)\coloneqq \nabla
h^*(z,\zeta)$ and $a\coloneqq \mathfrak{a}(w,\xi)$. Then,
\[ h^*(z+u,\zeta-\left< u, a \right> )-h^*(z,\zeta)\leqslant \frac{1}{5}\left\| u \right\|_2^2. \]
\end{proposition}

The resulting algorithm is defined by $a_{1}=0$ and for
$t\geqslant1$,
\begin{equation}
\label{eq:algo-bounded-u}
R_t=\sum_{s=1}^{t}(u_{s},-\left<u_{s},a_{s}\right>)\quad \text{and}\quad 
a_{t+1}=\mathfrak{a}\left(\nabla h^{*}\left(R_t\right)\right).
\end{equation}
A practical description is given in
Algorithm~\ref{alg:bounded-payoffs} in Appendix~\ref{sec:bounded-implementation}.
\begin{theorem}
\label{thm:regret-bound-bounded-vectors}
Let $(u_t)_{t\geqslant 1}$ be a sequence in $\mathbb{R}^d$ such that $\left\| u_t \right\|_2\leqslant 1$ ($t\geqslant 1$).
Algorithm~\eqref{eq:algo-bounded-u} guarantees for all $a\in \mathbb{R}^d$ and $T\geqslant 1$, 
\begin{equation}
\label{eq:bounded-vectors-most-general-bound}
\sum_{t=1}^T\left< u_t, a-a_t \right> \leqslant \frac{3}{2}\psi(\left\| a \right\|_2)+\sqrt{6\, \phi(\left\| a \right\|_2^2)\, h^*\left( R_T \right) }.  
\end{equation}
Consequently, 
\begin{equation}
\label{eq:bounded-vectors-explicit-bound}
\sum_{t=1}^T\left< u_t, a-a_t \right>\leqslant \frac{3}{2}\psi(\left\| a \right\|_2)+\sqrt{\frac{6}{5}}\sqrt{\phi(\left\| a \right\|_2^2)\sum_{t=1}^T\left\| u_t \right\|_2^2}.  
\end{equation}
\begin{proof}
  Let $a\in \mathbb{R}^d$. Using \eqref{eq:regret-directional-outcome} and 
  applying general bound \eqref{item:ftrl-inf} from Theorem~\ref{thm:ftrl} with $x=(a,1)$ (that
  indeed belongs to $\mathcal{C}^\circ=\mathbb{R}^d\times \mathbb{R}_+$) gives
  \[ \sum_{t=1}^T\left< u_t, a-a_t \right>=\left< \sum_{t=1}^Tr_t, (a,1) \right> \leqslant \inf_{\lambda>0}\frac{h(\lambda a,\lambda)+h^*(R_T)}{\lambda}.  \]
   Besides, $h(\lambda a,\lambda)$ is
  finite for all $\lambda>0$ by definition of $h$, and the above infimum writes
  \[   \inf_{\lambda>0}\left\{ \frac{3}{2}\psi(\left\| a \right\|_2)+\frac{3\lambda \phi(\left\| a \right\|_2^2)}{2}+\frac{h^*(R_T)}{\lambda}  \right\}. \]
  The minimization over $\lambda>0$ balances the above last two terms and gives
  \eqref{eq:bounded-vectors-most-general-bound}. Then using
$h^*(0,0)=0$ and summing Proposition~\ref{prop:bounded-vectors-h-star-increment} gives
  $h^*(R_T)\leqslant \frac{1}{5}\sum_{t=1}^T\left\| u_t \right\|_2^2$, and \eqref{eq:bounded-vectors-explicit-bound} follows.
\end{proof}
\end{theorem}
Substituting the definitions of $\psi$ and $\phi$, explicit bound
\eqref{eq:bounded-vectors-explicit-bound} can be seen to indeed be of
the form \eqref{eq:bounded-payoff-O}, which for $\left\|a\right\|_{2}\geqslant2$, simplifies to
\[O\left(\left\|a\right\|_{2}\log\left\|a\right\|_{2} +\left\|a\right\|_{2} \sqrt{\log\left\|a\right\|_{2} \sum_{t=1}^{T}\left\|u_{t}\right\|_{2}^{2}} \right). \]
At $a=0$, bound \eqref{eq:bounded-vectors-explicit-bound} becomes $\sqrt{\frac{6}{5}\sum_{t=1}^{T}\left\|u_{t}\right\|_{2}^{2}}$.

Importantly, bound \eqref{eq:bounded-vectors-most-general-bound}
retains $h^{*}(R_{T})$, rather than replacing it by an upper bound in
terms of the squared payoff norms. This corresponds to the inherited
\emph{Blackwell-like adaptive character}. As demonstrated by the following
proposition, this gives in some cases a much tighter bound than the
explicit one. The proof is given in
Appendix~\ref{sec:bounded-vectors-adaptivity-proof}.
\begin{proposition}
\label{prop:bounded-vectors-stronger-guarantee}
If $d\geqslant2$, there exists a sequence $(u_{t})_{t\geqslant1}$ in $\mathbb{R}^d$ such that
$\left\| u_t \right\|_2\leqslant 1$ for all $t\geqslant 1$ and
\[
h^{*}(R_{T})=O\left(\frac{\log^{2}T}{27T}
\sum_{t=1}^{T}\left\|u_{t}\right\|_{2}^{2}\right)
\]
as $T\to+\infty$.
\end{proposition}

\section{Unbounded payoff vectors}
\label{sec:unbo-payoff-vect}

Keeping the same notation, we turn to unconstrained OLO with arbitrary,
possibly unbounded, payoff vectors. The algorithm below has several
advantages over the highly ingenious but extremely complicated
algorithm and analysis of \citet{cutkosky2024fully}.
First, it is a simple FTRL algorithm with a time-dependent regularizer:
one term is proportional to the magnitude of past payoff vectors,
while the other terms are constant.
Regarding regret bounds that explicitly depend on $\left\| a \right\|_2$,
$V_T\coloneqq \sum_{t=1}^{T}\left\| u_t \right\|_2^2$ and
$G_T\coloneqq \max_{1\leqslant t\leqslant T}\left\| u_t \right\|_2$, it achieves
\begin{equation}
\label{eq:unbounded-payoff-O}
O\left( \left\| a \right\|_2^2+G_T^2(1+\log (1+V_T/G_T))+\left(1+\left\| a \right\|_2 \sqrt{\log (1+\left\| a \right\|_2)}\right)\sqrt{V_T} \right),
\end{equation}
where $G_T^2\log(1+V_T/G_T)$ is defined to be zero when $G_T=0$.
Ignoring logarithms, this bound is similar to that of
\citet{cutkosky2024fully}. Beyond those dependencies, the algorithm
inherits the \emph{Blackwell-like adaptive character}, which in some
cases strongly improves on the explicit bound, as shown by
Proposition~\ref{prop:unbounded-payoffs-adaptivity} below.
Implementation is simple and cheap, similarly to the algorithm from
Section~\ref{sec:bound-payoff-vect}, and is discussed in
Appendix~\ref{sec:impl-algor-from}.

Let $C_{0}>0$ and $C\geqslant0$. Define
$h_{C}\colon \mathbb{R}^{d}\times\mathbb{R}\to\mathbb{R}\cup\{+\infty\}$ by
\[
 h_{C}(w,\xi)=
 \begin{cases}
  \displaystyle C(1+\xi\log\xi)
   +C_{0}\xi\left\|w/\xi\right\|_{2}^{2}
   +\xi^{2}\phi\left(\left\| w/\xi \right\|_2^2\right)
     &\text{if $\xi>0$},\\
  C &\text{if $(w,\xi)=(0,0)$},\\
  +\infty &\text{otherwise},
 \end{cases}
\]
where $\phi(v)=1+v(1+\log(1+v))$.
The following two propositions give the key properties of those
regularizers and are proved in
Appendices~\ref{sec:unbounded-regularizer-proof}
and~\ref{sec:unbounded-vectors-key-proof}, respectively.
\begin{proposition}
  \label{prop:reg-unbounded-payoffs}
  For all $C\geqslant 0$, $h_{C}$ is a regularizer with domain
  $\mathbb{R}^{d}\times \mathbb{R}_+^{*}\cup \{(0,0)\}$ and $h_{C}^{*}(0,0)\leqslant 0$.
\end{proposition}
\begin{proposition}
\label{prop:unbounded-vectors-key}
Let $C_{2}\geqslant C_{1}\geqslant0$, $u\in\mathbb{R}^{d}$ with
$\left\|u\right\|_{2}^{2}\leqslant C_{0}C_{2}/2$, and
$(z,\zeta)\in\mathbb{R}^{d}\times\mathbb{R}$.
Set $(w,\xi)=\nabla h_{C_{1}}^{*}(z,\zeta)$ and
$a=\mathfrak{a}(w,\xi)$. Then
\[
h_{C_{2}}^{*}(z+u,\zeta-\left< u,a\right>)
-h_{C_{1}}^{*}(z,\zeta)\leqslant\frac{\left\|u\right\|_{2}^{2}}{2}.
\]
\end{proposition}

The algorithm is defined as follows.
Set $a_1=0$, $C_{1}=0$ and, for $t\geqslant1$,
\[ C_{t+1}=\max_{1\leqslant s\leqslant t}
       \frac{2\left\|u_{s}\right\|_{2}^{2}}{C_{0}},\quad h_{t+1}=h_{C_{t+1}},\quad R_t=\sum_{s=1}^{t}(u_{s},-\left<u_{s},a_{s}\right>),\quad a_{t+1}=\mathfrak{a}(\nabla h_{t+1}^*(R_t)). \]
A practical description is given in
Algorithm~\ref{alg:unbounded-payoffs} in Appendix~\ref{sec:unbounded-implementation}.
\begin{theorem}
\label{thm:unbounded-vectors}
Let $a\in\mathbb{R}^{d}$ and $T\geqslant1$. If $G_{T}=0$, the regret is zero. Otherwise,
\begin{multline*}
\sum_{t=1}^{T}\left<u_{t},a-a_{t}\right>
\leqslant C_{0}\left\|a\right\|_{2}^{2}
+\frac{2G_{T}^{2}}{C_{0}}\left(1+\log\left(1+
\frac{C_{0}h_{T+1}^{*}(R_{T})}{2G_{T}^{2}}\right)\right)
\\
+2\sqrt{\phi\left(\left\|a\right\|_{2}^{2}\right)
\left(\frac{2G_{T}^{2}}{C_{0}}+h_{T+1}^{*}(R_{T})\right)}.
\end{multline*}
 Moreover, $h_{T+1}^{*}(R_{T})
\leqslant\frac{1}{2}\sum_{t=1}^{T}\left\|u_{t}\right\|_{2}^{2}$.
\end{theorem}
\begin{proof}
If $G_{T}=0$, all the first $T$ payoff vectors are zero, so the regret
is zero. Assume that $G_{T}>0$, so that $C_{T+1}>0$. For $\xi>0$, considering 
 $(0,\xi)$ in the supremum that defines
 $h_{T+1}^*(R_T)$, we obtain 
\begin{align}
 \begin{split}
\label{eq:6}
h_{T+1}^{*}(R_{T})&=\sup_{(w,\xi)\in \mathbb{R}^d\times \mathbb{R}}\left\{\left< (w,\xi), R_T \right>  - h_{T+1}(w,\xi) \right\} \\
   &\geqslant \left< (0,\xi), R_T \right> - h_{T+1}(0,\xi)\\
   &=\xi(R_T)_{d+1}-C_{T+1}(1+\xi \log \xi)-\xi^2\\
   &>-C_{T+1}, 
 \end{split}
\end{align}
where the last inequality holds for sufficiently small $\xi>0$. This
lower bound will be used below.

Let $a\in \mathbb{R}^d$. Using \eqref{eq:regret-directional-outcome} and
the general bound \eqref{item:ftrl-inf} from Theorem~\ref{thm:ftrl}
applied with $x=(a,1)$ gives for all $\lambda>0$,
\begin{align}
  \label{eq:7}
  \begin{split}
\sum_{t=1}^{T}\left<u_{t},a-a_{t}\right>&=\left< \sum_{t=1}^{T}r_t, x \right> 
\leqslant\frac{h_{T+1}(\lambda a,\lambda)
+h_{T+1}^{*}(R_{T})}{\lambda}\\
&=C_{0}\left\|a\right\|_{2}^{2}
+\frac{C_{T+1}+h_{T+1}^{*}(R_{T})}{\lambda}
+C_{T+1}\log\lambda+\lambda\phi\left(\left\|a\right\|_{2}^{2}\right).
  \end{split}
\end{align}
Choose for $\lambda$ the unique positive solution of
\[
\lambda^{2}\phi\left(\left\|a\right\|_{2}^{2}\right)+C_{T+1}\lambda
=C_{T+1}+h_{T+1}^{*}(R_{T}),
\]
which exists thanks to \eqref{eq:6}. Then it can be verified that
\[ \frac{C_{T+1}+h_{T+1}^{*}(R_{T})}{\lambda}=C_{T+1}+\lambda\phi\left(\left\|a\right\|_{2}^{2}\right),\quad \lambda\leqslant1+\frac{h_{T+1}^{*}(R_{T})}{C_{T+1}}, \]
and
\[ \lambda\phi\left(\left\|a\right\|_{2}^{2}\right) \leqslant\sqrt{\phi\left(\left\|a\right\|_{2}^{2}\right) \left(C_{T+1}+h_{T+1}^{*}(R_{T})\right)}. \]
Substituting the above in \eqref{eq:7} and using $C_{T+1}=2G_{T}^{2}/C_{0}$ give the claimed regret bound.

Finally, $(C_{t})_{t\geqslant1}$ is nondecreasing and for all $t\geqslant 1$,
$\left\|u_{t}\right\|_{2}\leqslant\sqrt{C_{0}C_{t+1}/2}$.
Proposition~\ref{prop:unbounded-vectors-key} then applies and gives
\[
h_{t+1}^{*}(R_{t})-h_{t}^{*}(R_{t-1})
\leqslant\frac{\left\|u_{t}\right\|_{2}^{2}}{2}.
\]
Summing the above and using $h_{1}^{*}(R_{0})=h_{C_{1}}^{*}(0,0)=0$ proves
$h_{T+1}^*(R_T)\leqslant \frac{1}{2}\sum_{t=1}^{T}\left\| u_t \right\|_2^2$, including when $G_{T}=0$.
\end{proof}
For $C_{0}=1$, the above guarantee is of the form \eqref{eq:unbounded-payoff-O}.
Ignoring universal multiplicative constants and logarithms, it can be written
\[
\tilde{O}\left(
C_{0}\left\|a\right\|_{2}^{2}+\frac{G_{T}^{2}}{C_{0}}
+\sqrt{\left(1+\left\|a\right\|_{2}^{2}\right)
\left(\frac{G_{T}^{2}}{C_{0}}+h_{T+1}^{*}(R_{T})\right)}
\right).
\]
If $C_{0}=1$, and $\left\| a \right\|_2\geqslant 1$,
it further simplifies to
\[
 \tilde{O}\left(\left\|a\right\|_{2}^{2}+G_{T}^{2}
       +\left\|a\right\|_{2}\sqrt{\left(h_{T+1}^{*}(R_{T})\right)_{+}}\right).
\]
Similarly to the algorithm in Section~\ref{sec:bound-payoff-vect},
$h_{T+1}^{*}(R_{T})$ may be arbitrarily smaller than
$\sum_{t=1}^{T}\left\|u_{t}\right\|_{2}^{2}$, almost up to a factor $T$, so the general bound above
involving $h_{T+1}^{*}(R_{T})$ illustrates the \emph{Blackwell-like adaptive character}.
The following proposition is proved in Appendix~\ref{sec:unbounded-payoffs-adaptivity-proof}.
\begin{proposition}
  \label{prop:unbounded-payoffs-adaptivity}
Let $M>0$. There exists a sequence $(u_{t})_{t\geqslant1}$ such that
$\left\|u_{t}\right\|_{2}\leqslant M$ for all $t\geqslant1$ and
\[
h_{T+1}^{*}(R_{T})=O\left(\frac{\log T}{8T}
\sum_{t=1}^{T}\left\|u_{t}\right\|_{2}^{2}\right)
\]
as $T\to+\infty$.
\end{proposition}

\section{Convex optimization}
\label{sec:convex-optim}

This section aims at demonstrating the relevance of applying
an approachability-based unconstrained OLO algorithm to first-order optimization.
We here restrict to a nonstochastic convex setting and to
non-accelerated rates. We are nevertheless convinced that our
approach could yield meaningful results beyond this scope.

We convert the unconstrained OLO for bounded payoff vectors defined in
Section~\ref{sec:bound-payoff-vect} using the normalized-gradient
approach of \citet{levy2017online} and \citet{orabona2023normalized}. The resulting algorithm will prove
to be simultaneously adaptive to (i) the distance to the solution, (ii) Lipschitz
continuity and (iii) (Hölder) smoothness, with no prior knowledge, no line-search and
no parameter to tune. Obtaining such simultaneous adaptivity
by applying the normalized-gradient conversion to parameter-free OLO
algorithm was already suggested by \citet{orabona2023normalized}.
\citet{li2023simple} also obtain \emph{accelerated} rates, but their method
for simultaneous adaptation to Lipschitz continuity and (Hölder) smoothness
needs a prescribed target accuracy as input.
\citet{moshtaghifar2025dada} also obtain simultaneous distance and
regularity adaptation on possibly unbounded domains, without line search or
prescribed target accuracy.
\citet{ren2025accelerated} obtain accelerated (Hölder-)smooth rates without
prescribing a target accuracy. Their method uses a line search, while their
line-search-free variant assumes a bounded domain.
Our algorithm will additionally inherit the Blackwell-like adaptive character.

Let $f\colon \mathbb{R}^d\to \mathbb{R}$ be a differentiable convex function\footnote{We assume
  differentiability for simplicity, otherwise, subgradients can be
  used instead of gradients.} that admits a
global minimizer $x_*\in \mathbb{R}^d$. We consider algorithm~\eqref{eq:algo-bounded-u}, denote $x_{t}=a_{t}$, and feed it
with normalized gradients: for $t\geqslant 1$, if $\nabla f(x_{t})=0$, then $x_{t}$ is a
global minimizer, which we return. Otherwise, set
\[
u_{t}=-\frac{\nabla f(x_{t})}{\left\|\nabla f(x_{t})\right\|_{2}}.
\]
For every $T\geqslant1$ before termination, define the output point
\[
\bar{x}_{T}=
\frac{\sum_{t=1}^{T}\left\|\nabla f(x_{t})\right\|_{2}^{-1}x_{t}}
{\sum_{t=1}^{T}\left\|\nabla f(x_{t})\right\|_{2}^{-1}}.
\]
As expected, the algorithm uses neither a Lipschitz constant nor
a smoothness exponent or constant.
\begin{theorem}
\label{thm:convex-optim}
Let $T\geqslant1$ be before termination. Then
$h^{*}(R_{T})\leqslant T/5$, and the following bounds hold.
\begin{enumerate}[(i)]
\item If $f$ is $G$-Lipschitz continuous for $\left\|\,\cdot\,\right\|_{2}$
for some $G>0$, then
\[
f(\bar{x}_{T})-f(x_{*})
\leqslant\frac{G}{T}\left(
\frac{3}{2}\psi\left(\left\|x_{*}\right\|_{2}\right)
+\sqrt{6h^{*}(R_{T})\phi\left(\left\|x_{*}\right\|_{2}^{2}\right)}
\right),
\]
where $\phi(v)=1+v(1+\log(1+v))$, $\psi(v)=(1+v)\log (1+v)-v$, and 
$R_{T}=\sum_{t=1}^{T}\left(u_{t},-\left<u_{t},x_{t}\right>\right)$.
Consequently, ignoring universal multiplicative constants,
\begin{align*}
f(\bar{x}_{T})-f(x_{*})
&=O\left(
G \left(
\frac{\left\|x_{*}\right\|_{2}\log(1+\left\|x_{*}\right\|_{2})}{T}
+\frac{1+\left\|x_{*}\right\|_{2}\sqrt{\log (1+\left\|x_{*}\right\|_{2})}}{\sqrt{T}}
\right)
\right)\\
  &=\tilde{O}\left(G\left( \frac{\left\|x_{*}\right\|_{2}}{T}+\frac{1+\left\|x_{*}\right\|_{2}}{\sqrt{T}}  \right)\right),
\end{align*}
where $\tilde{O}$ additionally ignores logarithms.
\item If, for some $\nu\in(0,1]$ and $L_{\nu}>0$, the gradient of $f$
is Hölder continuous for $\left\|\,\cdot\,\right\|_{2}$, meaning
\[
\left\|\nabla f(x')-\nabla f(x)\right\|_{2}
\leqslant L_{\nu}\left\|x'-x\right\|_{2}^{\nu},\quad x,x'\in \mathbb{R}^d,
\]
then
\[
f(\bar{x}_{T})-f(x_{*})
\leqslant
\left(\frac{1+\nu}{\nu}\right)^{\nu}
\frac{L_{\nu}}{T^{1+\nu}}
\left(
\frac{3}{2}\psi\left(\left\|x_{*}\right\|_{2}\right)
+\sqrt{6h^{*}(R_{T})\phi\left(\left\|x_{*}\right\|_{2}^{2}\right)}
\right)^{1+\nu}.
\]
Consequently,
\begin{align*}
f(\bar{x}_{T})-f(x_{*})
&=O\left(L_{\nu}\left(
\frac{\left\|x_{*}\right\|_{2}\log(1+\left\|x_{*}\right\|_{2})}{T}
+\frac{1+\left\|x_{*}\right\|_{2}\sqrt{\log(1+\left\|x_{*}\right\|_{2})}}{\sqrt{T}}
\right)^{1+\nu}\right)\\
&=\tilde{O}\left(L_{\nu}\left(
\frac{\left\|x_{*}\right\|_{2}}{T}
+\frac{1+\left\|x_{*}\right\|_{2}}{\sqrt{T}}
\right)^{1+\nu}\right).
\end{align*}
\end{enumerate}

\end{theorem}
\begin{proof}
By convexity of $f$ and Theorem~\ref{thm:regret-bound-bounded-vectors},
\begin{align}
  \label{eq:2}
  \begin{split}
\sum_{t=1}^T\left\| \nabla f(x_t) \right\|^{-1}_2(f(x_t)-f(x_*))&\leqslant \sum_{t=1}^T\left< u_t, x_*-x_t \right>\\
&\leqslant \frac{3}{2}\psi(\left\| x_* \right\|_2)+\sqrt{6h^{*}(R_T)\phi(\left\| x_* \right\|_2^2)}. 
  \end{split}
\end{align}
Hence, using Jensen's inequality,
\begin{equation}
\label{eq:3}
f(\bar{x}_T)-f(x_*)\leqslant \frac{\frac{3}{2}\psi(\left\| x_* \right\|_2)+\sqrt{6h^{*}(R_T)\phi(\left\| x_* \right\|_2^2)}}{\sum_{t=1}^T\left\| \nabla f(x_t) \right\|^{-1}_2}. 
\end{equation}

If $f$ is $G$-Lipschitz continuous for $\left\|\,\cdot\,\right\|_2$,
the gradients have norm at most $G$ and thus
\[ f(\bar{x}_T)-f(x_*)\leqslant G\left( \frac{3\, \psi(\left\| x_* \right\|_2)}{2T}+\frac{\sqrt{6\, h^{*}(R_T)\, \phi(\left\| x_* \right\|_2^2)}}{T}  \right). \]
By Proposition~\ref{prop:bounded-vectors-h-star-increment} and because the $u_{t}$ are unit vectors,
\[
h^{*}(R_{T})\leqslant\frac{1}{5}\sum_{t=1}^{T}\left\|u_{t}\right\|_{2}^{2}
=\frac{T}{5}.
\]
For every $v\geqslant0$,
\[
\psi(v)\leqslant v\log(1+v),\qquad
\sqrt{\phi(v^{2})}\leqslant2\left(1+v\sqrt{\log(1+v)}\right).
\]
These inequalities give the asymptotic bounds in~(i) for every $T\geqslant1$ before termination.

By the H\"older continuity of $\nabla f$ assumed in~(ii), the descent
inequality from \citet{nesterov2015universal}
gives, 
\[
f(x')\leqslant f(x)+\left<\nabla f(x),x'-x\right>
+\frac{L_{\nu}}{1+\nu}\left\|x'-x\right\|_{2}^{1+\nu},\quad x,x'\in \mathbb{R}^d.
\]
If $\nabla f(x)\ne0$, consider
\[
x'=x-\left(\frac{\left\|\nabla f(x)\right\|_{2}}{L_{\nu}}\right)^{1/\nu}
\frac{\nabla f(x)}{\left\|\nabla f(x)\right\|_{2}}.
\]
Since $f(x_{*})\leqslant f(x')$, this yields
\[
\left\|\nabla f(x)\right\|_{2}^{1+1/\nu}
\leqslant\frac{1+\nu}{\nu}L_{\nu}^{1/\nu}
\left(f(x)-f(x_{*})\right).
\]
Thus, by~\eqref{eq:2},
\begin{align*}
\sum_{t=1}^{T}\left\|\nabla f(x_{t})\right\|_{2}^{1/\nu}
&\leqslant\frac{1+\nu}{\nu}L_{\nu}^{1/\nu}
\sum_{t=1}^{T}
\frac{f(x_{t})-f(x_{*})}{\left\|\nabla f(x_{t})\right\|_{2}}\\
&\leqslant\frac{1+\nu}{\nu}L_{\nu}^{1/\nu}
\left(
\frac{3}{2}\psi\left(\left\|x_{*}\right\|_{2}\right)
+\sqrt{6h^{*}(R_{T})\phi\left(\left\|x_{*}\right\|_{2}^{2}\right)}
\right).
\end{align*}
Since $v\mapsto v^{-\nu}$ is convex on
$\mathbb{R}_+^*$, Jensen's inequality gives
\[
\sum_{t=1}^{T}\left\|\nabla f(x_{t})\right\|_{2}^{-1}
\geqslant\frac{T^{1+\nu}}
{\left(
\sum_{t=1}^{T}\left\|\nabla f(x_{t})\right\|_{2}^{1/\nu}
\right)^{\nu}}.
\]
Combining this with~\eqref{eq:3} proves the bound involving $h^{*}(R_{T})$ in~(ii).
The estimates on $\psi$ and $\phi$ above, together with
$\left((1+\nu)/\nu\right)^{\nu}\leqslant2$, then give the two asymptotic bounds.
\end{proof}

\section{Fixed point iterations}
\label{sec:fixed-point-iter}

We apply our approachability-based unconstrained OLO algorithm defined
in Section~\ref{sec:bound-payoff-vect} to solve fixed point problems
and establish highly adaptive guarantees of a new kind.

In the context of fixed point iterations, the most favorable case is
when the given map is a contraction, which allows for a geometric
convergence to the unique solution by simply iterating the
map~\citep{banach1922operations}. A useful relaxation is
nonexpansiveness, meaning $1$-Lipschitz continuity. Then, in a
Euclidean space, assuming that a fixed point exists, the
Krasnoselskii-Mann iteration \citep{mann1953mean,krasnosel1955two}
guarantees\footnote{See
  \citet{vaisman2005convergencia} and \citet{cominetti2014rate} for the derivation
of nonasymptotic bounds in the Euclidean/Hilbert setting.} a bound of order $R/\sqrt{T}$ on the fixed-point
residual\footnote{Meaning the distance between the output point and
  its image by the given map.}, where $R$ is the distance of the initial
point to the set of fixed points. Other methods
\citep{lieder2021convergence,kim2021accelerated,yoon2021accelerated,boct2023fast,bot2025fast}
achieve the \emph{accelerated} $R/T$ rate.

For a given map $F\colon \mathbb{R}^d\to \mathbb{R}^d$ and $L>0$, an interesting remark is that
maps $F$ and $F_L\coloneqq I+\frac{1}{L}(F-I)$ (where $I$ denotes the identity
map) have the same fixed points. Using map $F_L$ instead of $F$
may be beneficial: $F_L$ may for instance be nonexpansive whereas $F$
is not, and even if $F$ is nonexpansive, the bound that corresponds to
using $F_L$ is linear in $L$. One may thus wish to use map $F_L$
for the smallest value $L$ such that $F_L$ is nonexpansive, but the
knowledge of such value may be unavailable. \citet{kwon2025regret}
recently proposed an approach for converting OLO algorithms into fixed
point iterations with nonexpansive maps. One highlight of that work is
an algorithm that offers a guarantee similar to using map $F_L$ for
the lowest suitable value of $L$  \emph{without
  prior knowledge}, albeit with suboptimal dependence on the distance
to the set of fixed points and with the slow $1/\sqrt{T}$ rate. This
adaptivity to unknown scaling $L$ can be seen as analogous to
adaptivity to smoothness in convex optimization. The closest guarantee
in the literature is that of \citet[Algorithm~1 and Theorem~6]{diakonikolas2020halpern} which has the advantage of achieving the optimal
dependence on the distance to the set of fixed points, the fast $1/T$
rate, but on the other hand, only adapts to values of $L$ that are
larger than an initial guess, and thus misses the very favorable cases
where the best suitable value of $L$ is very small.

We convert the algorithm from Section~\ref{sec:bound-payoff-vect} by
adapting the approach from \citet{kwon2025regret} with normalized
payoff vectors, analogously to
\citet{levy2017online} and \citet{orabona2023normalized} and to
Section~\ref{sec:convex-optim}. The fixed point iteration we obtain
below is optimally adaptive (up to logarithms) to the distance to the
set of fixed points. We also establish an adaptive guarantee analogous to adaptivity to
Hölder smoothness in convex optimization, and therefore stronger
than adapting simply to scalar scalings $L>0$ such that
$F_L$ is nonexpansive. This adaptivity is novel to the
best of our knowledge. The guarantee additionally inherits the
Blackwell-like adaptive character, although the rates are not
\emph{accelerated}.

The property of map $F_L$ being nonexpansive is
classically equivalent to associated map $G\coloneqq\frac{I-F}{2}$ being
$L$-co-coercive~\citep[Proposition~4.4]{bauschke2011convex}, meaning
that, for all $x,x'\in\mathbb{R}^{d}$,
\[
\left<G(x')-G(x),x'-x\right>
\geqslant\frac{1}{L}\left\|G(x')-G(x)\right\|_{2}^{2}.
\]
The Baillon--Haddad theorem~\citep{baillon1977quelques} establishes
that the gradient of an $L$-smooth convex function satisfies this
property\footnote{This motivates the convention of calling this
  property $L$-co-coercivity (as in ``$L$-smoothness''), instead of $1/L$-co-coercivity as is
  sometimes proposed in the literature.}.
We consider an extension of this property that is satisfied by
gradients of Hölder-smooth convex functions.
\begin{definition}
Let $0<\nu\leqslant1$ and $L_{\nu}>0$. A map $G\colon \mathbb{R}^d\to \mathbb{R}^d$ is \emph{$(\nu,L_{\nu})$-Hölder-co-coercive} if
for all $x,x'\in \mathbb{R}^d$,
\[ \left< G(x')-G(x), x'-x \right> \geqslant L_{\nu}^{-1/\nu}\left\| G(x')-G(x) \right\|_2^{1+1/\nu}. \]
\end{definition}
Relating to existing definitions, 
this property can be seen as inverse uniform
monotonicity with power modulus \citep{sipos2026computational,oikonomidis2024adaptive}.
Note that $\nu=1$ corresponds to regular co-coercivity.

Let $F\colon\mathbb{R}^{d}\to\mathbb{R}^{d}$ be a map that admits
a fixed point $x_{*}\in\mathbb{R}^{d}$. We use algorithm~\eqref{eq:algo-bounded-u}, write $x_{t}=a_{t}$, and
run it with payoff vectors:
\[
u_{t}=\frac{F(x_{t})-x_{t}}{\left\|F(x_{t})-x_{t}\right\|_{2}}.
\]
If $F(x_{t})=x_{t}$, we return $x_{t}$ and stop.
As expected, the algorithm uses neither $\nu$ nor $L_{\nu}$.
\begin{theorem}
\label{thm:fixed-points}
Assume that, for some $0<\nu\leqslant1$ and $L_{\nu}>0$,
$\frac{I-F}{2}$ is $(\nu,L_{\nu})$-Hölder-co-coercive.
Then, for every integer $T\geqslant1$ before termination,
\[
\min_{1\leqslant t\leqslant T}\left\|F(x_{t})-x_{t}\right\|_{2}
\leqslant
\frac{2L_{\nu}}{T^{\nu}}\left(
\frac{3}{2}\psi\left(\left\|x_{*}\right\|_{2}\right)
+\sqrt{6h^{*}(R_{T})\phi\left(\left\|x_{*}\right\|_{2}^{2}\right)}
\right)^{\nu},
\]
where $R_{T}=\sum_{t=1}^{T}\left(u_{t},-\left<u_{t},x_{t}\right>\right)$.
Moreover, $h^{*}(R_{T})\leqslant T/5$. Consequently, ignoring
universal multiplicative constants,
\begin{align*}
\min_{1\leqslant t\leqslant T}\left\|F(x_{t})-x_{t}\right\|_{2}
&=O\left(
L_{\nu}\left(
\frac{\left\|x_{*}\right\|_{2}\log(1+\left\|x_{*}\right\|_{2})}{T}
+\frac{1+\left\|x_{*}\right\|_{2}\sqrt{\log(1+\left\|x_{*}\right\|_{2})}}{\sqrt{T}}
\right)^{\nu}
\right)\\
&=\tilde{O}\left(
L_{\nu}\left(
\frac{\left\|x_{*}\right\|_{2}}{T}
+\frac{1+\left\|x_{*}\right\|_{2}}{\sqrt{T}}
\right)^{\nu}
\right),
\end{align*}
where $\tilde{O}$ also ignores logarithms.

In particular, when $\nu=1$, the bounds above apply under the equivalent
assumption that $I+\frac{1}{L_{1}}(F-I)$ is nonexpansive.
\end{theorem}
\begin{proof}
Set $G=(I-F)/2$. Since $G(x_{*})=0$, Hölder-co-coercivity gives,
for every $1\leqslant t\leqslant T$,
\[
\left\|F(x_{t})-x_{t}\right\|_{2}^{1+1/\nu}
\leqslant(2L_{\nu})^{1/\nu}
\left<F(x_{t})-x_{t},x_{*}-x_{t}\right>.
\]
Since $F(x_{t})\neq x_{t}$ before termination, we may divide this
inequality by $\left\|F(x_{t})-x_{t}\right\|_{2}$ and sum.
Theorem~\ref{thm:regret-bound-bounded-vectors} then gives
\begin{align*}
\sum_{t=1}^{T}\left\|F(x_{t})-x_{t}\right\|_{2}^{1/\nu}
&\leqslant
(2L_{\nu})^{1/\nu}\sum_{t=1}^{T}\left<u_{t},x_{*}-x_{t}\right>\\
&\leqslant
(2L_{\nu})^{1/\nu}\left(
\frac{3}{2}\psi\left(\left\|x_{*}\right\|_{2}\right)
+\sqrt{6h^{*}(R_{T})\phi\left(\left\|x_{*}\right\|_{2}^{2}\right)}
\right).
\end{align*}
The minimum of these $T$ nonnegative terms is bounded by their average.
Raising the resulting inequality to the power $\nu$ proves the first claim.
By Proposition~\ref{prop:bounded-vectors-h-star-increment} and
$h^{*}(0)=0$,
\[
h^{*}(R_{T})
\leqslant\frac{1}{5}\sum_{t=1}^{T}\left\|u_{t}\right\|_{2}^{2}
=\frac{T}{5}.
\]
Substituting this estimate and the definitions of $\phi$ and $\psi$
gives the stated bounds.
\end{proof}

\section{Conclusion and perspectives}
\label{sec:concl-persp}

Inspired by empirical success reported in the literature, the initial
goal of this work was to improve the theoretical understanding of the
parameter-free and strong adaptive character of Blackwell's algorithms
and related methods such as RM$^{+}$ and CBA$^{+}$.

In the context of approachability with convex cone targets, we introduced a
generic approach for defining algorithms that share such favorable
properties. It is based on an extended conversion scheme from OLO to
approachability and the use of OLO algorithms defined on whole convex
cones with the help of regularizers or mirror maps that are (partly)
positively homogeneous of degree 2. This construction extends and
unifies many known methods, such as Blackwell's algorithm, RM, RM$^{+}$,
the Polynomially Weighted Average Forecaster, and its RM$^{+}$-like counterpart.

We then applied this approach to define algorithms for unconstrained
OLO, thereby finding a new area of application for Blackwell's
approachability. This is achieved by (i) considering action sets that
are not compact, which is unusual in the topic of Blackwell's
approachability, (ii) relaxing Blackwell's condition, (iii)
extending Blackwell's reduction of OLO to approachability to work
for unconstrained OLO, and (iv) carefully choosing regularizers on the
unusual domain $\mathbb{R}^d\times \mathbb{R}_+^*\cup \{(0,0)\}$. The resulting algorithms
compete with the state-of-the-art regarding explicit regret bounds,
while being very simple, easy to implement and additionally
inheriting the Blackwell-like adaptive character.
The follow-up paper~\citep{grand2026onic} extends this approach to work
with non-Euclidean norms, arbitrary closed convex domains, and shows
that it recovers coin-betting-based parameter-free regret minimizers such
as Krichevsky--Trofimov, further demonstrating the unifying character
of this approach.

These results provide a new approach for designing practical iterative
methods with strong adaptive guarantees by applying Blackwell's
approachability. Our
first illustration in this spirit was the application to convex
optimization, where the resulting algorithm offers nonaccelerated guarantees that
adapt simultaneously to (i) the distance to the solution, (ii) Lipschitz
continuity, and (iii) Hölder smoothness, with no prior knowledge of
these quantities. Future work may develop this approach to achieve
accelerated rates, per-coordinate adaptivity (similar to
AdaGrad-Diagonal), adaptivity to noise, and guarantees for nonconvex
objectives.

The other application to optimization dealt with fixed point
iterations, where the resulting method achieves optimal adaptivity
to (i) the distance to the set of fixed points and to (ii)
regularity properties analogous to Hölder smoothness. These highly
adaptive properties suggest that approachability-based methods could
also be widely applied to the theory of monotone operators and
splitting methods.

\addtocontents{toc}{\protect\setcounter{tocdepth}{-1}}
\section*{LLM usage disclosure}
\label{sec:llm-usage-disclosure}
The core ideas of this work were laid down between 2023 and the
beginning of 2026, before LLMs became sharp for mathematics. During
Spring 2026, LLMs were used for exploring the analytic properties of
numerous possible regularizers, before settling with those presented
in Sections~\ref{sec:bound-payoff-vect} and
\ref{sec:unbo-payoff-vect}. LLMs were subsequently useful for
proofreading and polishing. 

\section*{Acknowledgments}
The author is indebted to Vianney Perchet (resp.\ to Francesco Orabona)
for introducing him to the topic of Blackwell's approachability
(resp.\ of parameter-free regret minimization). Additionally, this work
benefited from insightful discussions with Hector
Denis, Ryan D'Orazio, Côme Fiegel, Julien Grand-Clément, Sylvain
Sorin and Jérôme Taupin.
This work was supported by the French Agence
Nationale de la Recherche (ANR) under reference
\texttt{ANR-21-CE40-0020} (CONVERGENCE project), and by a public grant
as part of the \emph{Investissement d'avenir project}, reference
\texttt{ANR-11-LABX-0056-LMH}, LabEx LMH.

\addtocontents{toc}{\protect\setcounter{tocdepth}{1}}
\bibliographystyle{plainnat-nolinks}
\bibliography{bib}

\appendix
\phantomsection
\addcontentsline{toc}{section}{Appendix}
\addtocontents{toc}{\protect\setcounter{tocdepth}{-1}}

\section{Convexity tools}
\label{sec:convexity-tools}

\begin{proposition}[Fenchel--Young inequality]
 \label{prop:fenchel-ineq}
 Let $f\colon\mathbb{R}^{d}\to\mathbb{R}\cup\{+\infty\}$ be a proper function.
 For all $x,y\in\mathbb{R}^{d}$,
 $\left<y,x\right>\leqslant f(x)+f^{*}(y)$.
\end{proposition}



\begin{proposition}[See, e.g., {\citealp[Theorem~23.5]{rockafellar1970convex}}]
  \label{prop:conjugate-properties}
Let $f\colon \mathbb{R}^{d}\to \mathbb{R}\cup\{+\infty\}$ be a proper lower semicontinuous convex
function and $x,y\in \mathbb{R}^{d}$. The following statements are equivalent:
\begin{enumerate}[(i)]
\item $x\in \partial f^{*}(y)$,
\item $y\in \partial f(x)$,
\item\label{item:fenchel-identity} $\left< y, x \right> =f(x)+f^{*}(y)$,
\item $x\in \Argmax_{x'\in \mathbb{R}^{d}}\left\{ \left< y, x' \right> - f(x') \right\}$,
\item $y\in \Argmax_{y'\in \mathbb{R}^{d}}\left\{ \left< y', x \right> - f^{*}(y') \right\}$.
\end{enumerate}
\end{proposition}


\begin{definition}[Smoothness]
Let $f\colon \mathbb{R}^d\to \mathbb{R}$ be a differentiable function, $\left\|\,\cdot\,\right\|$ a
norm in $\mathbb{R}^d$ and $L>0$. $f$ is $L$-\emph{smooth} with respect to
$\left\|\,\cdot\,\right\|$ if for all $x,x'\in \mathbb{R}^d$,
$\left| D_f(x',x) \right| \leqslant \frac{L}{2}\left\| x'-x \right\|^2$, in other
words,
\[ \left| f(x')-f(x)-\left< \nabla f(x), x'-x \right> \right| \leqslant \frac{L}{2}\left\| x'-x \right\|^2. \]
\end{definition}

\begin{definition}[Strong convexity]
Let $f\colon \mathbb{R}^d\to \mathbb{R}\cup\{+\infty\}$, $\left\|\,\cdot\,\right\|$ a norm in $\mathbb{R}^d$ and $K>0$.
$f$ is $K$-\emph{strongly convex} with respect to $\left\|\,\cdot\,\right\|$ if for
all $x,x'\in \mathbb{R}^d$ and $\lambda\in \left[ 0,1 \right]$,
\[ f(\lambda x+(1-\lambda)x')\leqslant \lambda f(x)+(1-\lambda)f(x')-\frac{K\lambda(1-\lambda)}{2}\left\| x'-x \right\|^2. \]
\end{definition}

\begin{proposition}[Duality between strong convexity and smoothness,
  {\citealp[Theorem~3]{kakade2012regularization}}]
  \label{prop:strong-convexity-smoothness}
Let $f\colon\mathbb{R}^{d}\to\mathbb{R}\cup\{+\infty\}$ be a proper,
lower semicontinuous convex function, $\left\|\,\cdot\,\right\|$ a norm
in $\mathbb{R}^{d}$ and $K>0$. Then $f$ is $K$-strongly convex with
respect to $\left\|\,\cdot\,\right\|$ if and only if $f^{*}$ is finite
and differentiable on $\mathbb{R}^{d}$ and $1/K$-smooth with respect
to $\left\|\,\cdot\,\right\|_{*}$.
\end{proposition}

\begin{proposition}[{\citealp[Lemma~17]{shalev2007online}}]
  \label{prop:classic-str-cvx}
The squared Euclidean norm $h_{2}\colon x\mapsto\frac{1}{2}\left\|x\right\|_{2}^{2}$
is $1$-strongly convex and $1$-smooth with respect to $\left\|\,\cdot\,\right\|_{2}$.
More generally, for $1<p\leqslant2$, the function
$x\mapsto\frac{1}{2}\left\|x\right\|_{p}^{2}$ is
$(p-1)$-strongly convex with respect to $\left\|\,\cdot\,\right\|_{p}$.
\end{proposition}

\begin{proposition}
  \label{prop:pos-hom-2}
Let $f\colon \mathbb{R}^d\to \mathbb{R}\cup\{+\infty\}$ be a proper, lower semicontinuous, convex function that is
positively homogeneous of degree 2. Then, $f,f^*\geqslant 0$ and $f(0)=f^*(0)=0$.
\end{proposition}
\begin{proof}
Choose $z\in\operatorname{dom}f$.
By lower semicontinuity and homogeneity,
$f(0)\leqslant\lim_{\lambda\to0^{+}}\lambda^{2}f(z)=0$.
Thus $f(0)$ is finite, and homogeneity at zero gives $f(0)=0$.
For $x\in\operatorname{dom}f$ and $0<\lambda<1$, convexity gives
\[
\lambda^{2}f(x)=f(\lambda x)\leqslant\lambda f(x),
\]
so $f(x)\geqslant0$.
Finally, using $x=0$ in the definition of the conjugate gives
$f^{*}(y)\geqslant0$ for every $y$, and
$f^{*}(0)=-\inf f=0$.
\end{proof}

\section{Convex cones}
\label{sec:closed-convex-cones}

For background on convex cones and polarity, see \citet[Section~14]{rockafellar1970convex}.

\begin{definition}
A nonempty set $\mathcal{C}\subset\mathbb{R}^{d}$ is a \emph{convex cone} if,
for all $x,x'\in\mathcal{C}$ and $\lambda\geqslant0$,
$x+x'\in\mathcal{C}$ and $\lambda x\in\mathcal{C}$.
It is a \emph{closed convex cone} if it is also closed.
\end{definition}
\begin{remark}
Since a closed convex cone $\mathcal{C}$ is nonempty, closed, and convex, its Euclidean
projection onto $\mathcal{C}$ is well-defined and denoted $\Pi_{\mathcal{C}}$.
\end{remark}

\begin{definition}
Let $\mathcal{A}\subset \mathbb{R}^d$. The \emph{polar cone} of $\mathcal{A}$ is the set
\[ \mathcal{A}^{\circ }=\left\{ y\in \mathbb{R}^d,\ \forall x\in \mathcal{A},\ \left< y, x \right> \leqslant 0 \right\}.  \]
\end{definition}
\begin{proposition}
  \label{prop:polar-closed-convex}
A polar cone is a closed convex cone.
\end{proposition}

\begin{proposition}
  If $\mathcal{C}$ is a closed convex cone, then $\mathcal{C}^{\circ \circ}=\mathcal{C}$.
\end{proposition}

\begin{proposition}
  \label{prop:negative-positive-orthant}
The negative orthant $\mathbb{R}_-^d$ is a closed convex cone and its polar
cone is the positive orthant $\mathbb{R}_+^d$.
\end{proposition}

\begin{theorem}[Moreau's decomposition theorem, \citealp{moreau1965proximite}]
\label{thm:moreau}
Let $\mathcal{C}\subset \mathbb{R}^d$ be a closed convex cone. For all $x\in \mathbb{R}^d$, it holds that:
\[ x=\Pi_{\mathcal{C}}(x)+\Pi_{\mathcal{C}^\circ }(x), \]
where $\Pi_{\mathcal{C}}$ and $\Pi_{\mathcal{C}^\circ}$ denote the Euclidean projection onto
$\mathcal{C}$ and $\mathcal{C}^\circ$ respectively.
\end{theorem}

\section{Regularizers and FTRL}
\label{sec:regularizers-ftrl}
\begin{proposition}[\(\ell^{p}\) regularization on a polar cone]
\label{prop:lp-regularizer}
Let $\mathcal{C}\subset\mathbb{R}^{d}$ be a closed convex cone,
$1<p<+\infty$, $q=p/(p-1)$,
$H=\frac{1}{2}\left\|\,\cdot\,\right\|_{p}^{2}$ and
$h=H+I_{\mathcal{C}^{\circ}}$.
For $y\in\mathbb{R}^{d}$, denote by $\Pi_{\mathcal{C}}^{(q)}(y)$
the unique point of $\mathcal{C}$ minimizing
$\left\|y-z\right\|_{q}$ over $z\in\mathcal{C}$.
For $q=2$, this is the Euclidean projection $\Pi_{\mathcal{C}}$.
\begin{enumerate}[(i)]
\item $h$ is a regularizer, positively homogeneous of degree $2$,
with domain $\mathcal{C}^{\circ}$ and $h(0)=h^{*}(0)=0$.
For every $y\in\mathbb{R}^{d}$,
\[
h^{*}(y)=\frac{1}{2}\operatorname{dist}_{q}(y,\mathcal{C})^{2},
\qquad
\nabla h^{*}(y)
=\nabla H^{*}\!\left(y-\Pi_{\mathcal{C}}^{(q)}(y)\right),
\]
where $H^{*}=\frac{1}{2}\left\|\,\cdot\,\right\|_{q}^{2}$.
\item If $1<p\leqslant2$, then $h$ is $(p-1)$-strongly convex
with respect to $\left\|\,\cdot\,\right\|_{p}$ and $h^{*}$ is
$1/(p-1)$-smooth with respect to $\left\|\,\cdot\,\right\|_{q}$.
\item If $\mathcal{C}=\mathbb{R}_{-}^{d}$, then
\[
h^{*}(y)=\frac{1}{2}\left\|y_{+}\right\|_{q}^{2},
\qquad
\nabla h^{*}(y)=\nabla H^{*}(y_{+})
=\left\|y_{+}\right\|_{q}^{2-q}y_{+}^{q-1}.
\]
If $\mathcal{C}=\mathbb{R}_{+}^{d}$, then
\[
h^{*}(y)=\frac{1}{2}\left\|(-y)_{+}\right\|_{q}^{2},
\qquad
\nabla h^{*}(y)
=-\left\|(-y)_{+}\right\|_{q}^{2-q}(-y)_{+}^{q-1}.
\]
Powers of nonnegative vectors are taken component-wise.
Each gradient is defined to be zero when its positive-part
argument is zero.
\end{enumerate}
\end{proposition}
\begin{proof}
Hölder's inequality gives
$H^{*}=\frac{1}{2}\left\|\,\cdot\,\right\|_{q}^{2}$.
The function $h$ is proper, lower semicontinuous and strictly convex,
and $0\leqslant h^{*}\leqslant H^{*}<+\infty$, so it is a regularizer.
Its domain, homogeneity and values at zero follow directly.

The projection $\Pi_{\mathcal{C}}^{(q)}(y)$ exists by coercivity
and is unique by strict convexity of $H^{*}$.
Set $x=\nabla H^{*}(y-\Pi_{\mathcal{C}}^{(q)}(y))$.
First-order optimality and conicity give
\[
x\in\mathcal{C}^{\circ},
\qquad
\left<x,\Pi_{\mathcal{C}}^{(q)}(y)\right>=0.
\]
Since $y-\Pi_{\mathcal{C}}^{(q)}(y)\in\partial H(x)$,
these relations imply $y\in\partial h(x)$.
Propositions~\ref{prop:conjugate-properties} and
\ref{prop:h-star-diff} therefore give $\nabla h^{*}(y)=x$ and
\[
h^{*}(y)=\left<y,x\right>-H(x)
=H^{*}\!\left(y-\Pi_{\mathcal{C}}^{(q)}(y)\right).
\]

Strong convexity follows from Proposition~\ref{prop:classic-str-cvx}
by restriction to $\mathcal{C}^{\circ}$, and smoothness follows from
Proposition~\ref{prop:strong-convexity-smoothness}.
For the negative and positive orthants, the projection residuals
are respectively $y_{+}$ and $-(-y)_{+}$.
The stated formulas follow by differentiating $H^{*}$.
\end{proof}

\begin{proposition}[FTRL regret bound]
  \label{prop:ftrl-regret}
Let $(h_{t})_{t\geqslant1}$ be regularizers with common domain
$\mathcal{X}$ such that $h_{t+1}\geqslant h_{t}$ for every
$t\geqslant1$. For payoff vectors $u_{t}\in\mathbb{R}^{d}$, set
$U_{0}=0$, $U_{t}=\sum_{s=1}^{t}u_{s}$ and
$x_{t}=\nabla h_{t}^{*}(U_{t-1})$.
Then, for every $x\in\mathcal{X}$ and $T\geqslant1$,
\[
\sum_{t=1}^{T}\left<u_{t},x-x_{t}\right>
\leqslant h_{T+1}(x)+h_{1}^{*}(0)
+\sum_{t=1}^{T}D_{h_{t}^{*}}(U_{t},U_{t-1}).
\]
\end{proposition}
\begin{proof}
Since $h_{t+1}\geqslant h_{t}$ implies
$h_{t+1}^{*}\leqslant h_{t}^{*}$, telescoping gives
\begin{align*}
h_{T+1}^{*}(U_{T})-h_{1}^{*}(0)
&=\sum_{t=1}^{T}
\left(h_{t+1}^{*}(U_{t})-h_{t}^{*}(U_{t-1})\right)\\
&\leqslant\sum_{t=1}^{T}
\left(\left<u_{t},x_{t}\right>
+D_{h_{t}^{*}}(U_{t},U_{t-1})\right).
\end{align*}
The regret bound follows from the Fenchel--Young inequality
$\left<U_{T},x\right>\leqslant h_{T+1}(x)+h_{T+1}^{*}(U_{T})$.
\end{proof}

\section{Mirror maps and OMD}
\label{sec:prop-mirr-maps}

\begin{proposition}[\(\ell^{p}\) mirror maps]
\label{prop:lp-mirror-maps}
Let $1<p<+\infty$, $q=p/(p-1)$ and
$H=\frac{1}{2}\left\|\,\cdot\,\right\|_{p}^{2}$ on $\mathbb{R}^{d}$.
Then $H$ is a mirror map compatible with every nonempty closed convex
set $\mathcal{X}\subset\mathbb{R}^{d}$, and
$H^{*}=\frac{1}{2}\left\|\,\cdot\,\right\|_{q}^{2}$.
Both $H$ and $H^{*}$ are positively homogeneous of degree $2$, with
$H(0)=H^{*}(0)=0$.
For nonzero $x,y\in\mathbb{R}^{d}$,
\begin{align*}
\nabla H(x)&=\left\|x\right\|_{p}^{2-p}
\left(\operatorname{sgn}(x_{i})|x_{i}|^{p-1}\right)_{i=1}^{d},\\
\nabla H^{*}(y)&=\left\|y\right\|_{q}^{2-q}
\left(\operatorname{sgn}(y_{i})|y_{i}|^{q-1}\right)_{i=1}^{d},
\end{align*}
and $\nabla H(0)=\nabla H^{*}(0)=0$.
The maps $\nabla H$ and $\nabla H^{*}$ are inverses of one another.
For $1<p\leqslant2$, $H$ is $(p-1)$-strongly convex with respect to
$\left\|\,\cdot\,\right\|_{p}$.
For $2\leqslant p<+\infty$, it is $(p-1)$-smooth with respect to
$\left\|\,\cdot\,\right\|_{p}$.

\end{proposition}
\begin{proof}
The conjugate formula, strong convexity and smoothness follow from
Proposition~\ref{prop:lp-regularizer} with $\mathcal{C}=\{0\}$,
using exponent $q$ for the smoothness assertion.
The homogeneity and values at zero follow from the squared-norm formulas.
Differentiation gives the two gradient formulas at nonzero inputs.
Their continuous extensions at zero are the gradients there, since
$H(x)$ and $H^{*}(x)$ are $O(\left\|x\right\|_{2}^{2})$ as $x\to0$.
The formulas give
$\nabla H^{*}(\nabla H(x))=x$ and
$\nabla H(\nabla H^{*}(y))=y$ for every $x,y\in\mathbb{R}^{d}$.
Thus $\nabla H$ is onto $\mathbb{R}^{d}$.
Together with continuity, strict convexity and
$\operatorname{dom}H=\mathbb{R}^{d}$, this verifies
Definition~\ref{def:mirror-maps} for every such $\mathcal{X}$.
\end{proof}

\begin{proposition}
\label{prop:omd-regret}
Let $\mathcal{X}\subset\mathbb{R}^{d}$ be a nonempty closed convex set,
$H$ a mirror map compatible with $\mathcal{X}$,
and $x_{1}\in\mathcal{X}\cap\mathcal{D}_{H}$.
For payoff vectors $r_{t}\in\mathbb{R}^{d}$, define
\[
x_{t+1}=\argmax_{x\in\mathcal{X}}
\left\{\left<\nabla H(x_{t})+r_{t},x\right>-H(x)\right\}.
\]
Then, for every $x\in\mathcal{X}\cap\operatorname{dom}H$ and $T\geqslant1$,
\begin{align*}
\sum_{t=1}^{T}\left<r_{t},x-x_{t}\right>
&\leqslant D_{H}(x,x_{1})-D_{H}(x,x_{T+1})\\
&\quad+\sum_{t=1}^{T}
D_{H^{*}}\left(\nabla H(x_{t})+r_{t},\nabla H(x_{t})\right).
\end{align*}
\end{proposition}
\begin{proof}
The optimality condition for $x_{t+1}$ and the definition of the
Bregman divergence give
\begin{align*}
\left<r_{t},x-x_{t}\right>
&\leqslant D_{H}(x,x_{t})-D_{H}(x,x_{t+1})\\
&\quad+\left<r_{t},x_{t+1}-x_{t}\right>-D_{H}(x_{t+1},x_{t}).
\end{align*}
By the Fenchel--Young inequality (Proposition~\ref{prop:fenchel-ineq})
and the inverse-gradient identities in Proposition~\ref{prop:mirror-maps},
\begin{align*}
\left<r_{t},x_{t+1}-x_{t}\right>-D_{H}(x_{t+1},x_{t})
&\leqslant H^{*}\left(\nabla H(x_{t})+r_{t}\right)
 -H^{*}\left(\nabla H(x_{t})\right)-\left<r_{t},x_{t}\right>\\
&=D_{H^{*}}\left(\nabla H(x_{t})+r_{t},\nabla H(x_{t})\right).
\end{align*}
Summing over $t=1,\dots,T$ proves the claim.
\end{proof}

\section{Postponed proofs}
\label{sec:postponed-proofs}

\subsection{Proof of Proposition~\ref{prop:hmc}}
\label{sec:hmc}
\eqref{item:hmc-condition} Let $x\in (\mathbb{R}_-^d)^\circ =\mathbb{R}_+^d$. If $x=0$, the
dot product from Blackwell's condition is zero for any value of
$\mathfrak{a}(x)$. If $x\neq 0$, because
$\left< \mathbbm{1}, x \right> =\left\| x \right\|_1$, for all $u\in \mathbb{R}^d$,
\begin{align*}
  \left< \rho\left( \mathfrak{a}(x),u  \right) , x \right> &= \left< \rho\left( \frac{x}{\left\| x \right\|_1} , u\right) ,x \right>=\left< u-\left< u, \frac{x}{\left\| x \right\|_1} \right> \mathbbm{1}, x \right> \\
  &=\left< u, x \right> - \left< u, \frac{x}{\left\| x \right\|_1} \right> \left< \mathbbm{1}, x \right> =\left< u, x \right> - \left< u, x \right>=0.
\end{align*}

\eqref{item:hmc-regret} For all $a\in \Delta_d$,
\begin{align*}
\left< \sum_{t=1}^{T}r_t, a \right> &=\left< \sum_{t=1}^{T}\rho(a_t,u_t), a \right> =\sum_{t=1}^{T}\left< u_t-\left< u_t, a_t \right> \mathbbm{1}, a \right> \\
  &=\sum_{t=1}^{T}\left( \left< u_t, a \right> - \left< u_t, a_t \right> \left< \mathbbm{1}, a \right> \right)=\sum_{t=1}^{T}\left< u_t, a-a_t \right>.
\end{align*}

\subsection{Proof of Proposition~\ref{prop:bounded-payoffs-regularizer}}

The domain of $h$ is indeed $\mathbb{R}^d\times \mathbb{R}_+^*\cup \{(0,0)\}$ by definition.
For $\xi>0$, we can write $h$ as
\begin{equation}
\label{eq:h-decomp}
h(w,\xi)=\frac{3}{2}\left(\left\|w\right\|_{2}^{2}+\xi^{2}+\left\|w\right\|_{2}^{2}\log\left(1+\frac{\left\|w\right\|_{2}^{2}}{\xi^{2}}\right)+\xi\psi\left(\left\|w/\xi\right\|_{2}\right)\right). 
\end{equation}
We prove that the last two terms are convex. The first two terms will
then give strong (and thus strict) convexity.

For $v\geqslant0$, set $f(v)=v\sqrt{\log(1+v^{2})}$. This function is
nonnegative and nondecreasing. For $v>0$, differentiation gives
\[ f''(v)=\frac{v\left((v^{2}+3)\log(1+v^{2})-v^{2}\right)}{(1+v^{2})^{2}\left(\log(1+v^{2})\right)^{3/2}}>0, \]
where positivity follows from
$\log(1+v^{2})\geqslant v^{2}/(1+v^{2})$. Since $f$ is continuous at
zero, it is convex on $[0,+\infty)$. Therefore,
$w\mapsto f(\left\|w\right\|_{2})$ is convex, and so is the associated
perspective function
\[ (w,\xi)\longmapsto \xi f\left(\left\|w/\xi\right\|_{2}\right). \]
Moreover, this function is nonnegative on the half-space $\xi>0$, so its square
is convex as well. Thus,
\[ \left\|w\right\|_{2}^{2}\log\left(1+\frac{\left\|w\right\|_{2}^{2}}{\xi^{2}}\right)=\left(\xi f\left(\left\|w/\xi\right\|_{2}\right)\right)^{2} \]
is convex on that half-space.

Similarly, for $v\geqslant0$,
\[ \psi'(v)=\log(1+v)\geqslant0,\qquad \psi''(v)=\frac{1}{1+v}>0. \]
Consequently, $w\mapsto\psi(\left\|w\right\|_{2})$ is convex, and the associated 
perspective function $(w,\xi)\mapsto\xi\psi(\left\|w/\xi\right\|_{2})$ is
convex on $\xi>0$.

Extending these two terms by zero at $(0,0)$ and by $+\infty$ outside
$\mathcal{K}$ preserves convexity. Indeed, the logarithmic term is
nonnegative and positively homogeneous of degree $2$, whereas the term
involving $\psi$ is positively homogeneous of degree $1$, so the
convexity inequality also holds on segments joining the origin to a
point with $\xi>0$. The last two terms in (\ref{eq:h-decomp}) are thus
convex. $h$ is then strictly convex because the sum of the first two
terms is strictly convex.

We now turn to lower semicontinuity. The function $h$ is continuous for $\xi>0$. At the origin, lower semicontinuity follows from
$h\geqslant0=h(0,0)$. At any other point $(w_{0},0)$ of the boundary,
we have $w_{0}\neq0$, and
\[ \left\|w\right\|_{2}^{2}\log\left(1+\frac{\left\|w\right\|_{2}^{2}}{\xi^{2}}\right)\longrightarrow+\infty \]
as $(w,\xi)\to(w_{0},0)$ with $\xi>0$. Since all terms in
(\ref{eq:h-decomp}) are nonnegative, this proves lower semicontinuity
there. At points with $\xi<0$, the function is identically $+\infty$
in a neighborhood. Hence $h$ is lower semicontinuous everywhere.

This proves that $h$ is a pre-regularizer, and Proposition~\ref{prop:reg-suff-cond} ensures
that strong convexity makes it a regularizer.

\subsection{Proof of Proposition~\ref{prop:reg-unbounded-payoffs}}
\label{sec:unbounded-regularizer-proof}

The domain follows from the definition. For $\xi>0$, we have
\[
h_{C}(w,\xi)
=\left\|w\right\|_{2}^{2}+\xi^{2}
+C(1+\xi\log\xi)
+C_{0}\frac{\left\|w\right\|_{2}^{2}}{\xi}
+\left\|w\right\|_{2}^{2}
 \log\left(1+\frac{\left\|w\right\|_{2}^{2}}{\xi^{2}}\right).
\]
We prove that the last three terms are convex. The squared Euclidean
norm in the first two terms will then give strong convexity.

For $v\geqslant0$, set $f(v)=v\sqrt{\log(1+v^{2})}$.
This function is nonnegative and nondecreasing. For $v>0$,
\[
f''(v)=
\frac{v\left((v^{2}+3)\log(1+v^{2})-v^{2}\right)}
{(1+v^{2})^{2}\left(\log(1+v^{2})\right)^{3/2}}>0,
\]
where we used $\log(1+v^{2})\geqslant v^{2}/(1+v^{2})$.
Since $f$ is continuous at zero, it is convex on $[0,+\infty)$.
Thus $w\mapsto f\left(\left\|w\right\|_{2}\right)$ is convex, and its
perspective
\[
(w,\xi)\longmapsto
\xi f\left(\left\|w/\xi\right\|_{2}\right)
\]
is convex on $\xi>0$. This function is nonnegative, so its square
\[
\left\|w\right\|_{2}^{2}
\log\left(1+\frac{\left\|w\right\|_{2}^{2}}{\xi^{2}}\right)
=\left(\xi f\left(\left\|w/\xi\right\|_{2}\right)\right)^{2}
\]
is convex as well.

The function $(w,\xi)\mapsto\left\|w\right\|_{2}^{2}/\xi$
is the perspective of the convex function
$w\mapsto\left\|w\right\|_{2}^{2}$, and is therefore convex on
$\xi>0$. Moreover, the second derivative of
$\xi\mapsto1+\xi\log\xi$ is $1/\xi>0$.

We extend the logarithmic term and the quadratic perspective by zero
at the origin, and the entropy term by its limit $1$ there.
These extensions preserve convexity. The logarithmic term and the
quadratic perspective are nonnegative and positively homogeneous of
degrees $2$ and $1$, respectively. For the entropy term, if $0<t<1$
and $\xi>0$, then
\[
1+t\xi\log(t\xi)
=1+t\xi\log\xi+t\xi\log t
\leqslant1+t\xi\log\xi.
\]
Thus the convexity inequality also holds on segments joining the
origin to a point with $\xi>0$. Extending by $+\infty$ outside the
domain preserves convexity. Consequently,
$h_{C}(w,\xi)-\left\|w\right\|_{2}^{2}-\xi^{2}$ is convex, so
$h_{C}$ is $2$-strongly convex for the Euclidean norm on
$\mathbb{R}^{d+1}$.

We now prove lower semicontinuity. The function is continuous for $\xi>0$. As $(w,\xi)\to(0,0)$ with $\xi>0$, the entropy term tends
to $C$, and all the other terms are nonnegative. Hence
\[
\liminf_{(w,\xi)\to(0,0)}h_{C}(w,\xi)
\geqslant C=h_{C}(0,0).
\]
At a boundary point $(w_{0},0)$ with $w_{0}\neq0$,
\[
C_{0}\frac{\left\|w\right\|_{2}^{2}}{\xi}
\longrightarrow+\infty
\]
as $(w,\xi)\to(w_{0},0)$ with $\xi>0$.
The remaining terms are nonnegative, since
$1+\xi\log\xi\geqslant1-e^{-1}>0$.
At points with $\xi<0$, the function is identically $+\infty$
in a neighborhood. This proves lower semicontinuity everywhere.

The function $h_{C}$ is proper because it is finite at the origin.
It is therefore a pre-regularizer, and its strong convexity and
Proposition~\ref{prop:reg-suff-cond} make it a regularizer.
Finally, $h_{C}\geqslant0$, so
\[
h_{C}^{*}(0,0)
=\sup_{(w,\xi)\in\mathbb{R}^{d}\times\mathbb{R}}
\left\{-h_{C}(w,\xi)\right\}\leqslant0.
\]
\subsection{Proof of Proposition~\ref{prop:unbounded-vectors-key}}
\label{sec:unbounded-vectors-key-proof}

 Set $\Phi(w,\xi)=\xi^{2}\phi(\left\|w\right\|_{2}^{2}/\xi^{2})$ for $\xi>0$
 and $\Phi(0,0)=0$. We use the convention $0\log0=0$.

 Suppose first that $\xi>0$, so $a=w/\xi$ and
 $(z,\zeta)=\nabla h_{C_{1}}(w,\xi)$. Fenchel equality gives
 \begin{align*}
  &h_{C_{2}}^{*}(z+u,\zeta-\left< u,a\right>)
       -h_{C_{1}}^{*}(z,\zeta)\\
  &\quad=\sup_{(w',\xi')\in\operatorname{dom}h_{C_{1}}}
   \left\{\left< u,w'-\xi'a\right>\right.\\
  &\qquad\left.-D_{h_{C_{1}}}((w',\xi'),(w,\xi))
    -(C_{2}-C_{1})(1+\xi'\log\xi')\right\}.
 \end{align*}
 The origin contributes at most zero. We bound the other candidates
 in two cases.

 If $0<\xi'\leqslant2\xi$, we claim that
 \[
  D_{\Phi}((w',\xi'),(w,\xi))
    \geqslant\frac{\left\|w'-\xi'a\right\|_{2}^{2}}{2}.
 \]
 Indeed, with the notation of Lemma~\ref{lem:bounded-increment-derivatives},
 we have $\Phi(w,\xi)=(\xi\widehat{\phi}(a))^{2}$, where
 $\nabla^{2}\widehat{\phi}(a)\succeq5I_{d}/(6\widehat{\phi}(a))$.
 For $(\omega,\eta)\in\mathbb{R}^{d}\times\mathbb{R}$, differentiation gives
 \begin{align*}
  &\nabla^{2}\Phi(w,\xi)[(\omega,\eta),(\omega,\eta)]\\
  &\quad=2\left(\eta \widehat{\phi}(a)
       +\left<\nabla \widehat{\phi}(a),\omega-\eta a\right>\right)^{2}\\
  &\qquad+2\widehat{\phi}(a)(\omega-\eta a)^{\top}
       \nabla^{2}\widehat{\phi}(a)(\omega-\eta a)\\
  &\quad\geqslant\frac{5}{3}\left\|\omega-\eta a\right\|_{2}^{2}.
 \end{align*}
 Integrating this inequality along the segment from $(w,\xi)$ to
 $(w',\xi')$ yields
 \begin{align*}
  D_{\Phi}((w',\xi'),(w,\xi))
  &\geqslant\frac{5}{3}\left\|w'-\xi'a\right\|_{2}^{2}
      \int_{0}^{1}\frac{(1-s)\xi^{2}}{((1-s)\xi+s\xi')^{2}}\,ds\\
  &\geqslant\frac{5}{3}\left\|w'-\xi'a\right\|_{2}^{2}
      \int_{0}^{1}\frac{1-s}{(1+s)^{2}}\,ds\\
  &=\frac{5}{3}(1-\log2)\left\|w'-\xi'a\right\|_{2}^{2}
   \geqslant\frac{\left\|w'-\xi'a\right\|_{2}^{2}}{2}.
 \end{align*}
 By convexity of the other terms and $1+\xi'\log\xi'\geqslant0$,
 the corresponding expression in the supremum is at most
 \[
  \left< u,w'-\xi'a\right>-\frac{\left\|w'-\xi'a\right\|_{2}^{2}}{2}
   \leqslant\frac{\left\|u\right\|_{2}^{2}}{2}.
 \]

 If $\xi'>2\xi$, direct calculation and convexity of $\Phi$ give
 \begin{align*}
  &D_{h_{C_{1}}}((w',\xi'),(w,\xi))
       +(C_{2}-C_{1})(1+\xi'\log\xi')\\
  &\quad\geqslant\frac{C_{0}\left\|w'-\xi'a\right\|_{2}^{2}}{\xi'}
    +C_{1}\xi'\left(\log\frac{\xi'}{\xi}-1+\frac{\xi}{\xi'}\right)
    +(C_{2}-C_{1})\xi'\\
  &\quad\geqslant\frac{C_{0}\left\|w'-\xi'a\right\|_{2}^{2}}{\xi'}
    +\frac{C_{2}\xi'}{6},
 \end{align*}
 where we used $1+s\log s\geqslant s$ and the fact that
 $r\mapsto\log r-1+1/r$ increases for $r>1$, with
 $\log2-1/2\geqslant1/6$. Thus the expression in the supremum is at most
 \begin{align*}
  \left< u,w'-\xi'a\right>
    -\frac{C_{0}\left\|w'-\xi'a\right\|_{2}^{2}}{\xi'}
    -\frac{C_{2}\xi'}{6}
  &\leqslant\frac{\left\|u\right\|_{2}^{2}\xi'}{4C_{0}}
    -\frac{C_{2}\xi'}{6}\\
  &\leqslant\frac{C_{2}\xi'}{8}-\frac{C_{2}\xi'}{6}
   \leqslant0.
 \end{align*}
 This proves the desired bound when $\xi>0$.

 It remains to consider $(w,\xi)=(0,0)$, in which case $a=0$ and
 $(z,\zeta)\in\partial h_{C_{1}}(0,0)$. Applying the subgradient
 inequality at $(sx',s)$ and dividing by $s>0$ gives
 \[
  \left< z,x'\right>+\zeta
   \leqslant C_{1}\log s+C_{0}\left\|x'\right\|_{2}^{2}
              +s\phi(\left\|x'\right\|_{2}^{2}).
 \]
 Taking $s\to0^{+}$ with $x'=0$ shows that $C_{1}=0$, and taking
 the limit for arbitrary $x'$ gives
 $\left< z,x'\right>+\zeta\leqslant C_{0}\left\|x'\right\|_{2}^{2}$.
 Fenchel equality gives $h_{0}^{*}(z,\zeta)=0$. For $\xi'>0$,
 applying this inequality at $x'=w'/\xi'$ yields
 \begin{align*}
  \left< z+u,w'\right>+\zeta\xi'-h_{C_{2}}(w',\xi')
  &\leqslant\left< u,w'\right>-\Phi(w',\xi')
               -C_{2}(1+\xi'\log\xi')\\
  &\leqslant\left< u,w'\right>-\left\|w'\right\|_{2}^{2}
   \leqslant\frac{\left\|u\right\|_{2}^{2}}{4}.
 \end{align*}
 The candidate origin contributes $-C_{2}\leqslant0$. Taking the
 supremum completes the proof.

\subsection{Proof of Proposition~\ref{prop:bounded-vectors-h-star-increment}}
\label{sec:bounded-vectors-increment-proof}
For $x\in\mathbb{R}^{d}$, set
\[
 \widehat{\phi}(x)=\sqrt{\phi\left(\|x\|_{2}^{2}\right)},
 \qquad
 \widehat{\psi}(x)=\psi\left(\|x\|_{2}\right).
\]
Thus, for $\xi>0$,
\[
 h(\xi x,\xi)
 =\frac{3}{2}\left(\xi^{2}\widehat{\phi}(x)^{2}
 +\xi\widehat{\psi}(x)\right).
\]
The following estimate is the main ingredient of the proof.

\begin{lemma}
 \label{lem:bounded-increment-divergence}
 For all $x,x'\in\mathbb{R}^{d}$ and $\xi,\xi'>0$,
 \begin{equation}
  \label{eq:bounded-increment-divergence-h}
  \begin{split}
   D_{h}\left((\xi' x',\xi'),(\xi x,\xi)\right)
   &\geqslant\frac{3}{2}\xi' D_{\widehat{\psi}}(x',x)\\
   &\quad+\frac{5}{4}{\xi'}^{2}
   \left(\|x'-x\|_{2}-\frac{3}{2}D_{\widehat{\psi}}(x',x)\right)_{+}^{2}.
  \end{split}
 \end{equation}
\end{lemma}

We first deduce the proposition from Lemma~\ref{lem:bounded-increment-divergence},
whose proof follows the two lemmas below.

Suppose first that $\xi>0$. Then $w=\xi a$ and
$(z,\zeta)=\nabla h(w,\xi)$. Fenchel equality gives
\[
 \begin{split}
 &h^{*}\left(z+u,\zeta-\langle u,a\rangle\right)-h^{*}(z,\zeta)\\
 &\quad=\sup_{(w',\xi')\in\operatorname{dom}h}
 \left(\langle u,w'-\xi'a\rangle
 -D_{h}\left((w',\xi'),(w,\xi)\right)\right).
 \end{split}
\]
The origin $(w',\xi')=(0,0)$ contributes $-D_{h}((0,0),(w,\xi))\leqslant0$.
Every other point of $\operatorname{dom}h$ is of the form $(\xi' x',\xi')$ for some
$\xi'>0$ and $x'\in\mathbb{R}^{d}$.
Since $\|u\|_{2}\leqslant1$ and $D_{\widehat{\psi}}(x',a)\geqslant0$,
Lemma~\ref{lem:bounded-increment-divergence} yields
\begin{equation}
 \label{eq:bounded-increment-reduction}
 \begin{split}
 &\xi'\langle u,x'-a\rangle
 -D_{h}\left((\xi' x',\xi'),(\xi a,\xi)\right)\\
 &\quad\leqslant\max_{\beta\geqslant0}
 \left(\|u\|_{2}\beta-\frac{5}{4}\beta^{2}\right)
 =\frac{1}{5}\|u\|_{2}^{2}.
 \end{split}
\end{equation}
Taking the supremum proves the bound when $\xi>0$.

If $(w,\xi)=(0,0)$, then $a=\mathfrak{a}(0,0)=0$ by definition of
 the relaxed oracle. Fenchel equality gives $h^{*}(z,\zeta)=0$
and $(z,\zeta)\in\partial h(0,0)$. Thus, for every $\xi'>0$ and
$x'\in\mathbb{R}^{d}$,
\[
 \xi'\left(\langle z,x'\rangle+\zeta\right)
 \leqslant\frac{3}{2}\left({\xi'}^{2}\widehat{\phi}(x')^{2}
 +\xi'\widehat{\psi}(x')\right).
\]
Dividing by $\xi'$ and taking the limit as $\xi'\to0^{+}$ yields
$\langle z,x'\rangle+\zeta\leqslant3\widehat{\psi}(x')/2$. Consequently,
\[
 \begin{split}
 h^{*}(z+u,\zeta)-h^{*}(z,\zeta)
 &\leqslant\sup_{x'\in\mathbb{R}^{d}}\sup_{\xi'\geqslant0}
 \left(\xi'\langle u,x'\rangle
 -\frac{3}{2}{\xi'}^{2}\widehat{\phi}(x')^{2}\right)\\
 &\leqslant\sup_{x'\in\mathbb{R}^{d}}
 \frac{\langle u,x'\rangle^{2}}{6\widehat{\phi}(x')^{2}}
 \leqslant\frac{\|u\|_{2}^{2}}{6}
 \leqslant\frac{\|u\|_{2}^{2}}{5},
 \end{split}
\]
where we used $\widehat{\phi}(x')^{2}\geqslant\|x'\|_{2}^{2}$.

It remains to prove Lemma~\ref{lem:bounded-increment-divergence}.
We first establish some lower estimates on $\widehat{\phi}$ and $\widehat{\psi}$.

\begin{lemma}
 \label{lem:bounded-increment-derivatives}
 The functions $\widehat{\phi}$ and $\widehat{\psi}$ are twice continuously
 differentiable. For every $x\in\mathbb{R}^{d}$,
 \[
  \widehat{\phi}(x)\geqslant\frac{1+\|x\|_{2}}{\sqrt{2}},
  \qquad
  \nabla^{2}\widehat{\phi}(x)\succeq\frac{5}{6\widehat{\phi}(x)}I_{d},
  \qquad
  \nabla^{2}\widehat{\psi}(x)\succeq\frac{1}{1+\|x\|_{2}}I_{d}.
 \]
 Moreover, for all $v,\varepsilon\geqslant0$,
 \[
  \sqrt{\phi\left((v+\varepsilon)^{2}\right)}
  \leqslant\sqrt{\phi\left(v^{2}\right)}
  \left(1+\frac{\varepsilon}{1+v}\right)^{2}.
 \]
\end{lemma}
\begin{proof}
 Set $v=\|x\|_{2}$. The first bound follows from
 $\phi(v^{2})\geqslant1+v^{2}\geqslant(1+v)^{2}/2$.
 Straightforward differentiation gives
 \[
  \widehat{\phi}(x)\nabla^{2}\widehat{\phi}(x)
  =\phi'(v^{2})I_{d}+
  \left(2\phi''(v^{2})-\frac{\phi'(v^{2})^{2}}{\phi(v^{2})}\right)xx^{\top}.
 \]
 Since $\phi'(v^{2})\geqslant1$, it suffices to prove
 \[
  \phi'(v^{2})+2v^{2}\phi''(v^{2})-\frac{v^{2}\phi'(v^{2})^{2}}{\phi(v^{2})}
  \geqslant\frac{5}{6}.
 \]
 Set $\lambda=1+\log(1+v^{2})$ and $\theta=1/(1+v^{2})$. Rearranging gives
 \begin{multline}
  \label{eq:bounded-increment-derivative-algebra}
   \theta\phi(v^{2})\left(
   \phi'(v^{2})+2v^{2}\phi''(v^{2})-\frac{v^{2}\phi'(v^{2})^{2}}{\phi(v^{2})}-\frac{5}{6}\right)\\
   \quad=\frac{\lambda}{6}
   \left(1+11\theta-18\theta^{2}+12\theta^{3}\right)
   -1+\frac{31}{6}\theta-4\theta^{2}-\theta^{3}.
 \end{multline}
 The elementary bound $\log(1+v^{2})\geqslant2v^{2}/(v^{2}+2)$, also applied
 after rescaling, gives
 \[
  \lambda\geqslant
  \begin{cases}
   \frac{13}{3}+\frac{2(1-32\theta)}{1+32\theta},
   &\text{if $0<\theta\leqslant\frac{1}{32}$},\\[3pt]
   3+\frac{2(1-8\theta)}{1+8\theta},
   &\text{if $\frac{1}{32}<\theta\leqslant\frac{1}{8}$},\\[3pt]
   \frac{3-\theta}{1+\theta},&\text{if $\frac{1}{8}<\theta\leqslant1$}.
  \end{cases}
 \]
 The coefficient of $\lambda$ in
 \eqref{eq:bounded-increment-derivative-algebra} is positive.
 Substitution and rearranging show that its right-hand side is
 nonnegative on each interval, proving the Hessian bound for
 $\widehat{\phi}$.

 For $x\neq0$, differentiating gives
 \[
  \nabla^{2}\widehat{\psi}(x)
  =\frac{1}{1+v}\frac{xx^{\top}}{v^{2}}
  +\frac{\log(1+v)}{v}
  \left(I_{d}-\frac{xx^{\top}}{v^{2}}\right)
  \succeq\frac{1}{1+v}I_{d},
 \]
 since $\log(1+v)\geqslant v/(1+v)$.
 The inequality also holds at zero, where
 $\nabla^{2}\widehat{\psi}(0)=I_{d}$.

 Finally,
 \[
  \frac{d}{dv}\log\sqrt{\phi(v^{2})}
  =\frac{v\phi'(v^{2})}{\phi(v^{2})}
  \leqslant\frac{2}{1+v}.
 \]
 The inequality follows by rearranging, using
 $\log(1+v^{2})\leqslant1$ for $0\leqslant v\leqslant1$
 and $\log(1+v^{2})\geqslant2v^{2}/(v^{2}+2)$ for
 $v\geqslant1$. Integrating between $v$ and
 $v+\varepsilon$ proves the last estimate.
\end{proof}

The next lemma compares the logarithmic expressions used in the proof
of Lemma~\ref{lem:bounded-increment-divergence}.

\begin{lemma}
 \label{lem:bounded-increment-scalar}
 For every $\alpha\geqslant0$ and $\gamma\geqslant1/2$,
 \[
  \gamma-\left(\sqrt{\gamma}-\frac{5}{6\sqrt{\gamma}}
  \left(\log(1+\alpha)-\frac{\alpha}{1+\alpha}\right)\right)_{+}^{2}
  \geqslant\frac{5}{6}
  \left(\frac{3}{2}\log(1+\alpha)-\frac{\alpha}{2}\right)_{+}^{2}.
 \]
\end{lemma}
\begin{proof}
 Set
 \[
  \mu(\alpha)=\log(1+\alpha)-\frac{\alpha}{1+\alpha},
  \qquad
  \nu(\alpha)=\frac{3}{2}\log(1+\alpha)-\frac{\alpha}{2}.
 \]
 Straightforward differentiation gives
 \[
  \mu'(\alpha)=\frac{\alpha}{(1+\alpha)^{2}},
  \qquad
  \nu'(\alpha)=\frac{2-\alpha}{2(1+\alpha)}.
 \]
 The left-hand side of the claimed inequality is nondecreasing in
 $\gamma$. Its value at $\gamma=1/2$ is
 \begin{equation}
  \label{eq:bounded-increment-scalar-branches}
  \begin{cases}
   \frac{5}{3}\mu(\alpha)-\frac{25}{18}\mu(\alpha)^{2},
   &\text{if $\mu(\alpha)\leqslant\frac{3}{5}$},\\[3pt]
   \frac{1}{2},&\text{if $\mu(\alpha)\geqslant\frac{3}{5}$}.
  \end{cases}
 \end{equation}
 We use basic inequality
 \begin{equation}
  \label{eq:bounded-increment-scalar-log-upper}
  \log(1+\alpha)\leqslant\frac{2\alpha}{\alpha+2}
  +\frac{\alpha^{3}}{6(\alpha+2)(\alpha+1)}.
 \end{equation}
 The desired comparison is immediate when $\nu(\alpha)\leqslant0$.
 Suppose that $\nu(\alpha)>0$. Since $\nu$ attains its maximum at $2$,
 \eqref{eq:bounded-increment-scalar-log-upper} gives
 $\nu(\alpha)\leqslant\nu(2)\leqslant2/3$.
 Thus the desired comparison holds when $\mu(\alpha)\geqslant3/5$,
 because $5\nu(\alpha)^{2}/6\leqslant10/27<1/2$.

 It remains to consider $\mu(\alpha)\leqslant3/5$. Set
 \[
  \chi(\alpha)=2\mu(\alpha)-\frac{5}{3}\mu(\alpha)^{2}-\nu(\alpha)^{2}.
 \]
 For $0\leqslant\alpha\leqslant2$, straightforward differentiation,
 \eqref{eq:bounded-increment-scalar-log-upper}, and rearranging give
 $\chi'(\alpha)\geqslant0$.
 Hence $\chi(\alpha)\geqslant\chi(0)=0$ on $[0,2]$.
 For $\alpha\geqslant2$ with $\mu(\alpha)\leqslant3/5$ and
 $\nu(\alpha)\geqslant0$,
 \[
  \chi'(\alpha)=\left(2-\frac{10}{3}\mu(\alpha)\right)\mu'(\alpha)
  -2\nu(\alpha)\nu'(\alpha)\geqslant0.
 \]
 Since $\mu$ increases and $\nu$ decreases on $[2,+\infty)$,
 these two conditions hold on an interval starting at $2$.
 Thus $\chi(\alpha)\geqslant\chi(2)\geqslant0$ there as well,
 completing the comparison with \eqref{eq:bounded-increment-scalar-branches}.
\end{proof}

\begin{proof}[Proof of Lemma~\ref{lem:bounded-increment-divergence}]
We first prove that, for all $x,x'\in\mathbb{R}^{d}$,
\begin{equation}
 \label{eq:bounded-increment-geometric}
 \widehat{\phi}(x')^{2}
 -\left(\widehat{\phi}(x)
 +\left\langle\nabla\widehat{\phi}(x),x'-x\right\rangle\right)_{+}^{2}
 \geqslant\frac{5}{6}
 \left(\|x'-x\|_{2}-\frac{3}{2}D_{\widehat{\psi}}(x',x)\right)_{+}^{2}.
\end{equation}
Indeed, the bound in Lemma~\ref{lem:bounded-increment-divergence}
follows from this estimate: straightforward differentiation gives
\begin{multline*}
 \frac{2}{3}D_{h}\left((\xi' x',\xi'),(\xi x,\xi)\right)
 ={\xi'}^{2}\widehat{\phi}(x')^{2}
 +\xi^{2}\widehat{\phi}(x)^{2}+\xi' D_{\widehat{\psi}}(x',x)\\
 \quad-2\xi\xi'\widehat{\phi}(x)
 \left(\widehat{\phi}(x)
 +\left\langle\nabla\widehat{\phi}(x),x'-x\right\rangle\right).
\end{multline*}
The minimum of this quadratic expression over $\xi\geqslant0$ is
\[
 {\xi'}^{2}\left(
 \widehat{\phi}(x')^{2}
 -\left(\widehat{\phi}(x)
 +\left\langle\nabla\widehat{\phi}(x),x'-x\right\rangle\right)_{+}^{2}
 \right)+\xi' D_{\widehat{\psi}}(x',x).
\]
To prove \eqref{eq:bounded-increment-geometric}, we may assume that
$x\neq x'$, since both sides vanish when $x=x'$. Set
\[
 \tau=\frac{\|x'-x\|_{2}}{1+\|x'\|_{2}}.
\]
For $0\leqslant \omega\leqslant1$, we have
$\|x'+\omega(x-x')\|_{2}\leqslant\|x'\|_{2}+\omega\|x'-x\|_{2}$.
Since $\phi$ is nondecreasing, Lemma~\ref{lem:bounded-increment-derivatives}
therefore gives
\[
 \widehat{\phi}\left(x'+\omega(x-x')\right)
 \leqslant\widehat{\phi}(x')\left(1+\omega\tau\right)^{2}.
\]
Integrating twice along the segment from $x'$ to $x$ and using the
Hessian estimate from Lemma~\ref{lem:bounded-increment-derivatives} yields
\[
 \begin{split}
 D_{\widehat{\phi}}(x',x)
 &=\int_{0}^{1}\omega\left\langle x-x',
 \nabla^{2}\widehat{\phi}\left(x'+\omega(x-x')\right)(x-x')
 \right\rangle\,d\omega\\
 &\geqslant\frac{5\|x'-x\|_{2}^{2}}{6\widehat{\phi}(x')}
 \int_{0}^{1}\frac{\omega}{(1+\omega\tau)^{2}}\,d\omega\\
 &=\frac{5(1+\|x'\|_{2})^{2}}{6\widehat{\phi}(x')}
 \left(\log(1+\tau)-\frac{\tau}{1+\tau}\right).
 \end{split}
\]
The same calculation with $\widehat{\psi}$ gives
\[
 D_{\widehat{\psi}}(x',x)
 \geqslant\frac{\|x'-x\|_{2}^{2}}{1+\|x'\|_{2}}
 \int_{0}^{1}\frac{\omega}{1+\omega\tau}\,d\omega
 =(1+\|x'\|_{2})\left(\tau-\log(1+\tau)\right).
\]
In particular,
\begin{equation}
 \label{eq:bounded-increment-positive-part}
 \|x'-x\|_{2}-\frac{3}{2}D_{\widehat{\psi}}(x',x)
 \leqslant(1+\|x'\|_{2})
 \left(\frac{3}{2}\log(1+\tau)-\frac{\tau}{2}\right).
\end{equation}

By Lemma~\ref{lem:bounded-increment-derivatives},
$\widehat{\phi}(x')^{2}/(1+\|x'\|_{2})^{2}\geqslant1/2$.
Applying Lemma~\ref{lem:bounded-increment-scalar} with $\alpha=\tau$ and
$\gamma=\widehat{\phi}(x')^{2}/(1+\|x'\|_{2})^{2}$ to the bound on
$D_{\widehat{\phi}}(x',x)$ gives
\[
 \frac{\widehat{\phi}(x')^{2}
 -\left(\widehat{\phi}(x')-D_{\widehat{\phi}}(x',x)\right)_{+}^{2}}
 {(1+\|x'\|_{2})^{2}}
 \geqslant\frac{5}{6}
 \left(\frac{3}{2}\log(1+\tau)-\frac{\tau}{2}\right)_{+}^{2}.
\]
Taking positive parts in \eqref{eq:bounded-increment-positive-part} and using
\[
 \widehat{\phi}(x')-D_{\widehat{\phi}}(x',x)
 =\widehat{\phi}(x)
 +\left\langle\nabla\widehat{\phi}(x),x'-x\right\rangle
\]
proves \eqref{eq:bounded-increment-geometric}.

\end{proof}

\subsection{Proof of Proposition~\ref{prop:bounded-vectors-stronger-guarantee}}
\label{sec:bounded-vectors-adaptivity-proof}

Let $e_{1},e_{2}\in\mathbb{R}^{d}$ be orthonormal, and set
\[
u_{t}=\cos\left(2t^{1/3}\right)e_{1}+\sin\left(2t^{1/3}\right)e_{2},
\qquad U_{t}=\sum_{s=1}^{t}u_{s},
\qquad p_{t}=\sqrt{6h^{*}(R_{t})}.
\]
Since $\sum_{t=1}^{T}\left\|u_{t}\right\|_{2}^{2}=T$, it suffices to prove
$p_{T}\sim\sqrt{2}\log T/3$.
Set $F(b)=\sqrt{\phi(b^{2})}$ and $G(b)=3\psi(b)/2$ for $b\geqslant0$.
For $(z,\zeta)\in\mathbb{R}^{d}\times\mathbb{R}$, optimizing over
$\xi$ and the direction of $w$ gives
\begin{equation}
\label{eq:bounded-adaptivity-variational}
\sqrt{6h^{*}(z,\zeta)}
=\sup_{b\geqslant0}
\frac{\left(\left\|z\right\|_{2}b+\zeta-G(b)\right)_{+}}{F(b)}.
\end{equation}
At a state with $\rho=\left\|z\right\|_{2}>0$ and
$p=\sqrt{6h^{*}(z,\zeta)}>0$, the action is $bz/\rho$, where $b>0$ satisfies
\begin{equation}
\label{eq:bounded-adaptivity-stationarity}
\rho=G'(b)+pF'(b),\qquad
\zeta=G(b)+pF(b)-\rho b.
\end{equation}
Convexity and the oracle identity imply that $h^{*}$ is nondecreasing
along every update segment. Moreover, $p_{1}>0$ by
\eqref{eq:bounded-adaptivity-variational}, since $G(b)=O(b^{2})$ near zero.
We shall use $G'(b)=3\log(1+b)/2$, $G''(b)=3/(2(1+b))$, and
\begin{equation}
\label{eq:bounded-adaptivity-scalar-asymptotics}
\frac{F(b)}{b}\sim F'(b)\sim\sqrt{2\log(1+b)},
\qquad F(b)F''(b)\longrightarrow1,
\end{equation}
\begingroup\emergencystretch=1em
which follow by differentiation as $b\to+\infty$.
Lemma~\ref{lem:bounded-increment-derivatives} also gives
$F(b)F''(b)\geqslant5/6$ and $bF'(b)/F(b)\leqslant2$ for all $b\geqslant0$.
\par\endgroup

To estimate $U_{t}$, identify the plane spanned by $e_{1},e_{2}$ with
$\mathbb{C}$ and set $f(s)=\exp\left(2\mathrm{i}s^{1/3}\right)$.
Since $f''$ is integrable on $[1,+\infty)$, the trapezoidal formula and
the substitution $s=v^{3}$ give
\[
e^{-2\mathrm{i}t^{1/3}}\sum_{s=1}^{t}f(s)
=-\frac{3\mathrm{i}}{2}t^{2/3}+\frac{3}{2}t^{1/3}+O(1).
\]
Consequently, setting $\rho_{t}=\left\|U_{t}\right\|_{2}$ and
$q_{t}=\left\langle u_{t},U_{t-1}/\rho_{t-1}\right\rangle$ for large $t$,
\begin{equation}
\label{eq:bounded-adaptivity-rotation}
\rho_{t}=\frac{3}{2}t^{2/3}+O(1),\qquad
q_{t}=t^{-1/3}+O(t^{-2/3}).
\end{equation}

Fix a sufficiently large $t$, so that $q_{t}>0$, and, for
$0\leqslant\lambda\leqslant1$, consider
\[
(z(\lambda),\zeta(\lambda))
=R_{t-1}+\lambda\left(u_{t},-\left\langle u_{t},a_{t}\right\rangle\right).
\]
Write $\rho=\left\|z\right\|_{2}$, $p=\sqrt{6h^{*}(z,\zeta)}$, and let
$b$ be the norm of the action at this state. Primes on $\rho,p,b$ denote differentiation in $\lambda$. All estimates below are uniform in $\lambda$.
Since $\rho^{2}=\rho_{t-1}^{2}+2\lambda\rho_{t-1}q_{t}+\lambda^{2}$,
\begin{equation}
\label{eq:bounded-adaptivity-fractional-rotation}
\rho\sim\frac{3}{2}t^{2/3},\qquad
\rho'\sim t^{-1/3},\qquad
\rho''\sim\frac{2}{3}t^{-2/3}.
\end{equation}
The identities~\eqref{eq:bounded-adaptivity-stationarity} can be
differentiated by the implicit function theorem, since $F>0$ and
$G''+pF''>0$. As $\zeta'=-b(0)q_{t}$, they give
\begin{align*}
p'&=\frac{b\rho'-b(0)q_{t}}{F(b)},\\
p''&=\frac{b\rho''}{F(b)}+
\frac{\left(\rho'-F'(b)p'\right)^{2}}
{F(b)\left(G''(b)+pF''(b)\right)}.
\end{align*}
Thus $p'(0)=0$ and $p''\geqslant0$, so $p'\geqslant0$. Since $q_{t}>0$ and
$bF'(b)/F(b)\leqslant2$, the first identity implies
$0\leqslant F'(b)p'\leqslant2\rho'$, hence
$\left|\rho'-F'(b)p'\right|\leqslant\rho'$.

Set $L=1+\log(1+b)$. By~\eqref{eq:bounded-adaptivity-scalar-asymptotics},
Lemma~\ref{lem:bounded-increment-derivatives}, and continuity, there is a
constant $C>0$, enlarged below if necessary, such that
\begin{align*}
\frac{b}{F(b)}&\leqslant\frac{C}{\sqrt{L}},\qquad
F'(b)\leqslant C\sqrt{L},\\
F(b)\left(G''(b)+pF''(b)\right)
&\geqslant C^{-1}\left(\sqrt{L}+p\right).
\end{align*}
Also, \eqref{eq:bounded-adaptivity-stationarity} gives
$L\leqslant1+2\rho/3$ and
$\rho\leqslant C\sqrt{L}\left(\sqrt{L}+p\right)$, hence
\[
\frac{1}{\sqrt{L}}\leqslant C\left(\rho^{-1/2}+p/\rho\right),
\qquad \sqrt{L}+p\geqslant C^{-1}\sqrt{\rho}.
\]
Together with~\eqref{eq:bounded-adaptivity-fractional-rotation}, they imply
\begin{equation}
\label{eq:bounded-adaptivity-increment-bootstrap}
0\leqslant p''\leqslant
C\frac{\rho''}{\sqrt{L}}+C\frac{(\rho')^{2}}{\sqrt{L}+p}
\leqslant\frac{C}{t}+\frac{Cp}{t^{4/3}}.
\end{equation}
Integrating twice and using $p(\lambda)\leqslant p_{t}$ gives
$p_{t}-p_{t-1}\leqslant C/t+Cp_{t}/t^{4/3}$.
For sufficiently large $t$, this implies
$p_{t}\leqslant(1+Ct^{-4/3})p_{t-1}+C/t$.
Iteration gives $p_{T}=O(\log T)$, because
$\prod_{t\geqslant t_{0}}(1+Ct^{-4/3})<+\infty$.

Now $L=O(t^{2/3})$ and $pF'(b)=O(t^{1/3}\log t)=o(\rho)$, so
\eqref{eq:bounded-adaptivity-stationarity} gives
$\log(1+b)\sim t^{2/3}$.
Also, \eqref{eq:bounded-adaptivity-increment-bootstrap} gives
$p''=O(t^{-1})$ and $p'=O(t^{-1})$.
Thus $F'(b)p'=o(\rho')$ and $pF(b)F''(b)=o(F(b)G''(b))$.
Using~\eqref{eq:bounded-adaptivity-scalar-asymptotics} and
\eqref{eq:bounded-adaptivity-fractional-rotation} in the formula for $p''$,
its two terms are each equivalent to $\sqrt{2}/(3t)$. Consequently,
\[
p_{t}-p_{t-1}=\int_{0}^{1}(1-\lambda)p''(\lambda)\,d\lambda
\sim\frac{\sqrt{2}}{3t}.
\]
Summing yields $p_{T}\sim\sqrt{2}\log T/3$, and hence
\[
h^{*}(R_{T})\sim\frac{(\log T)^{2}}{27}
=\frac{(\log T)^{2}}{27T}
\sum_{t=1}^{T}\left\|u_{t}\right\|_{2}^{2}.
\]

\subsection{Proof of Proposition~\ref{prop:unbounded-payoffs-adaptivity}}
\label{sec:unbounded-payoffs-adaptivity-proof}

Fix a unit vector $e\in\mathbb{R}^{d}$ and set $u_{t}=Me$ for every
$t\geqslant1$. Then $C_{t}=C\coloneqq 2M^{2}/C_{0}$ for $t\geqslant2$.
For $t\geqslant1$, symmetry and $C>0$ give
$\nabla h_{C}^{*}(R_{t})=(\xi_{t+1}\alpha_{t+1}e,\xi_{t+1})$
with $\xi_{t+1},\alpha_{t+1}>0$, so $a_{t+1}=\alpha_{t+1}e$.
Set $F_{t}=C+h_{C}^{*}(R_{t})$. Since
$h_{T+1}^{*}(R_{T})=F_{T}-C$ and $\sum_{t=1}^{T}\left\|u_{t}\right\|_{2}^{2}=M^{2}T$, it suffices
to prove $0<F_{T}\leqslant(M^{2}/8+o(1))\log T$.

The first-order conditions, Fenchel equality, and
Theorem~\ref{thm:unbounded-vectors} give
\begin{align*}
 Mt&=2C_{0}\alpha_{t+1}
      +2\xi_{t+1}\alpha_{t+1}\phi'(\alpha_{t+1}^{2}),\\
 0<F_{t}&=C\xi_{t+1}+\xi_{t+1}^{2}\phi(\alpha_{t+1}^{2})
      \leqslant C+\frac{M^{2}t}{2}.
\end{align*}
Using $\alpha_{t+1}\leqslant Mt/(2C_{0})$, $\phi(v)\geqslant v$,
and $\phi'(v)=O(\log(2+v))$, we obtain
\[
 0\leqslant Mt-2C_{0}\alpha_{t+1}
 \leqslant2\sqrt{F_{t}}\phi'(\alpha_{t+1}^{2})
 =O(\sqrt{t}\log t).
\]
Consequently,
\[
 \alpha_{t+1}\sim\frac{Mt}{2C_{0}},\qquad
 \sqrt{\phi(\alpha_{t+1}^{2})}
   \sim\frac{Mt\sqrt{2\log t}}{2C_{0}},\qquad
 \xi_{t+1}=O(t^{-1/2}).
\]

For $t\geqslant2$, convexity and the oracle identity give
$F_{t}\geqslant F_{t-1}$. Keeping the Bregman divergence of
$C_{0}\left\|w\right\|_{2}^{2}/\xi$ in the Fenchel identity from
the proof of Proposition~\ref{prop:unbounded-vectors-key}, and using
convexity of the other terms, gives
\[
 F_{t}-F_{t-1}
 \leqslant\xi_{t+1}\left(
 M(\alpha_{t+1}-\alpha_{t})
 -C_{0}(\alpha_{t+1}-\alpha_{t})^{2}\right)
 \leqslant\frac{M^{2}\xi_{t+1}}{4C_{0}}.
\]
Since $F_{t}\geqslant F_{1}>0$ and $\xi_{t+1}\to0$,
we have $F_{t}/F_{t-1}\to1$. Therefore,
\begin{align*}
 \sqrt{F_{t}}-\sqrt{F_{t-1}}
 &\leqslant\frac{M^{2}}{4C_{0}}
 \frac{\sqrt{F_{t}}}
 {(\sqrt{F_{t}}+\sqrt{F_{t-1}})
   \sqrt{\phi(\alpha_{t+1}^{2})}}\\
 &=\left(1+o(1)\right)
 \frac{M}{4\sqrt{2}\,t\sqrt{\log t}}.
\end{align*}
Summing and using
$\sum_{t=2}^{T}(t\sqrt{\log t})^{-1}\sim2\sqrt{\log T}$ yields
\[
 \sqrt{F_{T}}\leqslant
 \left(\frac{M}{2\sqrt{2}}+o(1)\right)\sqrt{\log T},
\]
as required.

\section{On implementation}
\label{sec:impl-algor-from}
We consider the relaxed oracle $\mathfrak{a}$ defined by
\eqref{eq:relaxed-oracle}.

\begin{proposition}
\label{prop:radial-action}
Let $h\colon \mathbb{R}^{d}\times\mathbb{R}\to\mathbb{R}\cup\{+\infty\}$
be a regularizer of the form
\[
h(w,\xi)=
\begin{cases}
\displaystyle
\xi^{2}\Phi\left(\left\|w/\xi\right\|_{2}\right)
+\xi\Psi\left(\left\|w/\xi\right\|_{2}\right)
+\vartheta(\xi)&\text{if $\xi>0$,}\\
\vartheta(0)&\text{if $(w,\xi)=(0,0)$,}\\
+\infty&\text{otherwise.}
\end{cases}
\]
Assume that $\Phi,\Psi$ are continuously differentiable on
$\mathbb{R}_{+}$, that $\vartheta$ is continuous on $\mathbb{R}_{+}$
and continuously differentiable on $\mathbb{R}_{+}^{*}$, that
$\Phi'(0)=\Psi'(0)=0$, and that $\Phi'(\alpha)>0$ for all $\alpha>0$.
Let $(z,\zeta)\in\mathbb{R}^{d}\times\mathbb{R}$ satisfy
\begin{equation}
\label{eq:special-assumption}
z=0\quad \text{or}\quad  h^{*}(z,\zeta)>-\vartheta(0).
\end{equation}
\begin{enumerate}[(i)]
\item\label{item:radial-zero} If $z=0$, then
$(\mathfrak{a}\circ\nabla h^{*})(z,\zeta)=0$.
\item\label{item:radial-positive} If $z\neq0$, there exists a unique
$\alpha_{*}>0$ such that $\Psi'(\alpha_{*})<\left\|z\right\|_{2}$ and
\[
\frac{2\Phi(\alpha_{*})\left(\left\|z\right\|_{2}-\Psi'(\alpha_{*})\right)}{\Phi'(\alpha_{*})}
+\Psi(\alpha_{*})
+\vartheta'\left(\frac{\left\|z\right\|_{2}-\Psi'(\alpha_{*})}{\Phi'(\alpha_{*})}\right)
=\alpha_{*}\left\|z\right\|_{2}+\zeta.
\]
Moreover,
\[
(\mathfrak{a}\circ\nabla h^{*})(z,\zeta)
=\alpha_{*}\frac{z}{\left\|z\right\|_{2}}.
\]
\end{enumerate}
\end{proposition}
\begin{proof}
Since $h$ is a regularizer, the maximization problem defining
$h^{*}(z,\zeta)$ has a unique maximizer
$(w,\xi)=\nabla h^{*}(z,\zeta)$.
If $z=0$, the identity $h(w,\xi)=h(-w,\xi)$ and uniqueness force
$w=0$, proving \eqref{item:radial-zero}.

Now assume that $z\neq0$. The inequality
$h^{*}(z,\zeta)>-\vartheta(0)$ excludes $(w,\xi)=(0,0)$ as a
maximizer, so $\xi>0$.
For fixed $\xi$ and $\left\|w\right\|_{2}$, the scalar product
$\left<z,w\right>$ is largest when
$w=\left\|w\right\|_{2}z/\left\|z\right\|_{2}$.
Writing $w=\xi\alpha z/\left\|z\right\|_{2}$, the expression being
maximized is
\[
\xi\left(\alpha\left\|z\right\|_{2}+\zeta-\Psi(\alpha)\right)
-\xi^{2}\Phi(\alpha)-\vartheta(\xi).
\]
Its derivative with respect to $\alpha$ at zero is
$\xi\left\|z\right\|_{2}>0$, so the maximizer has $\alpha>0$.
Differentiating with respect to $\alpha$ and $\xi$ there gives
\[
\left\|z\right\|_{2}=\xi\Phi'(\alpha)+\Psi'(\alpha),
\qquad
\alpha\left\|z\right\|_{2}+\zeta
=2\xi\Phi(\alpha)+\Psi(\alpha)+\vartheta'(\xi).
\]
Thus $\xi=(\left\|z\right\|_{2}-\Psi'(\alpha))/\Phi'(\alpha)>0$,
and substitution gives the equation~\eqref{item:radial-positive}.
Conversely, every positive solution satisfying
$\Psi'(\alpha)<\left\|z\right\|_{2}$ determines a point
$(w,\xi)=(\xi\alpha z/\left\|z\right\|_{2},\xi)$
at which the gradient of
$(w,\xi)\mapsto\left<z,w\right>+\zeta\xi-h(w,\xi)$ vanishes.
By strict convexity of $h$, this point is its unique maximizer.
This proves uniqueness of $\alpha_{*}$, and using the definition of the relaxed oracle
\eqref{eq:relaxed-oracle} gives the expression for $(\mathfrak{a}\circ \nabla h^*)(z,\zeta)$.
\end{proof}

\subsection{Solving the scalar equation}
\label{sec:scalar-root-solver}
Both algorithms use \textsc{Root} below. Its input interval satisfies
$0\leqslant\alpha_{-}<\alpha_{+}$ and contains the unique zero of $F$
in its interior.
\begin{algorithm}[H]
\caption{\textsc{Root}: safeguarded Newton iteration}
\label{alg:scalar-root}
\begin{algorithmic}[1]
\Statex \textbf{Input:} $F,F'$, an interval $[\alpha_{-},\alpha_{+}]$
containing the zero of $F$, and a tolerance $\mathtt{tol}>0$
\State $\mathtt{width}\gets\alpha_{+}-\alpha_{-}$
\State $n\gets0$
\State $\alpha\gets\alpha_{-}+(\alpha_{+}-\alpha_{-})/2$
\While{$(\alpha_{+}-\alpha_{-})/2>\mathtt{tol}(1+\alpha_{-})$}
  \If{$F(\alpha)=0$}
    \State \Return $\alpha$
  \EndIf
  \If{$F(\alpha)>0$}
    \State $\alpha_{-}\gets\alpha$
  \Else
    \State $\alpha_{+}\gets\alpha$
  \EndIf
  \If{$\alpha_{+}-\alpha_{-}\leqslant\mathtt{width}/2$}
    \State $\mathtt{width}\gets\alpha_{+}-\alpha_{-}$
    \State $n\gets0$
  \Else
    \State $n\gets n+1$
  \EndIf
  \State $\alpha_{\mathrm{N}}\gets\alpha-F(\alpha)/F'(\alpha)$
  \If{$n<2$ and $\alpha_{-}<\alpha_{\mathrm{N}}<\alpha_{+}$}
    \State $\alpha\gets\alpha_{\mathrm{N}}$
  \Else
    \State $\alpha\gets\alpha_{-}+(\alpha_{+}-\alpha_{-})/2$
  \EndIf
\EndWhile
\State \Return $\alpha_{-}+(\alpha_{+}-\alpha_{-})/2$
\end{algorithmic}
\end{algorithm}

For both functions $F$ below, $F$ is continuously differentiable and
$F'<0$ in the interior of the interval used by
Algorithm~\ref{alg:scalar-root}. Indeed, substituting the displayed formulas
for $\xi'$ and using the convexity of
$\alpha\mapsto\sqrt{\phi(\alpha^{2})}$ from
Lemma~\ref{lem:bounded-increment-derivatives} gives $F'<0$.
\textsc{Root} evaluates $F$ and $F'$ only strictly between the current
interval endpoints $\alpha_{-}$ and $\alpha_{+}$. It does not require
their values at those endpoints.
The counter $n$ records the number of evaluations of $F$ since the
interval length was last reduced by at least a factor of two.
After two evaluations without such a reduction, the next trial point
is the arithmetic mean of the current interval endpoints.
The stopping rule requires the interval half-length to be at most
$\mathtt{tol}(1+\alpha_{-})$. We use double precision, with
$\mathtt{tol}=10^{-12}$ as a possible choice.
Each online round uses $O(d)$ operations in addition to the scalar
root-finding iterations, and $O(d)$ storage.

The derivatives needed in both cases are
\[
\phi'(v)=1+\log(1+v)+\frac{v}{1+v},
\qquad
\phi''(v)=\frac{v+2}{(1+v)^{2}}.
\]

\subsection{Bounded payoff vectors}
\label{sec:bounded-implementation}

For the updates in \eqref{eq:algo-bounded-u}, convexity gives
\[
h^{*}(R_{t})\geqslant h^{*}(R_{t-1})
+\left<\nabla h^{*}(R_{t-1}),r_{t}\right>
=h^{*}(R_{t-1}).
\]
At the first nonzero payoff vector, $\psi(0)=\psi'(0)=0$ gives
$h^{*}(R_{t})>0$. Since $\vartheta(0)=h(0,0)=0$, condition
\eqref{eq:special-assumption} of Proposition~\ref{prop:radial-action},
namely $z=0$ or $h^{*}(z,\zeta)>0$, holds at every round.

For $z\neq0$, consider
\[
\begin{aligned}
\xi(\alpha)&=
\frac{2\left\|z\right\|_{2}/3-\log(1+\alpha)}
{2\alpha\phi'(\alpha^{2})},\\
\xi'(\alpha)&=-\frac{(1+\alpha)^{-1}+\xi(\alpha)
\left(2\phi'(\alpha^{2})+4\alpha^{2}\phi''(\alpha^{2})\right)}
{2\alpha\phi'(\alpha^{2})},\\
F(\alpha)&=3\phi(\alpha^{2})\xi(\alpha)
+\frac{3}{2}\psi(\alpha)-\alpha\left\|z\right\|_{2}-\zeta,\\
F'(\alpha)&=3\alpha\phi'(\alpha^{2})\xi(\alpha)
+3\phi(\alpha^{2})\xi'(\alpha).
\end{aligned}
\]
For this regularizer, $\Psi(\alpha)=3\psi(\alpha)/2$, so
$\Psi'(\alpha)=3\log(1+\alpha)/2$.
By Proposition~\ref{prop:radial-action}, $F$ has a unique zero
$\alpha_{*}>0$ satisfying
$\log(1+\alpha_{*})<2\left\|z\right\|_{2}/3$.
Thus $\alpha_{*}$ belongs to
$(0,\exp(2\left\|z\right\|_{2}/3)-1)$, which is precisely the region
where $\alpha>0$ and $\xi(\alpha)>0$.

To avoid cancellation for small $\alpha$, evaluate $\psi(\alpha)$
with $\sum_{j=2}^{10}\frac{(-1)^{j}\alpha^{j}}{j(j-1)}$ when
$\alpha\leqslant10^{-2}$, and with
$(1+\alpha)\log(1+\alpha)-\alpha$ otherwise.

The dedicated evaluations of $\log(1+v)$ and $\exp(v)-1$ used in
Algorithms~\ref{alg:root-bounded} and \ref{alg:root-unbounded} preserve
accuracy near zero: forming $1+v$ first can round away a small $v$,
and subtracting one after exponentiation can lose significant digits.

\begin{algorithm}[H]
\caption{\textsc{RootBounded}: finding the positive scalar}
\label{alg:root-bounded}
\begin{algorithmic}[1]
\Statex \textbf{Input:} $z\neq0$, $\zeta$ with $h^{*}(z,\zeta)>0$,
$\mathtt{tol}>0$, and $F,F'$ defined above
\State In $F,F'$, use $\operatorname{log1p}(v)$ for $\log(1+v)$
\State $\alpha_{-}\gets0$
\State $\alpha_{+}\gets\min\{1,\left\|z\right\|_{2}/3\}$
\Loop
  \If{$F(\alpha_{+})=0$}
    \State \Return $\alpha_{+}$
  \EndIf
  \If{$F(\alpha_{+})<0$}
    \State \textbf{break}
  \EndIf
  \State $\alpha_{-}\gets\alpha_{+}$
  \If{$\operatorname{log1p}(2\alpha_{+})<2\left\|z\right\|_{2}/3$}
    \State $\alpha_{+}\gets2\alpha_{+}$
  \Else
    \State $\alpha_{+}\gets\operatorname{expm1}(2\left\|z\right\|_{2}/3)$
    \State \textbf{break}
  \EndIf
\EndLoop
\State \Return $\Call{Root}{F,F',\alpha_{-},\alpha_{+},\mathtt{tol}}$
\end{algorithmic}
\end{algorithm}

Doubling finds a useful interval before calling \textsc{Root}.
The exponential endpoint is formed only when it is at most twice
the current $\alpha_{+}$.

\begin{algorithm}[H]
\caption{Practical implementation for bounded payoff vectors}
\label{alg:bounded-payoffs}
\begin{algorithmic}[1]
\Statex \textbf{Input:} payoff vectors with
$\left\|u_{t}\right\|_{2}\leqslant1$ and a tolerance $\mathtt{tol}>0$
\State $(z,\zeta)\gets(0,0)$
\For{$t=1,2,\dots$}
  \If{$z=0$}
    \State $a_{t}\gets0$
  \Else
    \State $\alpha\gets\Call{RootBounded}{z,\zeta,\mathtt{tol}}$
    \State $a_{t}\gets\alpha z/\left\|z\right\|_{2}$
  \EndIf
  \State Play $a_{t}$
  \State Observe $u_{t}$
  \State $(z,\zeta)\gets
  \left(z+u_{t},\zeta-\left<u_{t},a_{t}\right>\right)$
\EndFor
\end{algorithmic}
\end{algorithm}

\subsection{Unbounded payoff vectors}
\label{sec:unbounded-implementation}

In the algorithm from Section~\ref{sec:unbo-payoff-vect}, $C_{t}=0$ implies
that every preceding payoff vector is zero. Thus $z\neq0$ implies
$C_{t}>0$. Testing the supremum defining $h_{C}^{*}(z,\zeta)$
at $(0,\xi)$ for sufficiently small $\xi>0$ gives
$h_{C}^{*}(z,\zeta)>-C$ whenever $C>0$. Since $\vartheta(0)=C$,
condition \eqref{eq:special-assumption} of
Proposition~\ref{prop:radial-action}, namely $z=0$ or
$h_{C}^{*}(z,\zeta)>-C$, holds at every round.

Whenever \textsc{RootUnbounded} is called, $C=C_{t}>0$. Set
\[
\begin{aligned}
\xi(\alpha)&=
\frac{\left\|z\right\|_{2}-2C_{0}\alpha}{2\alpha\phi'(\alpha^{2})},\\
\xi'(\alpha)&=-\frac{2C_{0}+\xi(\alpha)
\left(2\phi'(\alpha^{2})+4\alpha^{2}\phi''(\alpha^{2})\right)}
{2\alpha\phi'(\alpha^{2})},\\
F(\alpha)&=2\phi(\alpha^{2})\xi(\alpha)+C_{0}\alpha^{2}
+C(1+\log\xi(\alpha))-\alpha\left\|z\right\|_{2}-\zeta,\\
F'(\alpha)&=2\alpha\phi'(\alpha^{2})\xi(\alpha)
+\left(2\phi(\alpha^{2})+C/\xi(\alpha)\right)\xi'(\alpha).
\end{aligned}
\]
For this regularizer, $\Psi(\alpha)=C_{0}\alpha^{2}$, so
$\Psi'(\alpha)=2C_{0}\alpha$.
By Proposition~\ref{prop:radial-action}, $F$ has a unique zero
$\alpha_{*}>0$ satisfying $2C_{0}\alpha_{*}<\left\|z\right\|_{2}$.
Thus $\alpha_{*}$ belongs to $(0,\left\|z\right\|_{2}/(2C_{0}))$,
which is precisely the region where $\alpha>0$ and $\xi(\alpha)>0$.

To avoid taking the logarithm of a value of $\xi(\alpha)$ that may
overflow or underflow, compute it from the factors in the definition
of $\xi(\alpha)$:
\[
\log\xi(\alpha)=\log\left\|z\right\|_{2}
+\log\left(1-\frac{2C_{0}\alpha}{\left\|z\right\|_{2}}\right)
-\log2-\log\alpha-\log\phi'(\alpha^{2}).
\]

\begin{algorithm}[H]
\caption{\textsc{RootUnbounded}: finding the positive scalar}
\label{alg:root-unbounded}
\begin{algorithmic}[1]
\Statex \textbf{Input:} $z\neq0$, $\zeta$, $C>0$, $C_{0}>0$,
$\mathtt{tol}>0$, and $F,F'$ defined above
\State In $F,F'$, use $\operatorname{log1p}(v)$ for $\log(1+v)$
\State $\alpha_{-}\gets0$
\State $\alpha_{+}\gets\min\{1,\left\|z\right\|_{2}/(4C_{0})\}$
\Loop
  \If{$F(\alpha_{+})=0$}
    \State \Return $\alpha_{+}$
  \EndIf
  \If{$F(\alpha_{+})<0$}
    \State \textbf{break}
  \EndIf
  \State $\alpha_{-}\gets\alpha_{+}$
  \If{$2\alpha_{+}<\left\|z\right\|_{2}/(2C_{0})$}
    \State $\alpha_{+}\gets2\alpha_{+}$
  \Else
    \State $\alpha_{+}\gets\left\|z\right\|_{2}/(2C_{0})$
    \State \textbf{break}
  \EndIf
\EndLoop
\State \Return $\Call{Root}{F,F',\alpha_{-},\alpha_{+},\mathtt{tol}}$
\end{algorithmic}
\end{algorithm}

\begin{algorithm}[H]
\caption{Practical implementation for unbounded payoff vectors}
\label{alg:unbounded-payoffs}
\begin{algorithmic}[1]
\Statex \textbf{Input:} $C_{0}>0$, payoff vectors $u_{t}$,
and a tolerance $\mathtt{tol}>0$
\State $(z,\zeta)\gets(0,0)$
\State $C_{1}\gets0$
\For{$t=1,2,\dots$}
  \If{$z=0$}
    \State $a_{t}\gets0$
  \Else
    \State $\alpha\gets\Call{RootUnbounded}{z,\zeta,C_{t},C_{0},\mathtt{tol}}$
    \State $a_{t}\gets\alpha z/\left\|z\right\|_{2}$
  \EndIf
  \State Play $a_{t}$
  \State Observe $u_{t}$
  \State $(z,\zeta)\gets
  \left(z+u_{t},\zeta-\left<u_{t},a_{t}\right>\right)$
  \State $C_{t+1}\gets
  \max\left\{C_{t},2\left\|u_{t}\right\|_{2}^{2}/C_{0}\right\}$
\EndFor
\end{algorithmic}
\end{algorithm}

\end{document}